\pdfoutput=1
\documentclass[purple]{atlas-paper}

\usepackage{placeins}
\usepackage[htt]{hyphenat}
\usepackage{tabularx}
\usepackage{needspace}
\usepackage{etoolbox}
\preto{\section}{\needspace{7\baselineskip}}
\preto{\subsection}{\needspace{6\baselineskip}}

\title{Flash-GDN2 (Part~1): Fast and Spectrally Bounded Gated DeltaNet-2 on Blackwell}
\shorttitle{Flash-GDN2 (Part~1): Fast and Spectrally Bounded Gated DeltaNet-2 on Blackwell}

\author[1]{Aman Urumbekov}
\affiliation[1]{Wildcard\textsuperscript{*} \enspace\textit{(\textsuperscript{*}Placeholder name; organization name will be disclosed in the next version of this paper.)}}

\date{December 9, 2026}
\metadata[Affiliation]{Wildcard\textsuperscript{*} (name disclosed in next version)}
\metadata[Code]{To be released with the next version}

\begin{document}

\begin{abstract}
Gated DeltaNet-2 (GDN-2) achieves strong linear-attention quality by decoupling per-channel erase and write gates, but suffers from non-normal transient amplification (causing training divergence) and Triton kernels trailing FlashAttention-4 (FA4) through $16\text{K}$. Prior fixes either re-couple writes (KDA+) or use scalar projections (\texttt{beta\_guard}, Su's perpendicular projection) that flatten erase selectivity. This paper introduces \textbf{Flash-GDN2}: \textbf{(1) \texttt{kkt\_frob}}, a warp-register secular solver for fixed-$D$ nearest-point ellipsoid projection paired with a BF16 $Q_\tau$ certificate ($\|M_t\|_2 \le 1+\tau$ on $b_q$) and linear-time implicit VJP; and \textbf{(2) a Python-JIT Blackwell (SM100) kernel suite} in CuTe~DSL and Triton spanning dense ($512$--$128\text{K}$), varlen, GVA, TP proxy, simulated CP, streaming/tiled-16 decode, Light-First DFS tree verification, and FP8 state pooling ($0$ spills). On a public $1.45\text{B}$ ($95.1\text{B}$-tok) GDN-2 checkpoint, \texttt{kkt\_frob} cuts zero-retrain $64\text{K}$/$128\text{K}$ $\Delta$PPL \textbf{1.9--3.4$\times$} vs.\ \texttt{beta\_guard} while keeping \textbf{91.3\%} aggregate contrast. On B200 (FP32 $g$), Flash-GDN2 speeds up NVlabs Triton by \textbf{2.9--4.5$\times$ prefill} / \textbf{3.8--6.0$\times$ training} (\textbf{$-62.7\%$} VRAM, beating FA4 from $8\text{K}$), and beats NVIDIA's Blackwell \textbf{cuDNN~9.26 FROST} (\texttt{beta\_guard}) by \textbf{1.50--2.47$\times$} in dense/varlen training (\textbf{1.25--2.02$\times$} unguarded) and \textbf{4.2--6.1$\times$} in $T{=}1$ decode (\textbf{6{,}484\,GB/s}).

\end{abstract}

\teaser{%
  \centering
  \includegraphics[width=0.89\textwidth]{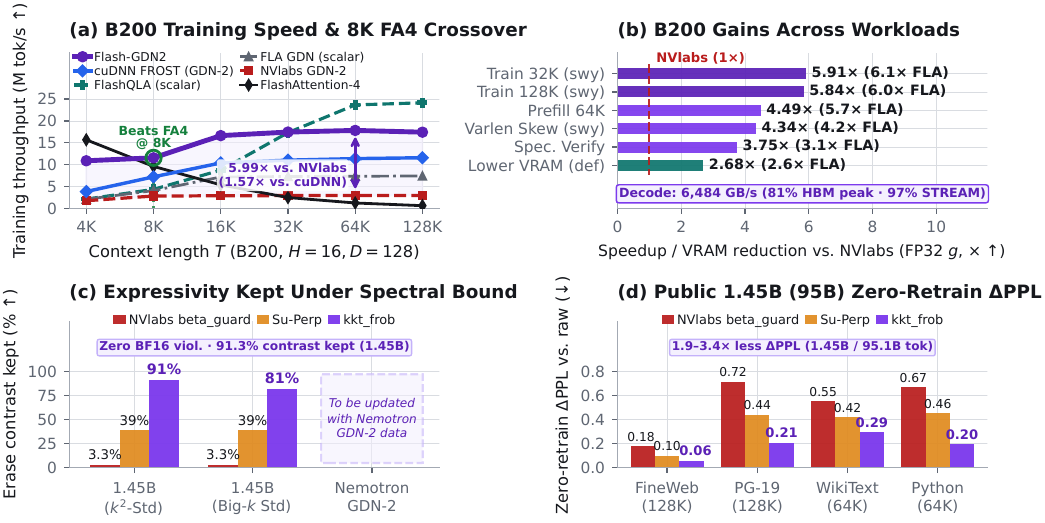}%
  \vspace{-2pt}%
  \captionof{figure}{\textbf{Flash-GDN2 vs.\ NVIDIA cuDNN~9.26 FROST, Triton GDN-2, FlashQLA, and stability guards.} \textbf{(a, b)} On B200 ($H{=}16, D{=}128$, FP32 $g$), Flash-GDN2 beats NVlabs Triton by \textbf{3.8--6.0$\times$} (\textbf{5.2--6.0$\times$} at $32\text{K}$--$64\text{K}$, \textbf{$-62.7\%$} VRAM), outperforms \textbf{cuDNN~9.26 FROST} (\texttt{beta\_guard}) by \textbf{1.50--1.76$\times$} on $D{=}128$ (\textbf{2.2$\times$} $D{=}64$, \textbf{4.2--6.1$\times$} decode), beats FA4 from \textbf{$8\text{K}$}, and hits \textbf{6{,}484\,GB/s} decode. \textbf{(c, d)} On the $1.45\text{B}$ GDN-2 LM, \texttt{kkt\_frob} retains \textbf{91.3\%} aggregate contrast and cuts $64\text{K}$/$128\text{K}$ $\Delta$PPL \textbf{1.9--3.4$\times$} (Nemotron GDN-2 slot reserved).}%
  \label{fig:teaser}%
}

\maketitle
\thispagestyle{atlas}

\section{Introduction}
\label{sec:intro}

Linear-time recurrent sequence models offer a compelling alternative to softmax attention~\cite{vaswani2017attention} for long-context language modeling, trading quadratic $O(T^2)$ compute and $O(T)$ key--value caches for fixed-size matrix memories $S_t \in \mathbb{R}^{d_k \times d_v}$~\cite{katharopoulos2020transformers,schlag2021linear,sun2023retnet,gu2023mamba,dao2024mamba2,yang2024gla,yang2024parallelizing,yang2025gdn,peng2025rwkv7,team2025kimi}. Among these, \textbf{Gated DeltaNet-2 (GDN-2)}~\cite{hatamizadeh2026gdn2} achieves strong modeling quality by taking unit key $k_t \in \mathbb{R}^{d_k}$, value $v_t \in \mathbb{R}^{d_v}$, and negative channel-wise log-decay $g_t \in (-\infty, 0)^{d_k}$ ($D_t = \mathrm{diag}(e^{g_t})$) and decoupling a channel-wise erase gate $b_t \in [0, 1]^{d_k}$ from a channel-wise write gate $w_t \in [0, 1]^{d_v}$:
\begin{equation}
  S_t = \underbrace{\bigl(I - k_t(b_t \odot k_t)^\top\bigr) D_t}_{M_t(b_t)} S_{t-1} + k_t(w_t \odot v_t)^\top.
  \label{eq:gdn2_intro}
\end{equation}
Decoupling allows a head to perform a full-strength write along unit key $k_t$ even on channels whose erase gate $b_{t,i}$ is small---an expressivity lost in earlier coupled delta rules~\cite{yang2025gdn,team2025kimi}.

Deploying GDN-2 reliably at $64\text{K}$--$128\text{K}$+ contexts, however, confronts two tightly coupled bottlenecks: \emph{non-normal stability} and \emph{Blackwell hardware efficiency}.

\paragraph{The stability--expressivity dilemma.}
Because the erase matrix $A_t = I - k_t(b_t \odot k_t)^\top$ reads along $b_t \odot k_t$ and subtracts along $k_t$, it is non-normal whenever $b_t$ varies across channels: its spectral norm can reach $\frac{2}{\sqrt{3}} \approx 1.155$ even while all eigenvalues stay inside $[0, 1]$ (non-normal transient amplification~\cite{trefethen2005spectra}). Recent analysis in \textbf{KDA+}~\cite{kdaplus2026} (originally titled \emph{Stable Gated DeltaNet-2}) documented real-world training crashes---unguarded GDN-2 diverged to NaN in \textbf{3 of 8 pretraining runs and 4 of 8 post-training runs}---and showed that aligned sequences of non-normal steps amplify the recurrent state exponentially to FP32 overflow within $50\text{K}$ tokens (\Cref{fig:hero_geom}b). To remove non-normality, KDA+ replaces the asymmetric erase with a symmetric rank-1 erase plus a decay-gated residual, proving an $O(\sqrt{T})$ state-growth bound. Yet that architectural change re-couples write strength to erase and decay, sacrificing the decoupling (pioneered by FG$^2$-GDN$^+$~\cite{fg2gdn2026} and GDN-2~\cite{hatamizadeh2026gdn2}) that gives GDN-2 its modeling advantage.

The cleaner alternative---preserving GDN-2's exact architecture and projecting $b_t$ onto the non-expansive set $\{b : \|M_t(b)\|_2 \le 1\}$ only when required---is hampered because existing projections over-constrain trained models (\Cref{fig:hero_geom}a):
\begin{itemize}
  \item \textbf{NVlabs \texttt{beta\_guard} / Su Part~I}~\cite{hatamizadeh2026gdn2,su2025gdn2} replaces per-channel decays $g_{t,i}$ with the head's slowest channel $g_{\max} = \max_i g_{t,i}$. In the public $1.45\text{B}$ trained GDN-2 LM, within-head $|g|$ spans \textbf{4.2 decades} (median; $5.9$ decades at p90). A single slow memory channel forces \texttt{beta\_guard} to fire unnecessarily on \textbf{44.3\%} of token-head rows on the public $1.45\text{B}$ checkpoint and flattens \textbf{96.7\%} of $k^2$-weighted erase contrast ($\sigma_{k^2}(b)$, defined in \Cref{sec:exp_stability}), collapsing GDN-2 toward scalar erase.
  \item \textbf{Su's perpendicular projection (\texttt{Su-Perp})}~\cite{su2026ellipsoid} checks the exact diagonal-$D$ stability ellipsoid $Q(b) \le 1$ (derived in \Cref{sec:background}), eliminating unnecessary firing, and projects $j = b\odot k$ perpendicular to $k$ onto the line toward its $k^2$-weighted mean $c k$ via a closed-form quadratic. Because one global scalar scales slow and fast channels alike, it still incurs \textbf{2.06$\times$} excess operator distortion on the public $1.45\text{B}$ model and discards over $60\%$ of erase contrast.
\end{itemize}

\paragraph{The Blackwell SM100 systems gap.}
A second barrier to linear attention on modern GPUs is roofline asymmetry. Tiled softmax attention (FlashAttention-4~\cite{zadouri2026flashattention4} on Blackwell~\cite{nvidia2024blackwell}) scales its arithmetic intensity linearly with query tile height $B_r$ ($\gtrsim 256$\,FLOPs/byte at $B_r=256$, near B200's $281$\,FLOPs/byte ridge point~\cite{williams2009roofline}), saturating Tensor Cores cleanly. Chunked linear attention has low, fixed arithmetic intensity ($\approx 27$--$37$\,FLOPs/byte: $27$ Fwd / $37$ F+B), making it fundamentally \emph{HBM-bandwidth and shared-memory-pipe bound}. Reference Triton~\cite{tillet2019triton} GDN-2 kernels~\cite{hatamizadeh2026gdn2,yang2024fla} compound this limit by launching $21$--$23$ kernels per training step with $3.8$\,GiB dynamic workspace ($1\times 32\text{K}$), serial $16$-head scans that idle $132/148$ SMs, register spills, and poor occupancy under SM100's $M \ge 64$ \texttt{tcgen05} MMA tile constraint. As a result, prior GDN-2 kernels train \emph{slower} than quadratic FA4 through $16\text{K}$ and break even only near $32\text{K}$. Any tighter stability guard must also execute \emph{inside} fused kernels without stalling warps or spilling registers.

\begin{widefigure}[t]
  \centering
  \includegraphics[width=\linewidth]{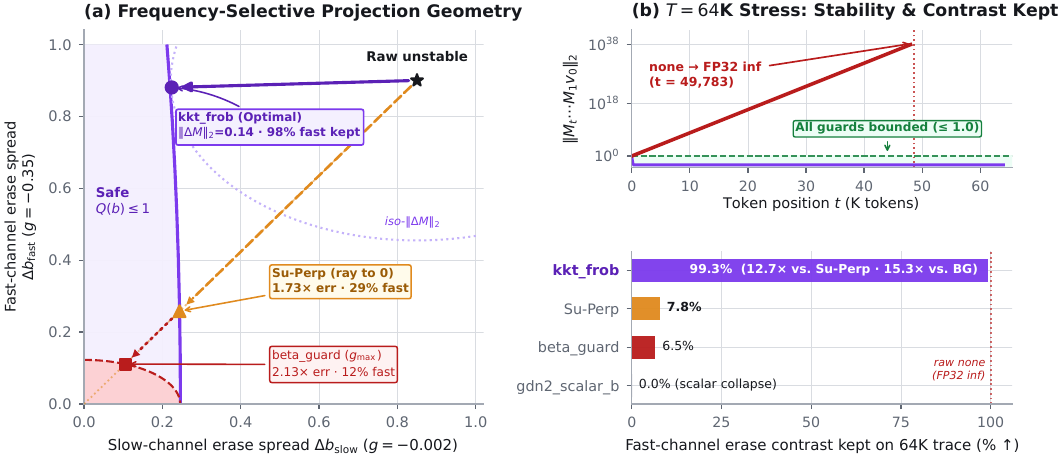}
  \caption{\textbf{Frequency-selective stability geometry and $T=64\text{K}$ non-normal stress test.} \textbf{(a)} Exact slow-vs.-fast erase-spread slice ($\Delta b_{\mathrm{slow}}$ at $g=-0.002$ vs.\ $\Delta b_{\mathrm{fast}}$ at $g=-0.35$, 20\%/80\% key energy): the true safe ellipsoid $Q(b)\le 1$ (purple) constrains only slow-channel spread while leaving fast channels free. From $(0.85, 0.90)$, \texttt{kkt\_frob} hits the iso-$\|\Delta M\|_2$ tangent optimum ($\|\Delta M\|_2=0.14$, \textbf{98\%} fast contrast kept), whereas Su's perpendicular projection (\texttt{Su-Perp})~\cite{su2026ellipsoid} moves along a ray to $0$ ($1.73\times$ error, $29\%$ fast) and \texttt{beta\_guard}~\cite{hatamizadeh2026gdn2,su2025gdn2} shrinks to the red $g_{\max}$ corner ($2.13\times$ error, $12\%$ fast). \textbf{(b)} On the $64\text{K}$ aligned non-normal trace (KDA+~\cite{kdaplus2026} Fig.~2b), unguarded \texttt{none} overflows FP32 at $t=49{,}783$ while all guards stay $\le 1.0$; \emph{bottom} separates guards by fast-channel contrast kept---\texttt{kkt\_frob} keeps \textbf{99.3\%} vs.\ $7.8\%$ (\texttt{Su-Perp}), $6.5\%$ (\texttt{beta\_guard}), and $0.0\%$ (\texttt{gdn2\_scalar\_b}, scalar erase).}
  \label{fig:hero_geom}
\end{widefigure}

\paragraph{Contributions.}
This paper presents \textbf{Flash-GDN2} (\Cref{fig:teaser}), a drop-in mathematical and Blackwell systems co-design that makes standard GDN-2 simultaneously \emph{single-step spectrally non-expansive} ($\|M_t\|_2 \le 1+\tau$, eliminating exponential state blow-up; \Cref{sec:background}) and \emph{hardware-efficient} without altering its recurrence:
\begin{enumerate}
  \item \textbf{Warp-Register Fixed-$D$ Nearest-Point Ellipsoid Projection (\texttt{kkt\_frob}, \Cref{sec:stability}).} Making Su's diagonal-$D$ nearest-point ellipsoid projection~\cite{su2026ellipsoid} practical directly in warp registers via a Mor{\'e}--Sorensen secular-equation solver, minimizing the rank-1 transition perturbation $\|(A'-A)D\|_2 = \|(A'-A)D\|_F$ over fixed-$D$ ($b$-only) updates $Q(b') \le \rho$ (preserving every channel's decay horizon $e^{g_{t,i}}$, unlike decay-clipping \texttt{D-Clip}) yields a closed-form KKT update with cancellation-free per-channel stiffness $r_i = 1/(1-e^{2g_i}) = \phi_i + 1$ (generalizing identically to Su's $j$-space ideal $r_i = \phi_i$). Six safeguarded secular-equation Newton steps in warp registers plus a radial snap and norm-space BF16 $Q_\tau$ certificate enforce $\|M_t(b_q)\|_2 \le 1 + 10^{-5}$ on \textbf{all $102{,}400$ extreme synthetic BF16 rows}, supported by detached STE and an exact $O(d_k)$ implicit VJP with leading-order $1/g^2$ cancellation.
  \item \textbf{Open-Weights Validation at $1.45\text{B}$ / $95.1\text{B}$ Tokens (\Cref{sec:exp_stability}).} On a public Apache-2.0 $1.45\text{B}$ ($95.1\text{B}$-token) GDN-2 checkpoint, \texttt{kkt\_frob} retains \textbf{91.3\%} of aggregate $k^2$-weighted erase contrast ($81.4\%$ on top-50\% $|k_i|$ channels; medium/fast bands dominate while slow channels $|g|{<}0.01$ necessarily contract under fixed-$D$ guards) and cuts zero-retrain $64\text{K}$/$128\text{K}$ $\Delta$PPL by \textbf{1.88--3.44$\times$} vs.\ \texttt{beta\_guard} and \textbf{1.43--2.33$\times$} vs.\ \texttt{Su-Perp} across four corpora. Synthetic heterogeneous ablations further confirm that operator-space \texttt{kkt\_frob} and Su's $j$-space KKT ideal \texttt{kkt\_j} agree to within $10^{-4}$ while outperforming \texttt{Su-Perp} across every decay band; dedicated space in \Cref{sec:exp_stability} is reserved to be updated with Nemotron GDN-2 checkpoint evaluation data.
  \item \textbf{Pure Python-JIT Blackwell Engine (\Cref{sec:kernels,sec:exp_b200}).} Built in CuTe~DSL~\cite{nvidia2025cutlass} and Triton~\cite{tillet2019triton} with zero C++ compilation, dynamic SM-count scaling across SM100/SM103, and a permanent TensorLean-inspired~\cite{qiang2026tensorlean} CFG-aware static PTX hazard linter (\textbf{31/31} compiled SM100 kernels clean), Flash-GDN2 collapses training into \textbf{4 prefill / 10 training launches} (\textbf{9} with \texttt{save\_wy=True}), covering dense, packed varlen, GVA, TP head-sharding proxy, simulated per-rank Context Parallelism ($1$--$2$\,MB/rank constant comm; live $8\times$B200 NCCL validation planned alongside Nemotron GDN-2), streaming and tiled-16 decode, Light-First DFS tree speculative verification, and 256-bit CuTe~DSL FP8~\cite{micikevicius2022fp8} state pooling. Across all Table~\ref{tab:b200_main} shapes on B200 (precision-matched FP32 $g$ vs.\ NVlabs GDN-2), it achieves \textbf{2.90--4.49$\times$ faster prefill} and \textbf{3.84--5.99$\times$ faster training}---reaching \textbf{4.28--4.49$\times$ prefill} and \textbf{5.22--5.28$\times$ / 5.91--5.99$\times$ training} at $B{=}1, 32\text{K}$--$64\text{K}$ at \textbf{$-62.7\%$ to $-67.2\%$ default VRAM} (\textbf{$-49.4\%$} \texttt{save\_wy}, moving the FA4 crossover from $32\text{K}$ down to \textbf{$8\text{K}$})---and outperforms NVIDIA's official Blackwell CuTe~DSL \textbf{cuDNN~9.26 FROST}~\cite{nvidia2026cudnnfrost} (\texttt{beta\_guard}) by \textbf{1.50--2.47$\times$} across dense $D{=}128/64$ and varlen training (\textbf{1.25--2.02$\times$} \texttt{save\_wy} / \textbf{1.10--1.82$\times$} default vs.\ unguarded cuDNN) and \textbf{4.19--6.11$\times$} in $T{=}1$ decode (\textbf{6{,}484\,GB/s}), alongside \textbf{190\,$\mu$s} $B{=}64, T{=}16$ tree verification, \textbf{6{,}726\,GB/s} FP8 state pooling (\textbf{9.6$\times$} faster than PyTorch, \textbf{3.88$\times$} smaller), and \textbf{0} NVIDIA Nsight Compute (NCU) register spills or bank conflicts.
\end{enumerate}

\section{Background and Mathematical Preliminaries}
\label{sec:background}

\subsection{Gated DeltaNet-2 Recurrence and Chunkwise WY Formulation}
Consider a head with key dimension $d_k$ and value dimension $d_v$ (abbreviated $D$ when $d_k = d_v = D$, with Grouped Value Attention, GVA, supporting $H_V \ge H$ value heads). GDN-2~\cite{hatamizadeh2026gdn2} maintains a matrix memory $S_t \in \mathbb{R}^{d_k \times d_v}$. Given L2-normalized query and key vectors $q_t, k_t \in \mathbb{R}^{d_k}$ ($\|q_t\|_2 = \|k_t\|_2 = 1$), value $v_t \in \mathbb{R}^{d_v}$, strictly negative channel-wise log-decay $g_t \in (-\infty, 0)^{d_k}$ with $D_t = \mathrm{diag}(e^{g_t})$ (boundary $g_{t,i}=0$ is handled via the $10^{-6}$ slack clamp in \Cref{alg:kkt_frob}), channel-wise erase gate $b_t \in [0, 1]^{d_k}$, and channel-wise write gate $w_t \in [0, 1]^{d_v}$, the per-token recurrence is
\begin{equation}
\begin{aligned}
  S_t &= \underbrace{\bigl(I - k_t(b_t \odot k_t)^\top\bigr) D_t}_{M_t(b_t) = A_t(b_t) D_t} S_{t-1} + k_t(w_t \odot v_t)^\top,\\
  o_t &= \kappa\, S_t^\top q_t,
\end{aligned}
  \label{eq:gdn2_rec}
\end{equation}
where $\kappa = d_k^{-1/2}$. Defining the scaled write target $\tilde{v}_t = w_t \odot v_t$ and effective erase key $\tilde{k}_t = b_t \odot k_t$,~\eqref{eq:gdn2_rec} reads the decayed state along $\tilde{k}_t$, subtracts it along $k_t$, and adds an independent full-strength write $k_t \tilde{v}_t^\top$. Setting $b_t = \beta_t \mathbf{1}$ collapses~\eqref{eq:gdn2_rec} to scalar-erase GDN-2 (denoted \texttt{gdn2\_scalar\_b} in \Cref{sec:exp_stability}), while further tying $w_t = \beta_t \mathbf{1}$ recovers Kimi Delta Attention (KDA)~\cite{team2025kimi}.

\paragraph{Chunkwise WY forward pass.}
To exploit Tensor Cores during prefill and training, a sequence of length $T$ is partitioned into $N_T = \lceil T/C \rceil$ chunks of size $C = 64$ using the compact WY representation~\cite{bischof1987wy,yang2024parallelizing}. Within chunk $c$ spanning indices $t \in \{0, \dots, C-1\}$, let $\Gamma_t = \sum_{s=0}^t g_s \in (-\infty, 0)^{d_k}$ be the intra-chunk cumulative log-decay, and define decayed matrices $K_g \in \mathbb{R}^{C \times d_k}$ with rows $(K_g)_t = k_t \odot e^{\Gamma_{C-1} - \Gamma_t}$, $Q_g$ with rows $(Q_g)_t = \kappa\, q_t \odot e^{\Gamma_t}$, and $K_w$ with rows $(K_w)_t = (b_t \odot k_t) \odot e^{\Gamma_t}$. Unrolling~\eqref{eq:gdn2_rec} over $C$ steps yields the strictly lower-triangular intra-chunk coupling matrix $L \in \mathbb{R}^{C \times C}$:
\begin{equation}
  L_{i,j} = \begin{cases}
    \bigl\langle (b_i \odot k_i) \odot e^{\Gamma_i - \Gamma_j},\; k_j \bigr\rangle & \text{if } i > j,\\
    0 & \text{if } i \le j,
  \end{cases}
  \label{eq:L_matrix}
\end{equation}
and the causal query--key matrix $(A_{qk})_{i,j} = \kappa \langle q_i \odot e^{\Gamma_i - \Gamma_j}, k_j \rangle \mathbf{1}_{i \ge j}$ (omitting chunk subscript $c$ on chunk-local matrices where clear). Defining the per-token effective write $v_{\text{new}, t}^\top \triangleq \tilde{v}_t^\top - (b_t \odot k_t)^\top D_t S_{t-1}$ rewrites~\eqref{eq:gdn2_rec} as $S_t = D_t S_{t-1} + k_t v_{\text{new}, t}^\top$; unrolling from chunk-entry state $S_{-1} = H_c$ yields $S_t = \mathrm{diag}(e^{\Gamma_t}) H_c + \sum_{j=0}^t (k_j \odot e^{\Gamma_t - \Gamma_j}) v_{\text{new}, j}^\top$. Substituting $D_t S_{t-1}$ back into $v_{\text{new}, t}^\top$ produces the exact unit lower-triangular linear system $(I + L) V_{\text{new}, c} = \tilde{V}_c - K_w H_c$, where $\tilde{V}_c \in \mathbb{R}^{C \times d_v}$ stacks rows $\tilde{v}_t = w_t \odot v_t$. Solving $A_{\text{inv}} = (I + L)^{-1}$ yields the WY factors
\begin{equation}
  W_c = A_{\text{inv}} K_w \in \mathbb{R}^{C \times d_k}, \qquad U_c = A_{\text{inv}} \tilde{V}_c \in \mathbb{R}^{C \times d_v},
  \label{eq:wy_factors}
\end{equation}
which decouple each chunk identically into an \emph{inter-chunk linear recurrence} and an \emph{intra-chunk GEMM output}:
\begin{align}
  V_{\text{new}, c} &= U_c - W_c H_c, \label{eq:vnew}\\
  H_{c+1} &= \mathrm{diag}(e^{\Gamma_{C-1}}) H_c + K_{g,c}^\top V_{\text{new}, c}, \label{eq:inter_state}\\
  O_c &= Q_{g,c} H_c + A_{qk,c} V_{\text{new}, c}. \label{eq:fwd_out}
\end{align}

\paragraph{Chunkwise reverse-mode backward pass.}
Given upstream output gradients $dO_c \in \mathbb{R}^{C \times d_v}$ and terminal state gradient $dH_{N_T}$, reverse propagation sweeps adjoint states $dH_c \in \mathbb{R}^{d_k \times d_v}$ backward across chunks via
\begin{align}
  dV_{\text{new}, c} &= A_{qk,c}^\top dO_c + K_{g,c}\, dH_{c+1}, \label{eq:bwd_dv}\\
  dH_c &= \mathrm{diag}(e^{\Gamma_{C-1}}) dH_{c+1} + Q_{g,c}^\top dO_c - W_c^\top dV_{\text{new}, c}, \label{eq:bwd_dh}
\end{align}
after which chunk-local gradients $dW_c = -dV_{\text{new},c} H_c^\top$, $dU_c = dV_{\text{new},c}$, $dQ_{g,c} = dO_c H_c^\top$, $dK_{g,c} = V_{\text{new},c} dH_{c+1}^\top$, and $dA_{qk,c} = (dO_c V_{\text{new},c}^\top) \odot \mathbf{1}_{i \ge j}$ backpropagate through $A_{\text{inv}} = (I+L)^{-1}$ (via $dL = -\bigl[A_{\text{inv}}^\top (dW_c W_c^\top + dU_c U_c^\top)\bigr] \odot \mathbf{1}_{i > j}$), intra-chunk reverse cumsum for $dg$, and L2-normalization for $(dq, dk)$.

\subsection{Exact Diagonal-$D$ Stability Ellipsoid}
When $b_t = \beta_t \mathbf{1}$ is scalar~\cite{yang2025gdn,team2025kimi}, $A_t = I - \beta_t k_t k_t^\top$ is symmetric with eigenvalues in $[1-\beta_t, 1] \subseteq [-1, 1]$, guaranteeing $\|M_t\|_2 \le \|A_t\|_2 \|D_t\|_2 \le 1$. With per-channel $b_t$, $A_t$ is non-normal: its eigenvalues remain in $[0, 1]$, yet $\sigma_{\max}(A_t) > 1$ whenever $b_t$ varies across $\mathrm{supp}(k_t)$ (any unit vector $u \perp k_t$ with $u^\top(b_t \odot k_t) \neq 0$ satisfies $\|A_t u\|_2^2 = 1 + (u^\top(b_t\odot k_t))^2 > 1$), allowing aligned transitions to amplify $\|M_t \cdots M_1\|_2$ exponentially to FP32 overflow (\Cref{fig:hero_geom}b;~\cite{kdaplus2026}).

To characterize exact single-step non-expansiveness $\|M_t(b)\|_2 \le 1$ without assuming $A_t$ is invertible (note $A_t$ is singular at $b = \mathbf{1}$), let $j = b \odot k \in \mathbb{R}^{d_k}$ so $A_t = I - k j^\top$, and define the positive diagonal slack $E = D_t^{-2} - I = \mathrm{diag}(e^{-2g_t} - 1) \succ 0$. Because $\|A_t D_t\|_2 \le 1 \iff D_t A_t^\top A_t D_t \preceq I \iff A_t^\top A_t \preceq D_t^{-2} = I + E$, expanding $A_t^\top A_t = (I - j k^\top)(I - k j^\top) = I + (j - k)(j - k)^\top - k k^\top$ (using $\|k\|_2 = 1$) gives $(j - k)(j - k)^\top \preceq E + k k^\top$. Since $E + k k^\top \succ 0$, this is equivalent to $\bigl[\begin{smallmatrix} E + k k^\top & j - k \\ (j - k)^\top & 1 \end{smallmatrix}\bigr] \succeq 0$; taking the Schur complement (following Su~\cite{su2025gdn2,su2026ellipsoid}) yields:
\begin{align}
  \|A_t D_t\|_2 \le 1
  &\iff (j - k)(j - k)^\top \preceq E + k k^\top \nonumber\\
  &\iff (j{-}k)^\top (E{+}k k^\top)^{-1} (j{-}k) \le 1.
  \label{eq:schur}
\end{align}
Applying the Sherman--Morrison identity~\cite{sherman1950adjustment} $(E + k k^\top)^{-1} = E^{-1} - \frac{E^{-1} k k^\top E^{-1}}{1 + k^\top E^{-1} k}$ to $j - k = (b - \mathbf{1}) \odot k$ with $\phi_i = E_{ii}^{-1} = 1/\mathrm{expm1}(-2g_i) > 0$, $p_i = k_i^2 \phi_i$, $S_p = \sum_{i=1}^{d_k} p_i > 0$ (as $\|k\|_2=1$ and $g_t < 0$), and $\bar{b}_p = S_p^{-1}\sum_i p_i b_i$ gives $\sum_i p_i(b_i - 1)^2 - \frac{S_p^2(1-\bar{b}_p)^2}{1+S_p}$. Decomposing $\sum_i p_i(b_i-1)^2 = \sum_i p_i(b_i-\bar{b}_p)^2 + S_p(1-\bar{b}_p)^2$ cancels $S_p - \frac{S_p^2}{1+S_p} = \frac{S_p}{1+S_p}$ algebraically---avoiding catastrophic FP32 subtraction when $S_p \gg 1$ ($g_i \to 0^-$)---and yields an exact, strictly non-negative quadratic form:
\begin{equation}
  Q(b) \triangleq \sum_{i=1}^{d_k} p_i (b_i - \bar{b}_p)^2 + \frac{S_p}{1 + S_p}(1 - \bar{b}_p)^2 \le 1.
  \label{eq:exact_ellipsoid}
\end{equation}
Throughout this paper, rows with $Q(b_t) > 1$ are called \emph{non-contractive rows} (meaning a single step has spectral norm $\sigma_1(M_t) > 1$, not that an individual model is diverging). Moreover, $Q(b)$ directly upper-bounds the squared spectral norm even outside the ellipsoid:

\begin{lemma}[Quantitative Spectral Bound]
\label{lem:q_upper_bound}
For any unit key $\|k\|_2 = 1$, $g \in (-\infty, 0)^{d_k}$, and $b \in \mathbb{R}^{d_k}$,
\begin{equation}
  \|M_t(b)\|_2^2 \le \max\!\bigl(1,\, Q(b)\bigr).
  \label{eq:q_upper_bound}
\end{equation}
\end{lemma}
\begin{proof}
Let $\alpha = \max(1, Q(b)) \ge 1$. Since $\|k\|_2 = 1$, $I - k k^\top \succeq 0$, so $(\alpha - 1)I + \alpha E + k k^\top = \alpha(E + k k^\top) + (\alpha - 1)(I - k k^\top) \succeq \alpha(E + k k^\top)$. Because $Q(b) = (j-k)^\top (E + k k^\top)^{-1} (j-k) \le \alpha$, the Schur complement gives $(j-k)(j-k)^\top \preceq \alpha(E + k k^\top) \preceq (\alpha - 1)I + \alpha E + k k^\top$, which is equivalent to $A_t^\top A_t \preceq \alpha D_t^{-2}$, i.e., $\|A_t D_t\|_2^2 \le \alpha$.
\end{proof}

\paragraph{Scope of single-step non-expansiveness.}
Enforcing single-step spectral safety $\|M_t\|_2 \le 1 + \tau$ on~\eqref{eq:gdn2_rec} does not by itself yield a sublinear or unbounded-horizon state-growth theorem; by submultiplicativity, unrolling~\eqref{eq:gdn2_rec} gives the forced state-norm recursion
\begin{equation}
  \|S_T\|_2 \le (1 + \tau)^T \|S_0\|_2 + \sum_{t=1}^T (1 + \tau)^{T-t} \|w_t \odot v_t\|_2.
  \label{eq:state_recursion}
\end{equation}
For $\tau > 0$, the multiplicative factor $(1+\tau)^T \approx e^{\tau T}$ remains bounded over finite training/evaluation contexts (at $\tau = 10^{-5}$, $(1+\tau)^{131072} \approx 3.7\times$ at $128\text{K}$, and $\le 1.13\times$ at the measured max SVD $1.0000009$ in \Cref{tab:bf16_certs}), but grows exponentially for arbitrarily long streaming horizons (e.g., $>22{,}000\times$ at $T = 10^6$). Even in the exact limit $\tau \to 0$, single-step non-expansiveness eliminates exponential transient blow-up ($\prod_{t=1}^T \sigma_1(M_t)$) and reduces worst-case forced growth to linear $O(T)$ in the additive write norms $\|w_t \odot v_t\|_2$---whereas KDA+~\cite{kdaplus2026} proves an $O(\sqrt{T})$ additive bound by modifying the recurrence itself to re-couple writes to erase and decay. Finally, \eqref{eq:exact_ellipsoid}--\eqref{eq:state_recursion} analyze the exact single-step recurrence~\eqref{eq:gdn2_rec}; finite-precision chunked WY evaluation~\eqref{eq:wy_factors}--\eqref{eq:fwd_out} lies outside the formal proof and is audited empirically in \Cref{sec:exp_b200}.

\paragraph{Existing stabilization remedies.}
Four stabilization strategies precede Flash-GDN2:
\begin{enumerate}
  \item \textbf{KDA+~\cite{kdaplus2026} \& FG$^2$-GDN~\cite{fg2gdn2026} (architectural re-coupling):} FG$^2$-GDN introduced per-coordinate vector learning rates (and its variant FG$^2$-GDN$^+$ decoupled key and value scaling a month prior to GDN-2 to control erase and write strength independently)~\cite{fg2gdn2026}; KDA+~\cite{kdaplus2026} replaces GDN-2's non-normal erase $A_t$ with a symmetric rank-1 erase plus a decay-gated residual (with $d_t = e^{g_t}$), giving key-side write weight $\sqrt{b_t} + \sqrt{1-d_t^2}(1-\sqrt{b_t})$ and an $O(\sqrt{T})$ state-growth bound, at the cost of re-coupling writes to erase and decay ($b_t=0, d_t=1 \implies$ zero write).
  \item \textbf{\texttt{D-Clip} (decay clipping)~\cite{su2025gdn2,kdaplus2026}:} Leaves $b_t$ untouched and caps the decay matrix $D_t$ so $\|A_t D'_t\|_2 \le 1$, either uniformly ($e^{g'_i} \le \sqrt{3}/2$, i.e., $g'_i \le -0.144$) or data-dependently ($g'_i = \min(g_i, -\ln\|A_t\|_2)$). Although \texttt{D-Clip} preserves $b_t$ exactly and can incur smaller single-step $\|\Delta M\|_2$ than $b$-only projections (\Cref{sec:stability}), it destroys long-range memory by truncating slow-channel $e$-folding horizons from $10^5$--$10^6$ tokens down to $\approx 20$ tokens ($\le 7$ tokens under uniform clipping).
  \item \textbf{NVlabs \texttt{beta\_guard} / Su Part~I~\cite{hatamizadeh2026gdn2,su2025gdn2} (fixed-$D$, worst-case $g_{\max}$):} Preserves $D_t$ and replaces every $E_{ii} = e^{-2g_i}-1$ with the slowest channel $c^2 - 1 = e^{-2g_{\max}}-1$ ($g_{\max} = \max_i g_i$), enforcing $\sigma_{k^2}^2 \le (c^2-1)(1 - (1-a)^2/c^2)$ where $a = \sum k_i^2 b_i$ and $\sigma_{k^2}^2 = \sum k_i^2 (b_i - a)^2$, then contracting along the line toward $a$ (\Cref{fig:hero_geom}a). As shown in Su's consistency check~\cite{su2026ellipsoid} (Eqs.~19--23), this coincides algebraically with the $D \to e^{g_{\max}} I$ special case (second fix) of Su~\cite{su2025gdn2}.
  \item \textbf{Su's perpendicular projection (\texttt{Su-Perp})}~\cite{su2026ellipsoid} (fixed-$D$, exact ellipsoid): Preserves $D_t$, evaluates the exact ellipsoid~\eqref{eq:exact_ellipsoid}, and when $Q(b) > 1$ projects $j = b\odot k$ perpendicular to $k$ onto the line connecting $j$ and $c k$ ($c = j^\top k = \sum k_i^2 b_i$), solving the 1D quadratic $Q(t b + (1-t) c\mathbf{1}) = \rho$ in closed form (in Flash-GDN2, a closely related lightweight radial option \texttt{guard\_mode="ellipsoid\_radial"} contracts toward $\bar{b}_p$).
\end{enumerate}
Like \texttt{beta\_guard}, \texttt{Su-Perp} preserves $D_t$ but applies a \emph{single scalar} contraction $t^*$ across all $d_k$ channels, perturbing fast-decay channels (tiny $p_i$) just as aggressively as slow-decay channels (large $p_i$).

\section{Exact Operator-Norm Stability Projection (\texttt{kkt\_frob})}
\label{sec:stability}

The goal is a \emph{decay-preserving} (fixed-$D_t$) projection $b' = \Pi(b; k, g)$ onto the exact stability ellipsoid $\mathcal{E}_\rho(k, g) = \{b' : Q(b') \le \rho\}$ (with safety target $\rho = 1 - \epsilon \le 1$) that: (i) \emph{minimally perturbs the state transition operator} $M_t(b) = A_t(b) D_t$ in both spectral and Frobenius norms over $b'$-only updates (keeping every channel's decay horizon $e^{g_{t,i}}$ intact), (ii) preserves box constraints $b' \in [0, 1]^{d_k}$ automatically without clipping, (iii) certifies $\|M_t(b_q)\|_2 \le 1 + \tau$ \emph{after} BF16 quantization, (iv) supports both spike-free STE and exact $O(d_k)$ per-row implicit differentiation, and (v) runs in $O(d_k)$ warp-register operations with zero HBM spills.

\subsection{Nearest-Point Ellipsoid Projection: Operator-Space vs.\ $j$-Space}
Su~\cite{su2026ellipsoid} posed the ideal projection onto the diagonal-$D$ ellipsoid~\eqref{eq:exact_ellipsoid} as the nearest-point projection in $j$-space ($j = b\odot k$), $\min_{Q(b')\le \rho} \|l - j\|_2 = \min_{Q(b')\le \rho} \sqrt{\sum_i k_i^2 (b'_i - b_i)^2} = \|\Delta A\|_2$, but set it aside as impractical because even the uniform-decay special case $D = e^{g_{\max}} I$ requires solving a scalar quartic, turning instead to the closed-form line projection \texttt{Su-Perp}. Flash-GDN2 makes nearest-point ellipsoid projection practical directly in warp registers via a safeguarded secular-equation Newton solver (\Cref{sec:kernels}), and minimizes the \emph{full state-transition perturbation} $\Delta M = M(b') - M(b) = (A(b') - A(b)) D$:

\begin{theorem}[Exact Rank-1 Operator-Norm Equivalence]
\label{thm:rank1}
Let $\|k\|_2 = 1$, $D = \mathrm{diag}(e^g)$, and $M(b) = (I - k(b \odot k)^\top) D$ (or its left-decay transpose $D(I - k(b\odot k)^\top)^\top$). For any $b, b' \in \mathbb{R}^{d_k}$, the operator perturbation $\Delta M = M(b') - M(b) = -k\,(D((b'-b)\odot k))^\top$ has rank at most $1$, and its spectral norm equals its Frobenius norm identically:
\begin{equation}
\begin{aligned}
  \|\Delta M\|_2 = \|\Delta M\|_F &= \bigl\|D\,(k \odot (b' - b))\bigr\|_2 \\
  &= \sqrt{\sum_{i=1}^{d_k} e^{2g_i} k_i^2 (b'_i - b_i)^2}.
\end{aligned}
  \label{eq:op_dist}
\end{equation}
\end{theorem}

Because the rank-1 perturbation $\Delta M = -k z^\top$ has at most one nonzero singular value $\sigma_1 = \|k\|_2\|z\|_2 = \|z\|_2$, its spectral, Frobenius, and every Schatten $p$-norm coincide identically, converting operator-norm projection $\min_{Q(b') \le \rho}\|\Delta M\|_2$ into a strictly convex diagonal quadratic with weights $\omega_i = e^{2g_i} k_i^2$ (denoted \textbf{\texttt{kkt\_frob}}). Comparing against Su's $j$-space ideal (\textbf{\texttt{kkt\_j}}, $\omega_i^{(j)} = k_i^2$, minimizing $\|\Delta A\|_2 = \|l - j\|_2$): in \emph{both} metrics, key energy $k_i^2$ cancels identically in the stiffness ratio $r_i = p_i / \omega_i$, yielding $r_i = (1 - e^{2g_i})^{-1} = \phi_i + 1 > 1$ for \texttt{kkt\_frob} versus $r_i^{(j)} = \phi_i$ for \texttt{kkt\_j} (while $k_i^2$ still weights $\mu(\lambda)$ and $\lambda^*$ through $p_i$). The two metrics coincide asymptotically on slow channels ($\phi_i \gg 1$) and differ only by $+1$ on fast-decay channels (e.g., at $g_i = -0.5$, $\phi_i = 0.582$ vs.\ $\phi_i + 1 = 1.582$). The secular-equation solver below applies identically to both stiffness choices; \Cref{app:scaling} ablates \texttt{kkt\_frob} against \texttt{kkt\_j} across heterogeneous decay regimes, confirming they agree to within $10^{-4}$ in both $\|\Delta M\|_2$ and $\|\Delta A\|_2$---showing that the large empirical gain over \texttt{Su-Perp} and \texttt{beta\_guard} stems from making nearest-point KKT projection practical in hardware.

\begin{theorem}[Closed-Form \texttt{kkt\_frob} KKT Solution]
\label{thm:kkt}
Assume $\|k\|_2 = 1$, $g \in (-\infty, 0)^{d_k}$, and $Q(b) > \rho \in (0, 1]$, and define $\phi_i = 1/\mathrm{expm1}(-2g_i) > 0$, $p_i = k_i^2 \phi_i$, and the \emph{$k$-independent, cancellation-free channel stiffness}
\begin{equation}
  r_i \triangleq \frac{p_i}{e^{2g_i} k_i^2} = \frac{1}{1 - e^{2g_i}} = \phi_i + 1 > 1.
  \label{eq:stiffness}
\end{equation}
Then the global minimizer $b' = \arg\min_{Q(b') \le \rho} \frac{1}{2}\|M(b') - M(b)\|_2^2$ is unique on $\mathrm{supp}(k) = \{i : k_i \neq 0\}$ and is parameterized (with smooth canonical extension on $k_i = 0$) by a unique Lagrange multiplier $\lambda^* > 0$:
\begin{align}
  d_i(\lambda) &= \frac{1}{1 + \lambda r_i} \in (0, 1), \quad A_1(\lambda) = 1 + \sum_{i=1}^{d_k} p_i d_i(\lambda), \nonumber \\
  \mu(\lambda) &= \frac{1 + \sum_{i=1}^{d_k} p_i d_i(\lambda) b_i}{A_1(\lambda)}, \label{eq:kkt_primal} \\
  b'_i(\lambda) &= d_i(\lambda) b_i + \bigl(1 - d_i(\lambda)\bigr)\mu(\lambda). \nonumber
\end{align}
Furthermore:
\begin{enumerate}
  \item \textbf{Automatic box invariance:} If $b \in [0, 1]^{d_k}$, then $\mu(\lambda) \in (0, 1]$ and $b'(\lambda) \in [0, 1]^{d_k}$ for all $\lambda \ge 0$, requiring zero box clipping.
  \item \textbf{Algebraic dual oracle:} Without materializing $b'(\lambda)$, the constraint value and its exact derivative satisfy
  \begin{align}
    Q(\lambda) &= \sum_{i=1}^{d_k} p_i d_i^2 (b_i - \mu)^2 + (1 - \mu)^2, \label{eq:Q_alg}\\
    \mu'(\lambda) &= -\frac{\sum_{i=1}^{d_k} p_i r_i d_i^2 (b_i - \mu)}{A_1(\lambda)}, \label{eq:mu_prime}\\
    Q'(\lambda) &= -2\sum_{i=1}^{d_k} p_i r_i d_i^3 (b_i - \mu)^2 \nonumber\\
                &\quad - 2\lambda A_1(\lambda)\,(\mu'(\lambda))^2 < 0.
    \label{eq:Q_prime}
  \end{align}
  \item \textbf{Unique root:} $Q(\lambda)$ decreases strictly from $Q(0) = Q(b) > \rho$ to $\lim_{\lambda \to \infty} Q(\lambda) = 0$.
\end{enumerate}
\end{theorem}

\begin{takeaway}[Scope of Fixed-$D$ Optimality, \texttt{D-Clip} Trade-off \& Slow-Channel Contraction]
By~\eqref{eq:stiffness}--\eqref{eq:kkt_primal}, a slow memory channel ($g_i = -10^{-4}$) has large stiffness $r_i \approx 5{,}000$, so $d_i(\lambda) = (1+\lambda r_i)^{-1} \ll 1$ contracts it smoothly toward $\mu(\lambda)$, while a fast-decay channel ($g_i = -0.5$) has $r_i \approx 1.58$, so $d_i(\lambda) \approx 1$ leaves $b'_i \approx b_i$ nearly untouched. Two scope caveats apply:
\begin{enumerate}
  \item \textbf{Optimality is restricted to fixed-$D$ ($b$-only) updates, and $\|\Delta M\|_2$ alone is not a complete quality proxy:} Across $400$-draw heterogeneous synthetic audits ($d_k=128$, exact FP64 SVD at $\rho=1$), data-dependent \texttt{D-Clip} ($g'_i = \min(g_i, -\ln\|A_t\|_2)$) achieves $1.40\times$ smaller median $\|\Delta M\|_2$ than \texttt{kkt\_frob} on Mixed slow/fast ($0.0493$ vs.\ $0.0689$) and $3.67\times$ smaller on Log-uniform $[-20, -10^{-6}]$ ($0.0506$ vs.\ $0.1819$), and \texttt{kkt\_frob}'s perturbation is $5.8$--$18.2\times$ the raw spectral excess $\|M\|_2 - 1$. Yet \texttt{D-Clip} achieves that smaller single-step $\|\Delta M\|_2$ by collapsing slow-channel $e$-folding horizons from $10^5$--$10^6$ tokens down to \textbf{19.6--19.9 tokens} (p90 $\approx 24$ tokens), destroying long-range memory. \texttt{kkt\_frob} is optimal specifically among \emph{decay-preserving} guards that keep $D_t$ intact.
  \item \textbf{Unavoidable slow-channel contraction:} Any fixed-$D$ guard must contract erase spread on slow channels ($|g_i| \ll 1 \implies p_i \gg 1$); as verified in \Cref{tab:app_band_contrast}, \texttt{kkt\_frob} preserves $89$--$99.9\%$ contrast on medium/fast channels but retains only $4.7\%$--$25.1\%$ on slow channels ($|g_i| < 0.01$). Single-scalar line guards (\texttt{beta\_guard}, \texttt{Su-Perp}) additionally collapse the medium and fast bands.
\end{enumerate}
\end{takeaway}

\subsection{Warm-Started 6-Step Safeguarded Newton \& Exact Snap}
Because $Q(\lambda)$ decays quadratically ($\propto \lambda^{-2}$) for large $\lambda$, direct Newton steps on $Q(\lambda) - \rho = 0$ can overshoot. Following the Mor{\'e}--Sorensen secular-equation reparameterization for trust-region subproblems~\cite{more1983trustregion}, the solver targets the smooth, strictly increasing root equation
\begin{equation}
  \psi(\lambda) \triangleq Q(\lambda)^{-1/2} - \rho^{-1/2} = 0, \quad \psi'(\lambda) = -\frac{Q'(\lambda)}{2\,Q(\lambda)^{3/2}} > 0.
  \label{eq:psi}
\end{equation}
The exact Newton step on $\psi(\lambda)$ simplifies cleanly to
\begin{equation}
  \Delta\lambda = -\frac{\psi(\lambda)}{\psi'(\lambda)} = \frac{2\,Q(\lambda)\bigl(\sqrt{Q(\lambda)/\rho} - 1\bigr)}{-Q'(\lambda)},
  \label{eq:newton_step}
\end{equation}
which is strictly positive whenever $Q(\lambda) > \rho$ and negative whenever $Q(\lambda) < \rho$. Under homogeneous stiffness $r_i \equiv r$, $d_i(\lambda) = (1+\lambda r)^{-1}$ factors out of~\eqref{eq:Q_alg}, giving $Q(\lambda) \approx (1+\lambda r)^{-2} Q_0$ and an \emph{affine} secular curve $Q(\lambda)^{-1/2} \approx Q_0^{-1/2}(1+\lambda r)$ whose root yields the warm-start $\lambda_0 = (\sqrt{Q_0/\rho} - 1)/r_{\text{eff}}$ below (with $Q_0 = Q(0) = \sum_i p_i(b_i-\mu_0)^2 + (1-\mu_0)^2$ by~\eqref{eq:Q_alg} at $\lambda=0$). Even under arbitrary heterogeneous stiffness $r_i \in (1, 10^6]$, $\psi(\lambda)$ is \emph{globally strictly increasing and globally concave} ($\psi'(\lambda) > 0$, $\psi''(\lambda) \le 0$ for all $\lambda \ge 0$): setting $W = \mathrm{diag}(\omega_i) \succ 0$, $C = (E+k k^\top)^{-1} \succ 0$, and $H = C^{-1/2} W C^{-1/2} \succ 0$ on $\mathrm{supp}(k)$, the KKT system $(W + \lambda C)(b'-\mathbf{1}) = W(b-\mathbf{1})$ gives $Q(\lambda) = \|(H+\lambda I)^{-1} y\|_2^2 = \sum_m \tilde{y}_m^2 (h_m + \lambda)^{-2}$, whence Cauchy--Schwarz yields $3(Q')^2 - 2 Q Q'' \le 0$ and $\psi''(\lambda) = \frac{1}{4}Q^{-5/2}(3(Q')^2 - 2 Q Q'') \le 0$~\cite{more1983trustregion}. Moreover, because $Q'(0) = -2\sum_i p_i r_i (b_i-\mu_0)^2$ and $Q_0 \ge \sum_i p_i (b_i-\mu_0)^2$, the warm-start stiffness satisfies $r_{\text{eff}} \ge -Q'(0)/(2Q_0) = Q_0^{1/2}\psi'(0)$, so $\lambda_0 \le (\rho^{-1/2} - Q_0^{-1/2})/\psi'(0) = \lambda_{\text{Newton}}(0) \le \lambda^*$ \emph{never overshoots} $\lambda^*$ in exact arithmetic; Newton's method therefore converges monotonically from below ($\lambda_0 \le \lambda_1 \le \dots \to \lambda^*$), and bracket tracking $[\lambda_{\text{lo}}, \lambda_{\text{hi}}]$ with bisection/expansion fallback serves purely as a finite-precision FP32 safeguard. Centering $r_{\text{eff}}$ at $\mu_0 = \mu(0) = (1 + \sum_i p_i b_i)/(1 + S_p)$ avoids zero division on uniform-$b$ rows when $\rho < 1$:
\begin{equation}
  r_{\text{eff}} = \frac{\sum_{i=1}^{d_k} r_i p_i (b_i - \mu_0)^2}{\sum_{i=1}^{d_k} p_i (b_i - \mu_0)^2}, \qquad \lambda_0 = \frac{\sqrt{Q_0 / \rho} - 1}{r_{\text{eff}}}.
  \label{eq:warmstart}
\end{equation}
Centering $r_{\text{eff}}$ at $\mu_0$ (rather than $\bar{b}_p$) guarantees a strictly positive denominator whenever $Q_0 > \rho > 0$: if $b_i = \mu_0$ on $\mathrm{supp}(k)$, then $(1+S_p)\mu_0 = 1 + S_p\mu_0 \implies \mu_0 = 1$ and $Q_0 = 0 \le \rho$. In contrast, isotropic radial guards centered at $\bar{b}_{k^2}$ stall when a uniform-$b$ row exceeds $\rho < 1$ ($Q_0 = \frac{S_p}{1+S_p}(1-b_0)^2 \in (\rho, 1)$), so they must trigger strictly at $Q_0 > 1$.

\paragraph{Production trigger discontinuity, boundary clamp \& feasibility vs.\ optimality.}
Activating at $Q_0 > \rho$ defines a continuous projection onto $\mathcal{E}_\rho$. By contrast, the production kernels and live BF16 evaluations in Tables~\ref{tab:bf16_certs} and~\ref{tab:swap_1b3} trigger strictly on non-contractive rows ($Q_0 > 1$) and project to the interior margin $\rho = 31/32$ (\Cref{alg:kkt_frob}, Line~\ref{alg:line_trigger}; whereas the offline FP64 geometry audit in \Cref{tab:real_audit} projects directly to $Q = 1.0$, $\epsilon = 0$): this introduces a small jump discontinuity at $Q_0 = 1$, intentionally leaving already-contractive rows in $(\rho, 1]$ unperturbed while giving projected rows a $1/32$ BF16 rounding buffer. Because \Cref{thm:implicit_vjp} assumes a smooth active boundary, \texttt{guard\_backward="implicit"} applies cleanly to the continuous $Q_0 > \rho$ variant (its behavior if training activations oscillate across the $Q_0 = 1$ jump remains to be evaluated in guarded training). Likewise, Line~1 of \Cref{alg:kkt_frob} clamps $\mathrm{expm1}(-2g_i) \ge 10^{-6}$ for numerical safety near $g_i = 0$, so \Cref{thm:kkt}'s exact FP32 equivalence requires $g_i \le -5\times 10^{-7}$; for $g_i \in (-5\times 10^{-7}, 0]$, the clamp slightly relaxes $Q$ (worst-case spectral excess $< 5\times 10^{-7} \ll \tau = 10^{-5}$), and Line~\ref{alg:line_qtau}'s clamp-free $Q_\tau$ check catches any boundary violation post-quantization. Furthermore, with bracket tracking, early-exit convergence ($|Q - \rho| \le 10^{-6}\rho$), bisection/expansion fallback, and the radial snap~\eqref{eq:snap} (placed strictly inside the active branch so rows in $(\rho, 1]$ are untouched), \textbf{6 safeguarded Newton iterations} enforce FP32 feasibility ($Q(b'') \le \rho$ up to FP32 rounding, backed by the post-quantization $Q_\tau$ certificate) and FP32 \emph{near-optimality} ($< 10^{-5}$ max pre-snap residual across log-uniform decays $g \in [-20, -10^{-6}]$), rather than exact real-arithmetic KKT optimality. Whenever finite precision leaves $Q(b') > \rho$, a radial snap centered at $\mathbf{1}$ restores $Q(b'') \approx \rho$:
\begin{equation}
  b'' = \mathbf{1} - \sqrt{\frac{\rho}{Q(b')}}\,(\mathbf{1} - b'),
  \label{eq:snap}
\end{equation}
by quadratic homogeneity $Q(\mathbf{1} - s(\mathbf{1} - b')) = s^2 Q(b')$ while preserving $b'' \in [0, 1]^{d_k}$.

\subsection{Quantization-Aware Norm-Space BF16 Certificate}
Even when FP32 $b'$ satisfies $Q(b') \le 1$, BF16 rounding $b_q = \mathrm{bf16}(b')$ perturbs entries by up to $\pm 2^{-8}$. Near $g_i \to 0^-$, $p_i = k_i^2/\mathrm{expm1}(-2g_i)$ can reach $10^6$, so a $10^{-3}$ rounding error can push $Q(b_q) > 1$ and violate non-expansiveness. Checking $Q(b_q) \le 1$ directly in $Q$-space is overly fragile because $Q(b_q)$ blows up near $g_i \to 0^-$ even when $\|M(b_q)\|_2 = 1 + 10^{-7}$. Flash-GDN2 instead evaluates the exact \emph{norm-space} certificate:

\begin{proposition}[Norm-Space BF16 $Q_\tau$ Certificate for $b_q$]
\label{prop:bf16}
For any spectral tolerance $\tau > 0$ (default $\tau = 10^{-5}$), exact unit key $k$, and $g \le 0$, $\|A(b_q) D\|_2 \le 1 + \tau$ holds if and only if $Q_\tau(b_q) \le 1$, where $Q_\tau$ replaces $\phi_i$ in~\eqref{eq:exact_ellipsoid} with the shifted inverse slack
\begin{equation}
  \phi_{\tau, i} = \frac{1}{\mathrm{expm1}\bigl(-2g_i + 2\ln(1+\tau)\bigr)} \le \frac{1}{2\tau}.
  \label{eq:phi_tau}
\end{equation}
\end{proposition}

Because $\phi_{\tau,i} \le (2\tau)^{-1}$ uniformly for all $g_i \le 0$, $Q_\tau(b_q)$ never suffers false-positive overflow as $g_i \to 0^-$, yet certifies exact single-step spectral safety $\|M(b_q)\|_2 \le 1 + \tau$ with respect to BF16 rounding of $b_t$. Setting $\epsilon = 1/32$ ($\rho = 31/32$) adds only $+0.22\%$ median operator distortion while cutting raw BF16 violations from $13.66\%$ to $0.013\%$; the post-quantization $Q_\tau$ snap in Lines~\ref{alg:line_qsnap_start}--\ref{alg:line_qsnap_end} of \Cref{alg:kkt_frob} (falling back to the $p_\tau$-weighted mean $\bar{b}_{p,\tau} \triangleq (\sum_i p_{\tau,i} b_{q,i}) / \sum_i p_{\tau,i}$ with $p_{\tau,i} = k_i^2\phi_{\tau,i}$, where any uniform scalar $c\mathbf{1}\in[0,1]^{d_k}$ has zero variance and unconditionally satisfies $Q_\tau(c\mathbf{1}) = \frac{S_{p,\tau}}{1+S_{p,\tau}}(1-c)^2 < 1$) eliminates the remaining $0.013\%$ to \textbf{0.0000\%} across $102{,}400$ extreme synthetic rows (\Cref{tab:bf16_certs}). Note the analytical scope: \Cref{prop:bf16} covers BF16 rounding of $b_t$ under exact $(k_t, g_t)$ and exact arithmetic; BF16 rounding of $k_t$ and decay factors $e^{g_t}$, FP32 evaluation of $Q_\tau$, and chunked WY accumulation lie outside the formal proof (empirically, additionally rounding both $k_t$ and $g_t$ to BF16 across $4{,}096$ extreme synthetic draws yields $\max\|M\|_2 = 1.0000158$, with $2/4{,}096$ rows exceeding $1+10^{-5}$ by at most $5.8\times 10^{-6}$). As noted in~\eqref{eq:state_recursion}, single-step safety $\|M_t\|_2 \le 1 + \tau$ yields worst-case linear $O(T)$ forced growth as $\tau \to 0$, whereas for $\tau = 10^{-5}$ the multiplicative factor $(1+\tau)^T \approx e^{\tau T}$ is $3.7\times$ at $128\text{K}$ ($\le 1.13\times$ at the measured max SVD $1.0000009$ in \Cref{tab:bf16_certs}) but grows unboundedly for arbitrarily long streaming horizons (e.g., $>22{,}000\times$ at $1\text{M}$ tokens), in contrast to KDA+'s $O(\sqrt{T})$ architectural bound~\cite{kdaplus2026}.

\begin{algorithm}[t]
\caption{\texttt{kkt\_frob}: Operator-Norm Guard with BF16 $Q_\tau$ Certificate ($O(d_k)$ in Warp Registers)}
\label{alg:kkt_frob}
\begin{algorithmic}[1]
\Require Unit key $k$, log-decay $g \le 0$, erase $b \in [0,1]^{d_k}$, margin $\epsilon = \frac{1}{32}$ ($\rho = 1-\epsilon$), tol $\tau = 10^{-5}$.
\Ensure BF16-safe $b_q \in [0,1]^{d_k}$ with $\|M(b_q)\|_2 \le 1 + \tau$; optional $(\lambda^*, \mu^*)$ for implicit VJP.
\State $\phi_i \gets 1/\max(\mathrm{expm1}(-2g_i), 10^{-6})$;\; $p_i \gets k_i^2 \phi_i$;\; $r_i \gets \phi_i + 1$
\State $S_p \gets \sum p_i$;\; if $S_p = 0$ then $b' \gets b$ and go to Line~\ref{alg:line_qtau}
\State $\mu_0 \gets (1 + \sum p_i b_i)/(1 + S_p)$;\; $Q_0 \gets \sum p_i(b_i - \mu_0)^2 + (1-\mu_0)^2$
\If{$Q_0 \le 1$} \Comment{production trigger ($Q_0 \le \rho$ for continuous variant)} \label{alg:line_trigger}
  \State $b' \gets b$;\; $\lambda \gets 0$ \Comment{fast path; still BF16-checked below}
\Else
  \State $\lambda \gets (\sqrt{Q_0/\rho} - 1)/r_{\text{eff}}$ via~\eqref{eq:warmstart};\; $\lambda_{\text{lo}} \gets 0$;\; $\lambda_{\text{hi}} \gets \infty$
  \For{$m = 1 \dots 6$} \Comment{register-only warp reductions}
    \State Evaluate $A_1, \mu, Q$ via~\eqref{eq:kkt_primal}--\eqref{eq:Q_alg};\; if $|Q - \rho| \le 10^{-6}\rho$ then \textbf{break};\; evaluate $\mu', Q'$ via~\eqref{eq:mu_prime}--\eqref{eq:Q_prime}
    \State Update $(\lambda_{\text{lo}}, \lambda_{\text{hi}})$;\; $\Delta\lambda \gets 2Q(\sqrt{Q/\rho} - 1)/(-Q')$
    \State $\lambda \gets \mathrm{safeguard}(\lambda + \Delta\lambda, \lambda_{\text{lo}}, \lambda_{\text{hi}})$
  \EndFor
  \State Re-evaluate $d_i(\lambda), \mu(\lambda)$ via~\eqref{eq:kkt_primal};\; $b'_i \gets d_i(\lambda) b_i + (1 - d_i(\lambda))\mu(\lambda)$
  \If{$Q(b') > \rho$} $b' \gets \mathbf{1} - \sqrt{\rho/Q(b')}\,(\mathbf{1} - b')$ \EndIf \Comment{FP32 radial snap}
\EndIf
\State $b_q \gets \mathrm{bf16}(b')$;\; compute $Q_\tau(b_q)$ via~\eqref{eq:phi_tau} \label{alg:line_qtau}
\If{$Q_\tau(b_q) > 1$} \Comment{BF16 safety net ($\approx 0.01\%$ rows)} \label{alg:line_qsnap_start}
  \State $b_q \gets \mathrm{bf16}\bigl(\mathbf{1} - \sqrt{\rho/Q_\tau(b_q)}\,(\mathbf{1} - b_q)\bigr)$
  \If{$Q_\tau(b_q) > 1$} $b_q \gets \mathrm{bf16}(\bar{b}_{p,\tau})\cdot \mathbf{1}$ \EndIf \label{alg:line_qsnap_end}
\EndIf
\State \Return $b_q$ (and $(\lambda, \mu)$ if \texttt{guard\_backward="implicit"})
\end{algorithmic}
\end{algorithm}

\subsection{Backward Pass: Detached STE and Factored Implicit VJP}
Naively differentiating through $\phi_i = 1/\mathrm{expm1}(-2g_i)$ exposes a $1/g_i^2$ singularity: $\partial\phi_i/\partial g_i = 2\phi_i(\phi_i + 1) \sim (2g_i^2)^{-1} \to \infty$ as $g_i \to 0^-$ (reaching $5\times 10^{11}$ at $g_i = -10^{-6}$, where catastrophic FP32 cancellation when unrolling Newton iterates produces measured $|\partial\mathcal{L}/\partial g_i| = 6.90\times 10^2$ at $g_i = -10^{-5}$). Flash-GDN2 avoids this cancellation blowup across two backward modes:

\paragraph{Default detached STE (zero $1/g^2$ materialization in math and hardware).}
Detaching the projection via a straight-through estimator (STE)~\cite{bengio2013ste} ($b_{\text{out}} = b + \operatorname{stopgrad}(\Pi(b; k, g) - b)$) passes $\partial\mathcal{L}/\partial b = \partial\mathcal{L}/\partial b_{\text{out}}$ directly so $\partial\phi_i/\partial g_i$ is never differentiated: $\partial\mathcal{L}/\partial g$ receives only the smooth recurrence gradient from~\eqref{eq:inter_state}--\eqref{eq:bwd_dh} and stays bounded even at $g_i = -10^{-6}$. Because $54.7\%$ of rows in the audited $1.45\text{B}$ model are non-contractive (\Cref{sec:exp_stability}), STE is a biased gradient estimator on the majority of rows, trading exact boundary sensitivity for peak Blackwell throughput: in hardware, \texttt{fwd\_prep\_intra\_wy} (\Cref{sec:kernels}) runs \Cref{alg:kkt_frob} purely in warp registers---never writing $\phi_i, r_i, p_i$, or Newton iterates to HBM---and saves only $b_{\text{out}}$, which \texttt{bwd\_post\_state\_mega} reads with zero guard recomputation or extra launches.

\paragraph{Exact $O(d_k)$ implicit VJP (leading-order $1/g^2$ cancellation + 2-scalar storage).}
When exact differentiation through the smooth FP32 KKT projection boundary is desired (\texttt{guard\_backward="implicit"}, treating the BF16 rounding/snap step via STE), the optimality manifold is differentiated implicitly in closed form~\cite{amos2017optnet,blondel2022implicit} without unrolling Newton steps:

\begin{theorem}[Exact $O(d_k)$ Implicit VJP with Leading-Order $1/g^2$ Cancellation]
\label{thm:implicit_vjp}
For any active row ($Q(b) > \rho$) with saved forward scalars $(\lambda^*, \mu^*)$ and upstream gradient $u = \partial\mathcal{L}/\partial b' \in \mathbb{R}^{d_k}$, let $e_i = b_i - \mu^*$, $d_i = (1 + \lambda^* r_i)^{-1}$, $c_1 = -\sum_i r_i p_i d_i^2 e_i$, and $s_3 = \sum_i r_i p_i d_i^3 e_i^2$. The implicit KKT Jacobian
\begin{equation}
\begin{aligned}
  J &= \begin{bmatrix} -A_1 & c_1 \\ -2\lambda^* c_1 & -2 s_3 \end{bmatrix}, \\
  \det(J) &= 2 A_1 s_3 + 2\lambda^* c_1^2 > 0,
\end{aligned}
  \label{eq:implicit_J}
\end{equation}
is strictly nonsingular. Defining $g_\mu = \sum_i u_i (1 - d_i)$ and $g_\lambda = -\sum_i u_i r_i d_i^2 e_i$, the exact adjoint multipliers are
\begin{equation}
  \alpha_\mu = \frac{2 s_3 g_\mu - 2\lambda^* c_1 g_\lambda}{\det(J)}, \qquad \alpha_\lambda = \frac{c_1 g_\mu + A_1 g_\lambda}{\det(J)},
  \label{eq:implicit_alpha}
\end{equation}
yielding the exact elementwise vector--Jacobian products (denoting reverse-mode adjoints by $\bar{x} \triangleq \partial\mathcal{L}/\partial x$):
\begin{align}
  \bar{b}_i &= u_i d_i + \alpha_\mu p_i d_i + 2\alpha_\lambda p_i d_i^2 e_i, \label{eq:vjp_b}\\
  \bar{p}_i &= \alpha_\mu d_i e_i + \alpha_\lambda d_i^2 e_i^2, \nonumber\\
  \bar{r}_i &= -\lambda^* d_i^2 e_i (u_i + \alpha_\mu p_i + 2\alpha_\lambda p_i d_i e_i), \nonumber\\
  \bar{k}_i &= 2 k_i (\phi_i d_i) e_i (\alpha_\mu + \alpha_\lambda d_i e_i), \label{eq:vjp_k}\\
  \bar{g}_i &= 2\phi_i r_i \bigl(k_i^2 \bar{p}_i + \bar{r}_i\bigr). \label{eq:vjp_kg}
\end{align}
Moreover, substituting $\lambda^*\phi_i d_i = 1 - (1+\lambda^*)d_i$ cancels the leading $|g_i|^{-2}$ terms in $k_i^2\bar{p}_i + \bar{r}_i$ identically, collapsing $\bar{g}_i$ to the factored form
\begin{equation}
\begin{aligned}
  \bar{g}_i &= 2(\phi_i d_i)(r_i d_i)\,e_i\Bigl[-\lambda^* u_i + \alpha_\mu k_i^2(1{+}\lambda^*) \\
            &\qquad\qquad\qquad + \alpha_\lambda k_i^2 e_i\bigl(2(1{+}\lambda^*)d_i - 1\bigr)\Bigr],
\end{aligned}
  \label{eq:vjp_g_factored}
\end{equation}
whose prefactor satisfies the exact bound $2(\phi_i d_i)(r_i d_i) \le 2\min\bigl(\phi_i r_i,\, (\lambda^*)^{-2}\bigr)$ for every channel $i$.
\end{theorem}

Equation~\eqref{eq:vjp_g_factored} removes the naive $O(|g_i|^{-2})$ catastrophic cancellation of~\eqref{eq:vjp_kg} by pairing $\partial\phi_i/\partial g_i = 2\phi_i r_i$ analytically with $d_i^2$, passing FP64 \texttt{torch.autograd.gradcheck} while storing only $2$ FP32 scalars $(\lambda^*, \mu^*)$ per token-head row ($4.0\,\text{MiB}$ at $1\times 32\text{K}, H=16$). Note, however, that \eqref{eq:vjp_g_factored} is not uniformly bounded as $g \to 0^-$ when $\lambda^*$ itself varies: whenever two or more slow channels with $g_i \to 0^-$ disagree in $b_i$ (the regime that activates the guard), the constraint $Q(\lambda^*) \sim \sum p_i d_i^2 \sim |g|/(\lambda^*)^2 = \rho$ forces $\lambda^* = O(|g|^{1/2}) \to 0$, so $|\bar{g}_i|$ still grows as $O(|g|^{-1/2})$ (e.g., from $O(10)$ at $g=-10^{-2}$ to $O(500)$ at $g=-10^{-6}$). In practice, the finite-precision slack clamp $\mathrm{expm1}(-2g_i) \ge 10^{-6}$ (with zeroed derivative on clamped entries) and bounded training decays cap $|\bar{g}_i|$. Detached STE is the default backward mode for peak Blackwell throughput; \texttt{guard\_backward="implicit"} is implemented in eager mode and verified via FP64 \texttt{gradcheck}, whereas benchmarking its Blackwell latency/VRAM, collecting empirical training $|\bar{g}_i|$ histograms, and ablating STE vs.\ implicit VJP in end-to-end LM pretraining remain future work.

\section{Flash-GDN2: Blackwell SM100 Kernel Co-Design}
\label{sec:kernels}

Reference NVlabs~\cite{hatamizadeh2026gdn2} and FLA~\cite{yang2024fla} GDN-2 implementations execute $21$--$23$ Triton~\cite{tillet2019triton} kernel launches per training step ($8$--$9$ forward, $13$--$14$ backward) with $3{,}844\,\text{MiB}$ of dynamic HBM workspace at $1\times 32\text{K}, D=128$. \textbf{Flash-GDN2} collapses the entire stack into \textbf{4 prefill / 10 training launches} (\textbf{9} with opt-in \texttt{save\_wy=True}) in pure Python-JIT (\textbf{CuTe~DSL 4.9}~\cite{nvidia2025cutlass} for SM100/SM103 plus a zero-spill Triton fallback for SM90, zero C++/\texttt{nvcc} builds), illustrated in \Cref{fig:arch_pipeline}.

\paragraph{Production scope.}
Flash-GDN2 serves as a drop-in engine spanning: (i) \textbf{types \& shapes}: BF16/FP16/FP32 I/O with FP32 state and accumulators, $d_k, d_v \in \{32, 64, 96, 128, 256\}$, unaligned sequence lengths, and GVA ($H_V \ge H$); (ii) \textbf{training}: dense $512$--$128\text{K}$, packed multi-document varlen (\texttt{cu\_seqlens}) with GPU-only Longest-Processing-Time (LPT)~\cite{graham1969lpt} order-invariant scheduling and native \texttt{tcgen05} partial-tail kernels, fused Q/K L2-norm, fused BF16 gate Fwd+Bwd (\texttt{A\_log}, \texttt{dt\_bias}, \texttt{lower\_bound}), tensor parallelism ($\text{TP}\in\{1,2,4,8\}$)~\cite{shoeybi2019megatron}, exact multi-GPU Context Parallelism (\texttt{flash\_chunk\_gdn2\_cp}, $1$--$2$\,MB/rank constant communication), and \texttt{torch.compile(fullgraph=True)}~\cite{ansel2024pytorch2}; and (iii) \textbf{serving}: $T=1$ streaming decode with K-last $[B, H_V, V, K]$ states, continuous-batching paged indices~\cite{kwon2023pagedattention}, linear and Light-First DFS tree speculative verification ($2 \le T \le 16$)~\cite{leviathan2023speculative,cai2024medusa,li2024eagle}, tiled-16 register-resident dense decode ($17 \le T \le 512$), paged/prefix-cached \texttt{GDN2StatePool} with 256-bit CuTe~DSL rowwise FP8~E4M3~\cite{micikevicius2022fp8} checkpointing, and CUDA Graph capture/replay safety.

\begin{widefigure}[t]
  \centering
  \includegraphics[width=\linewidth]{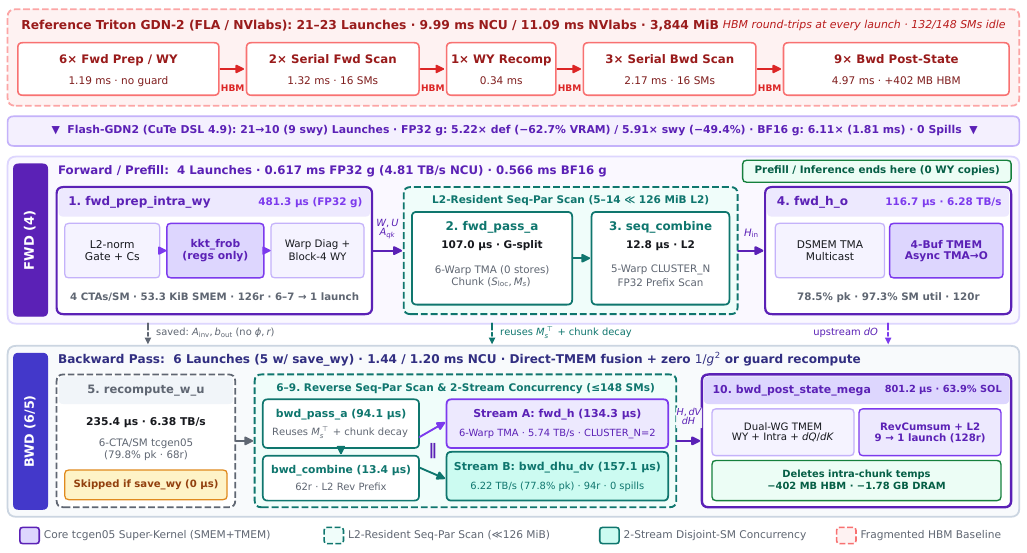}
  \caption{\textbf{Flash-GDN2 Blackwell execution pipeline vs.\ fragmented reference Triton.} Reference Triton GDN-2 (FLA/NVlabs) runs $21$--$23$ launches with HBM round-trips at every stage ($9.99$\,ms NCU / $11.09$\,ms NVlabs, $3{,}844\,\text{MiB}$ workspace, $132/148$ SMs idle in serial scans). Flash-GDN2 fuses its 3 pre-state phases (prep + register-only \texttt{kkt\_frob}, intra-chunk products, and Block-4 WY: $6$--$7\to 1$ launch), runs L2-resident associative sequence-parallel scans with 2-stream backward overlap, and collapses FLA's 9 post-state launches (10 chunk-local sub-stages) into one Dual-WG Direct-TMEM mega-kernel ($9\to 1$ launch, deleting $402\,\text{MB}$ HBM temps, $63.9\%$ L1/TEX SOL)---finishing prefill in \textbf{4 launches} and full training in \textbf{10 launches} default (\textbf{$-62.7\%$} VRAM, $1{,}432$\,MiB; \textbf{5.22$\times$} FP32 $g$) or \textbf{9 launches} with \texttt{save\_wy=True} (\textbf{$-49.4\%$} VRAM, $1{,}944$\,MiB; \textbf{5.91$\times$} FP32 $g$, \textbf{6.11$\times$} BF16 $g$) with \textbf{0} spills.}
  \label{fig:arch_pipeline}
\end{widefigure}

\subsection{NVIDIA Blackwell Execution Model (SM100 / SM103)}
The NVIDIA Blackwell datacenter family~\cite{nvidia2024blackwell}---B200/GB200 (SM100, $148$ SMs/GPU) and Blackwell Ultra B300/GB300 (SM103, $160$ SMs/GPU)---shares identical per-SM compute and memory primitives: $228$\,KiB shared memory (SMEM), $256$\,KiB Tensor Memory (\texttt{TMEM}, $512$ columns), $65{,}536$ 32-bit registers per SM, fifth-generation Tensor Cores (\texttt{tcgen05.mma}), asynchronous Tensor Memory Accelerator (TMA) bulk copies with CTA-cluster multicast across Distributed Shared Memory (DSMEM), and native \texttt{f32x2} dual-issue pipes. Flash-GDN2 targets compute capability $\ge 10$ and queries each GPU's live SM count dynamically (\texttt{multi\_processor\_count}) to scale persistent grids, sequence-parallel splits, and tile widths across Blackwell; all benchmarks in this paper run on NVIDIA B200 ($148$ SMs, $178.3$\,GiB HBM3e at $8.0$\,TB/s datasheet peak / $6.69$\,TB/s FP32 STREAM-copy reference, $2{,}250$\,TFLOP/s BF16 dense). Because chunked GDN-2 sits far below B200's $281$\,FLOPs/byte ridge point, saturating Blackwell requires eliminating HBM traffic while honoring five SM100 invariants (summarized with hardware counters---\texttt{ShEx}: excessive shared-memory wavefronts, \texttt{L2Ex}: excessive L2 sectors---in \Cref{tab:sm100_opts}):
\begin{enumerate}
  \item \textbf{Minimum \texttt{tcgen05} height ($M \ge 64$):} Single-CTA \texttt{tcgen05.mma} enforces $M \ge 64$, making $16\times 16$ sub-block triangular solves inefficient unless lifted into $64\times 64$ algebraic waves.
  \item \textbf{Early \texttt{TMEM} permit release \& async TMEM ordering:} \texttt{tmem.allocate} serializes concurrent CTAs on an SM until \texttt{tmem.relinquish\_alloc\_permit()} executes; deferring release to kernel exit caps occupancy at $1$\,CTA/SM even when register and SMEM budgets permit $2$--$4$\,CTAs/SM. Furthermore, \texttt{tcgen05.ld} (TMEM$\to$RF) and \texttt{tcgen05.st} (RF$\to$TMEM) execute asynchronously in Blackwell's tensor-memory proxy: releasing an \texttt{mbarrier}, issuing a subsequent \texttt{tcgen05.mma}, or calling \texttt{tcgen05.dealloc} without an intervening \texttt{tcgen05.wait::ld} or \texttt{tcgen05.wait::st} creates a silent race on live TMEM columns~\cite{qiang2026tensorlean}.
  \item \textbf{\texttt{TMEM} load / \texttt{SMEM} store atom pairing:} Hardware \texttt{StMatrix8x8x16bOp} pairs cleanly with \texttt{Ld16x256bOp} ($M=64$) fragments rather than $M=128$, avoiding scalar bank-conflict replays.
  \item \textbf{BF16 register lifetime \& L0 I-cache budget:} Keeping BF16 arrays live across barriers causes NVPTX to allocate 32-bit registers per element (millions of spills), while over-unrolled loop bodies ($>24$\,KiB SASS) overflow SM100's L0 instruction cache and stall warp issue.
  \item \textbf{Inter-pipe SMEM arbitration:} Even at $0$ bank conflicts ($0$ \texttt{ShEx}), simultaneous \texttt{LSU}, \texttt{UTCMMA}, and \texttt{LDGSTS} traffic contends for the SMEM crossbar, making direct-TMEM epilogue fusion essential to stay off the SMEM ceiling.
\end{enumerate}

\begin{widetable}[t]
  \centering
  \caption{\textbf{Blackwell SM100 microarchitectural bottlenecks, Flash-GDN2 kernel mechanisms, and measured B200 deltas.}}
  \label{tab:sm100_opts}
  \footnotesize
  \setlength{\tabcolsep}{4pt}
  \begin{tabularx}{\linewidth}{@{}l X X l@{}}
    \toprule
    \tablehead{Bottleneck / Stage} & \tablehead{SM100 Hardware Root Cause} & \tablehead{Flash-GDN2 Mechanism} & \tablehead{Measured B200 Impact} \\
    \midrule
    Persistent CTA cap & \texttt{tmem.allocate} serializes CTAs until exit & Early \texttt{tmem.relinquish\_alloc\_permit()} & $648 \to \mathbf{396\,\mu\text{s}}$ ($2$--$4$ CTAs/SM) \\
    Pre-state 4-CTA / \texttt{BSSY} & Extra $16$\,KiB buffers; \texttt{ptxas} $48$ \texttt{BSSY} on radial guards & Commutation~\eqref{eq:kbe_commute} + guard-aware \texttt{sG\_ext} residency & $481.3\,\mu\text{s}$ (4-CTA) / $\mathbf{457.7\,\mu\text{s}}$ (\texttt{sG\_ext}); $-132\,\mu\text{s}$ radial \\
    L0 I-cache thrashing & $2\times$ Loop-2 unroll $\to 27.4$\,KiB SASS block & Single-body Loop-2 + Dual-WG ($0$ half-loops) & \textbf{5.1$\times$} fewer \texttt{stall\_no\_instructions} \\
    \texttt{kkt\_frob} guard cost & $10+$ warp-shuffle rounds on active rows & 3-round uniform / 5-round fused butterfly & \textbf{$-740\,\mu\text{s}$} KDA-mix; $+2.0$--$2.5\%$ F+B tax \\
    $16\times 16$ solve / spills & $M\ge 64$ \texttt{tcgen05}; BF16 regs across barriers & Block-4 nilpotent~\eqref{eq:block4_exact}; $[64,2,36]$ SMEM~\eqref{eq:smem_layout} & $3.72\text{M} \to \mathbf{0}$ spills; $1.05\text{M} \to \mathbf{0}$ \texttt{ShEx} \\
    Serial $16$-SM scan & $B{=}1, H{=}16$ leaves $132/148$ SMs idle & 3-pass affine scan + 6-warp DSMEM multicast & \textbf{5.5$\times$} state scan; \textbf{6{,}282\,GB/s} \texttt{fwd\_h\_o} \\
    \texttt{bwd\_combine} spill & $4\times 4$ unroll of 48 TMA transpose descriptors & Disable inner unrolling on TMA descriptor loop & $254\text{r} \to \mathbf{62\text{r}}$, $0$ spills, $10.5 \to \mathbf{9.2\,\mu\text{s}}$ \\
    \texttt{bwd\_mega} SMEM pipe & $70\%$ L1/TEX crossbar arbitration at $0$ \texttt{ShEx} & Idle TMEM quarter + packed regs + single \texttt{LDS.64} & L1 SOL $70.0\to\mathbf{63.9\%}$, \textbf{801.2\,$\mu$s} ($369.3\,\mu\text{s}$ $D{=}64$) \\
    Decode guard \& tiled-$T$ & Cold HBM stall + Triton state reloads ($T>16$) & Warp-0 pre-barrier + 6-row ring + tiled-16 loop & \textbf{6{,}484\,GB/s} ($\approx 0\,\mu\text{s}$ tax); \textbf{5.18--5.60$\times$} vs.\ Triton \\
    Tree spec SMEM slots & BFS scratch + redundant row butterflies & Light-First DFS ($\lfloor\log_2(T{+}2)\rfloor{-}1$ slots) + Reduce-Scatter & $-62.5\%$ \texttt{sHTree}; $256.1\to\mathbf{190.4\,\mu\text{s}}$ ($B{=}64, T{=}16$) \\
    FP8 state pool & Multi-kernel PyTorch / 128b Triton passes & 256-bit \texttt{LDG/STG.256} CuTe~DSL E4M3 (34/32r) & $534 \to \mathbf{55.4\,\mu\text{s}}$ (\textbf{9.6$\times$}); \textbf{6{,}726\,GB/s} ($>$ \texttt{copy\_}) \\
    \bottomrule
  \end{tabularx}
\end{widetable}

\subsection{3-Phase Pre-State Super-Kernel, SMEM Compression \& Block-4 Solve}
Reference GDN-2 launches $6$--$7$ separate pre-state kernels ($6$ unguarded, $7$ with guard: L2-norm, cumsum/gate, guard, intra-chunk products, triangular solve, and WY factors), streaming $(q, k, g, b, A_{kk}, A_{qk})$ repeatedly through HBM. Flash-GDN2 fuses all three pre-state phases into one persistent 4-CTA/SM super-kernel (\texttt{fwd\_prep\_intra\_wy}: $592$ CTAs, $128$ threads, $126$ regs, $53.3\,\text{KiB}$ SMEM, $512/512$ TMEM columns, $0$ spills; \Cref{fig:sm100_resources}a) using \texttt{Swizzle(3,5,3)} SMEM staging and head-rotated inner tile scheduling so adjacent SMs stripe evenly across HBM3e channels and L2 partitions.

\paragraph{Full-warp guard mapping \& algebraic SMEM compression ($\to 4$\,CTAs/SM).}
Assigning one full 32-lane warp per $16$-token slice ($4$ warps/CTA, $4$ elements/lane on $D=128$ and $2$ on $D=64$) removes all intra-warp divergence inside \texttt{kkt\_frob}, halves Newton-active warps, and shrinks per-thread register arrays to $\le 126$ registers ($98.4\%$ register-file occupancy at $4$\,CTAs/SM). To fit under Blackwell's $57.0\,\text{KiB}$ ($58{,}368\,\text{B}$) 4-CTA/SM SMEM ceiling, the kernel exploits exact diagonal-scaling commutation:
\begin{equation}
  W = A_{\text{inv}}\bigl(K_{\text{be}}\,\mathrm{diag}(e^{g_{\text{mid}}})\bigr) = \bigl(A_{\text{inv}} K_{\text{be}}\bigr)\,\mathrm{diag}(e^{g_{\text{mid}}}),
  \label{eq:kbe_commute}
\end{equation}
keeping the unscaled erase-key tile $K_{\text{be}}$ resident from intra-chunk dot products through WY multiplication and applying the midpoint decay scale $e^{g_{\text{mid}}}$ only in the final register epilogue. A single $48\,\text{KiB}$ \texttt{Swizzle(3,5,3)} pool (\texttt{sPool}, six $8\,\text{KiB}$ tiles \texttt{sB0}--\texttt{sB5}) time-multiplexes all stages: Stage~1 stages $(Q, K, K_{\text{be}})$, Stage~2 aliases the $6\,\text{KiB}$ warp-local \texttt{sDiag} into dead \texttt{sB3}/\texttt{sB4} while keeping $K_{\text{be}}$ live in \texttt{sB4}--\texttt{sB5} (\texttt{sB3} on $D{=}64$), and Stage~3/4 reuses \texttt{sB0}--\texttt{sB3} for Block-4 and WY operands---deleting a $16\,\text{KiB}$ staging buffer ($8\,\text{KiB}$ on $D{=}64$) to fit $53.3\,\text{KiB} \le 57.0\,\text{KiB}$ ($4$\,CTAs/SM, $512/512$ TMEM columns, $481.3\,\mu\text{s}$ in the unified NCU trace of \Cref{tab:ncu_detail}). To eliminate Loop-2 decay re-reads without inducing compiler convergence stalls, \texttt{fwd\_prep\_intra\_wy} also supports \textbf{guard-aware SMEM residency}: an optional $2$\,CTA/SM \texttt{sG\_ext} variant allocates a disjoint $32\,\text{KiB}$ decay buffer (subsequently aliased for Stage~1$\to$3 $V/W_g$ prefetch) on $D{=}128$ FP32-$g$ \texttt{kkt\_frob}/\texttt{none} to hit the $1.000\times$ theoretical minimum DRAM read ($939.9\,\text{MB}$, $457.7\,\mu\text{s}$ in isolated NCU forward profiling), whereas on \texttt{beta\_guard} and \texttt{ellipsoid\_radial} (where SASS disassembly revealed $46$--$48$ \texttt{ptxas} \texttt{BSSY/BSYNC} convergence barriers at $2$\,CTAs/SM) staying at $4$\,CTAs/SM ($126$--$127$ regs, $0$ spills) saves $108$--$132\,\mu\text{s}$.

\paragraph{L0 I-cache fit \& round-collapsed \texttt{kkt\_frob}.}
NCU stall sampling on heterogeneous workloads revealed that $17\%$ of warp issue stalls ($6{,}567$ samples) were \texttt{stall\_no\_instructions}: unrolling the token-pair loop $2\times$ duplicated the inline \texttt{kkt\_frob} Newton body into a $27.4\,\text{KiB}$ SASS block that overflowed SM100's L0 instruction cache. Collapsing to a single shared loop body cut instruction-cache stalls by \textbf{5.1$\times$} ($6{,}567 \to 1{,}289$). Inside \texttt{kkt\_frob}, warp butterfly reductions are collapsed from $10+$ rounds to \textbf{3 rounds} on near-uniform stiffness ($r_{\max} \le 1.001\,r_{\min}$, where setting $d = (1+\lambda r)^{-1} \in (0,1)$ reduces~\eqref{eq:Q_alg} to the scalar quartic $Q(d) = d^2 V_{w0} + \frac{d^2 S_p(1+S_p)(1-\bar{b}_p)^2}{(1+d S_p)^2} = \rho$, solved via $5$ register-only scalar Newton steps with zero warp shuffles) or \textbf{5 rounds} on heterogeneous rows: one fused pre-Newton $\bar{b}_p$-shifted reduction, warm-started Newton with early-exit convergence + exact snap, and one single-round $Q_\tau$ BF16 check. Combined with cached reciprocal reuse, this cuts heterogeneous KDA-mix training latency by \textbf{$-740\,\mu\text{s}$} ($2.960 \to 2.220$\,ms).

\paragraph{Exact Block-4 / 3-Wave \texttt{tcgen05} inversion \& warp-local diagonal staging.}
Inverting the $64\times 64$ unit lower-triangular matrix $I + L$ via a naive 6-step Euler product $\prod_{m=0}^5(I + (-L)^{2^m})$ suffers catastrophic FP32 cancellation ($4.3\times 10^9$ error) on correlated slow-decay keys ($\max|L|\approx 0.95$). Partitioning $I + L = D_{\text{blk}} + L_{\text{off}}$ into four $16\times 16$ diagonal blocks $D_{\text{blk}}$ and strictly block-lower-triangular $L_{\text{off}}$, each $16\times 16$ block is inverted \emph{exactly in FP32} inside warp registers (32-lane $8\times 8 \to 16\times 16$ recursive doubling) to form $A_{\text{diag}} = D_{\text{blk}}^{-1}$, and $B = A_{\text{diag}} L_{\text{off}}$ is formed. Because $B$ is strictly block-lower-triangular with $4$ blocks, it is \textbf{nilpotent of degree 4} ($B^4 = 0$), so its inverse is \emph{algebraically exact} via
\begin{equation}
  (I + L)^{-1} = (I + B)^{-1} A_{\text{diag}} = (I + B^2)(I - B) A_{\text{diag}},
  \label{eq:block4_exact}
\end{equation}
requiring just \textbf{3 \texttt{tcgen05} Tensor Core waves}: $B^2 = B B$, $BA = B A_{\text{diag}}$, and $A_{\text{inv}} = (I + B^2)(A_{\text{diag}} - BA)$. Equation~\eqref{eq:block4_exact} achieves $1.18\times 10^{-4}$ relative error on $4\times 4\text{K}$ while lifting the solve onto SM100's native $M=64$ pipe. Inside the $6\,\text{KiB}$ bank-conflict-free warp-local diagonal tile (\texttt{sDiag}, aliased over dead \texttt{sPool} buffers, $-75\%$ Stage-1 shared stores), each lane loads its lower-triangular entry once (\textbf{$28 \to 7$ \texttt{LDS.32}}) and broadcasts via 2-cycle \texttt{SHFL.IDX} for the $8\times 8$ solve; per-warp swizzled \texttt{gAqk}/\texttt{gU}/\texttt{gW} stores further replace \textbf{6 CTA \texttt{BAR.SYNC}s} with warp-local \texttt{sync\_warp()}, overlapping write-value scaling behind Wave-3 MMAs and skipping dead TMEM drains on warp-uniform zero blocks ($481.3\,\mu\text{s}$ at $4$\,CTAs/SM in \Cref{tab:ncu_detail} and \textbf{457.7\,$\mu$s} with \texttt{sG\_ext} residency on $1\times 32\text{K}, D{=}128$; \textbf{286.5\,$\mu$s} on $D{=}64$, $0/0$ spills).

\begin{widefigure}[t]
  \centering
  \includegraphics[width=\linewidth]{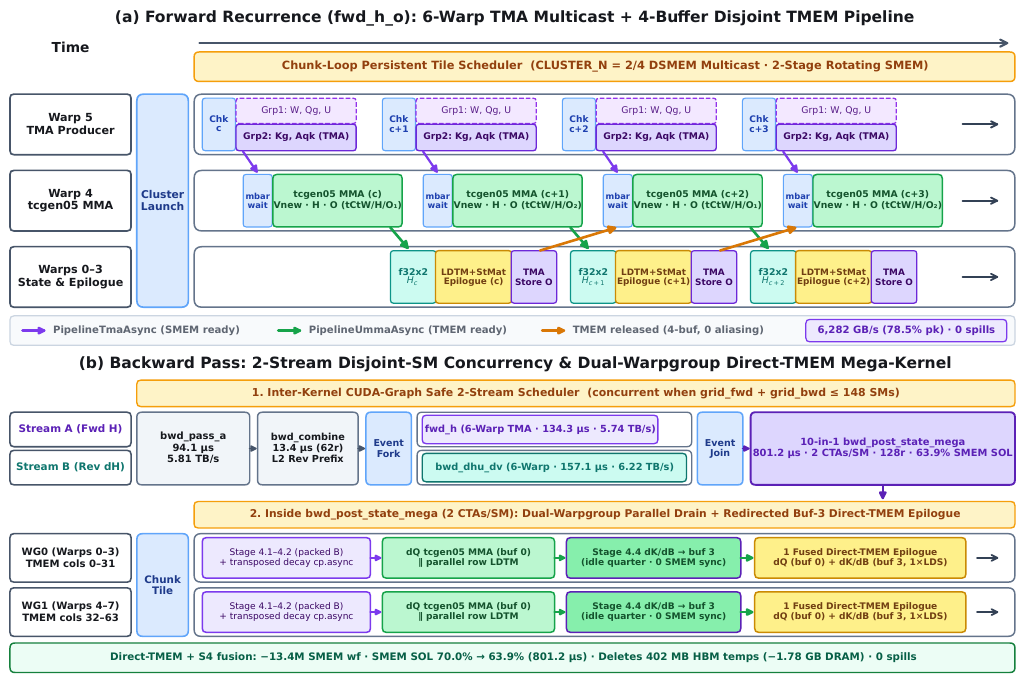}
  \caption{\textbf{Blackwell SM100 warp-specialized and dual-warpgroup execution timelines in Flash-GDN2.} \textbf{(a)} Forward recurrence (\texttt{fwd\_h\_o}): 6 specialized warps overlap asynchronous 2-group TMA CTA-cluster multicast (\texttt{CLUSTER\_N=2/4}, Warp~5), \texttt{tcgen05} MMAs (Warp~4), and \texttt{f32x2} state updates + \texttt{Ld16x256bOp}/\texttt{StMatrix8x8x16bOp} + async TMA stores (Warps~0--3). Purple arrows (\texttt{PipelineTmaAsync}) signal rotating SMEM tiles ready for MMA; green arrows (\texttt{PipelineUmmaAsync}) signal TMEM accumulators ready for drain; amber arrows release TMEM stages back across the 4-buffer disjoint TMEM ring (zero aliasing, \textbf{6{,}282\,GB/s} / $94\%$ roof). \textbf{(b)} Backward pass: \texttt{fwd\_h} and \texttt{bwd\_dhu\_dv} run concurrently on disjoint-SM streams (\texttt{Event Fork}/\texttt{Join}), followed by the 10-in-1 \texttt{bwd\_post\_state\_mega} where \texttt{WG0}/\texttt{WG1} drain disjoint TMEM halves in parallel, redirecting Stage~4.4 $dK/dB$ into idle TMEM Buffer~3 and fusing Stage~4 epilogues (\textbf{$-13.4\text{M}$} SMEM wavefronts, L1/TEX SOL $70.0\% \to \mathbf{63.9\%}$, \textbf{801.2\,$\mu$s}).}
  \label{fig:blackwell_overlap}
\end{widefigure}

\subsection{Associative Sequence-Parallel TMA Scans, Warp Overlap \& Multi-GPU CP}
On long single-sequence workloads ($B=1, T \in [32\text{K}, 128\text{K}], H=16$), serial chunk scans expose only $16$ independent chains to B200's $148$ SMs. Casting~\eqref{eq:inter_state} as the associative affine recurrence
\begin{equation}
\begin{aligned}
  H_{c+1} &= \Phi_c H_c + \Psi_c, \qquad \Psi_c = K_{g,c}^\top U_c,\\
  \Phi_c &= \mathrm{diag}(e^{\Gamma_{C-1,c}}) - K_{g,c}^\top W_c,
\end{aligned}
  \label{eq:affine_scan}
\end{equation}
Flash-GDN2 executes a zero-approximation 3-pass associative parallel prefix scan~\cite{blelloch1990prefix,smith2023s5}: \textbf{Pass~A} (\texttt{fwd\_pass\_a}, lean 6-warp TMA with zero hot-loop TMA stores) splits each sequence into $G$ segments and computes $(G{-}1)$ local states alongside $(G{-}2)$ exact segment transition matrices $M_1\dots M_{G-2}$ (setting $H_{\text{init}}=I_K, U=0$) in a single SM wave; \textbf{Pass~B} (\texttt{seq\_combine}, 5-warp \texttt{CLUSTER\_N} TMA multicast, $12.8\,\mu\text{s}$; 2-level parallel tree at $\text{TP}=8$, $1.39\times$ faster) performs exact FP32 prefix composition $S_{\text{in}}[s{+}1] \mathrel{+}= M_s S_{\text{in}}[s]$ on \textbf{L2-resident workspaces} ($5$--$14\,\text{MiB} \ll 126\,\text{MiB}$ B200 L2); and \textbf{Pass~C} reuses \texttt{fwd\_h\_o} verbatim across all $G$ segments at wide $BV \in \{64, 128\}$ ($144$ CTAs at $1\times 32\text{K}, BV{=}128$ in \Cref{tab:ncu_detail}, single wave at HBM roof). In backward, \texttt{bwd\_pass\_a} reuses the forward $M_s$ matrices (transposed) while running reverse segments concurrently on disjoint SMs ($80+48 = 128 \le 148$ SMs at $G=4$), reading compact L2-resident chunk-end decays; disabling nested unrolling across $48$ TMA transpose descriptors in \texttt{bwd\_seq\_combine} eliminated a $27.6\text{K}$-sector register spill, cutting Warp~4 from $254 \to \mathbf{62}$ regs and isolated latency from $10.46 \to \mathbf{9.15\,\mu\text{s}}$ ($13.4\,\mu\text{s}$ full-pipeline NCU, $0/0$ spills).

\paragraph{Warp-specialized 6-warp TMA + 4-buffer TMEM pipeline (\Cref{fig:blackwell_overlap}a, \Cref{fig:sm100_resources}b).}
Following Blackwell warp-specialized TMA--MMA--epilogue pipelining~\cite{guo2025sonicmoe,zadouri2026flashattention4}, \texttt{fwd\_h\_o} ($192$ threads, $120$ regs, $225.3\,\text{KiB}$ SMEM, $512/512$ TMEM columns at $BV=128$) partitions three hardware roles synchronized strictly by \texttt{PipelineTmaAsync} and \texttt{PipelineUmmaAsync} \texttt{mbarrier}s:
\begin{itemize}
  \item \textbf{Warp~5 (2-Group DSMEM TMA Producer):} Drives a 2-stage double-buffered TMA pipeline split into Group~1 ($W, Q_g, U$) and Group~2 ($K_g, A_{qk}$) with hardware \textbf{CTA Cluster Multicast (\texttt{CLUSTER\_N} $\in \{1, 2, 4\}$)}, broadcasting head-invariant tiles across $V$-slice CTAs via DSMEM from one HBM read.
  \item \textbf{Warp~4 (Dedicated \texttt{tcgen05} MMA Issuer):} Issues four $(64, BV, 16)$ \texttt{tcgen05} MMAs across \textbf{4 disjoint TMEM accumulator buffers} ($H$, $WH$, $Q_g H$, $A_{qk} V_{\text{new}}$, totaling $4\cdot BV \le 512$ columns), eliminating accumulator aliasing so chunk $c{+}1$'s first MMA overlaps chunk $c$'s epilogue drain.
  \item \textbf{Warps~0--3 (128-Thread TMEM / \texttt{f32x2} / TMA-Store Workers):} Execute zero \texttt{cp.async} and zero scalar output loads/stores in the hot loop; update FP32 state $H$ with \texttt{Ld32x32bOp}/\texttt{St32x32bOp} and packed \texttt{f32x2} dual-issue intrinsics; drain $O$ via \texttt{Ld16x256bOp} $\to$ \texttt{StMatrix8x8x16bOp} into double-buffered SMEM $\to$ async TMA bulk store; and stage initial/final FP32 states through an XOR-swizzled $8\,\text{KiB}$ SMEM tile for coalesced 128-bit transfers ($0$ \texttt{ShEx}, $0$ \texttt{L2Ex}). This sustains \textbf{6{,}282\,GB/s} ($78.5\%$ of B200's $8.0$\,TB/s peak) at $97.3\%$ SM utilization.
\end{itemize}

\paragraph{Exact Multi-GPU Context Parallelism (\texttt{flash\_chunk\_gdn2\_cp}).}
Unlike softmax Ring Attention~\cite{liu2024ringattention}, which exchanges $O(T)$ KV shards across ranks (hundreds of MB to GBs at $128\text{K}$), the associativity of~\eqref{eq:affine_scan} enables \textbf{sequence-length-independent ($O(1)$ in $T$) communication} across $P$ GPUs in a 3D $\text{CP}\times\text{TP}\times\text{DP}$ mesh. In forward, Rank~$0$ executes local \texttt{fwd\_h\_o} directly from $H_0$, interior ranks $1\dots P{-}2$ compute fixed-size shard affine summaries $(M_r, S_r)$ in a single summary launch ($76.2\,\mu\text{s}$ at $D{=}128$, $48.2\,\mu\text{s}$ at $D{=}64$ for $\text{CP}{=}4$; setting $M_r = 0$ whenever a packed-varlen document boundary falls on rank $r$ so only the trailing document propagates), and Rank~$P{-}1$ overlaps its Pass-A prefix cache behind Rank~$0$. One \texttt{all\_gather} of $(S_r, M_r)$ (\textbf{1--2\,MB/rank} regardless of $T$) followed by a $(P{-}1)$-step FP32 prefix scan $H_r^{\text{in}} = M_{r-1} H_{r-1}^{\text{in}} + S_{r-1}$ yields exact incoming states so ranks $1\dots P{-}1$ finish with Pass-C only. Backward reuses saved $M_r^\top$ with zero recomputation via $dH_{r-1}^{\text{end}} = M_r^\top dH_r^{\text{end}} + dS_r$, overlapping the asynchronous \texttt{all\_gather} of $dS_r$ behind local WY/state recomputation ($-46.3\,\mu\text{s}$).

\begin{widefigure}[t]
  \centering
  \includegraphics[width=\linewidth]{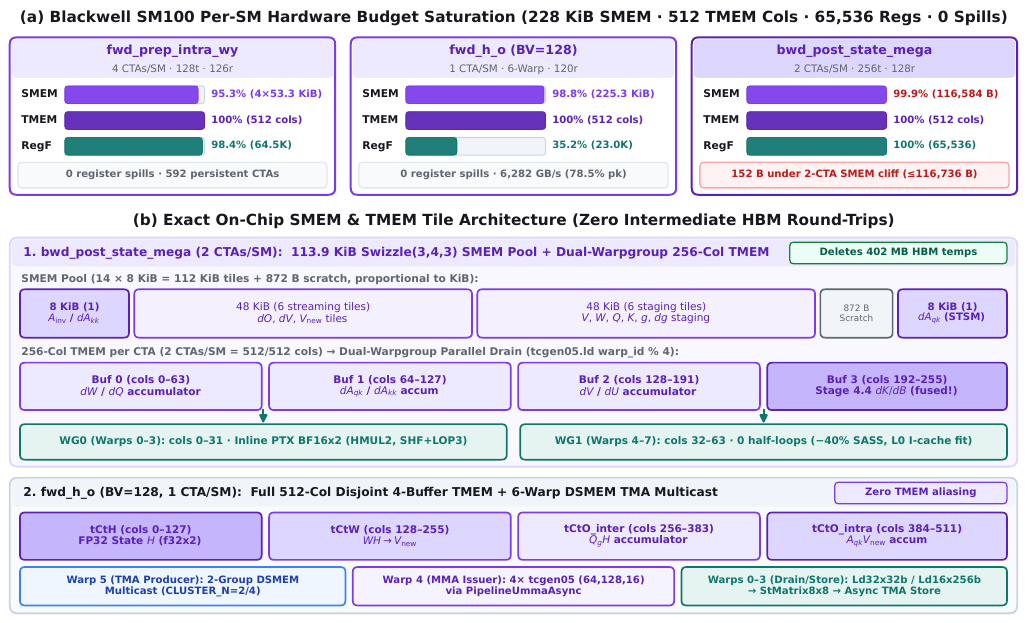}
  \caption{\textbf{Blackwell SM100 on-chip resource packing and tile/datapath architecture.} \textbf{(a)} All three core SM100 super-kernels saturate per-SM SMEM ($228$\,KiB), TMEM ($512$ cols / $256$\,KiB), and Register File ($65{,}536$ regs) budgets right up to the exact multi-CTA occupancy cliffs (\texttt{bwd\_post\_state\_mega}: $116{,}584\,\text{B} \le 116{,}736\,\text{B}$, within $152\,\text{B}$ of the 2-CTA/SM limit; $100\%$ TMEM; $100\%$ RF) with \textbf{0 register spills}. \textbf{(b)} Exact on-chip layout of \texttt{bwd\_post\_state\_mega}'s $113.9\,\text{KiB}$ \texttt{Swizzle(3,4,3)} SMEM pool + Dual-Warpgroup $256$-col TMEM drain and \texttt{fwd\_h\_o}'s full $512$-col 4-buffer disjoint TMEM.}
  \label{fig:sm100_resources}
\end{widefigure}

\subsection{2-Stream Overlap, Dual-Warpgroup Post-State Backward Mega-Kernel \& SMEM Relief}
Backward exploits overlap at two granularities (\Cref{fig:blackwell_overlap}b). \textbf{Across kernels}, whenever GPU work exceeds the cross-stream launch gate ($\ge 12{,}288$ work tiles for dense $D{=}128$, $\ge 8{,}192$ for varlen, and $\text{total\_chunks}\cdot H_V \ge 8{,}192$ for $D{=}64$---avoiding cross-stream launch overhead on tiny $\text{TP}{=}4/8$ grids), reverse recurrence (\texttt{bwd\_dhu\_dv}, $6{,}222$\,GB/s) launches first on a high-priority auxiliary stream (\texttt{hi\_stream}) concurrently with forward state recomputation (\texttt{fwd\_h}) via cached CUDA-Graph-safe fork/join events: on non-sequence-parallel shapes ($4\times 4\text{K}, 2\times 8\text{K}$), the two kernels partition disjoint SMs ($64 + 64 = 128 \le 148$ SMs with \texttt{CLUSTER\_N=2}); on sequence-parallel shapes ($1\times 32\text{K}$, \Cref{tab:ncu_detail}), \texttt{fwd\_h} ($288$ CTAs, $113.3\,\text{KiB}$ SMEM) and \texttt{bwd\_dhu\_dv} ($288$ CTAs, $105.3\,\text{KiB}$ SMEM) co-reside $1{+}1$ per SM ($218.6 \le 228\,\text{KiB}$) across two 144-SM waves. \textbf{Within kernels}, all $10$ chunk-local backward sub-stages (collapsing FLA's $9$ separate post-state kernel launches: \texttt{bwd\_wy}, \texttt{bwd\_v\_dA}, \texttt{bwd\_intra}, reverse cumsum, inline extreme-decay fallback, casts/adds, and fused Q/K L2-norm backward) fuse into one persistent 256-thread \textbf{Direct-TMEM Backward Mega-Kernel} (\texttt{bwd\_post\_state\_mega}), aliasing output-gradient buffers in-place and deleting all three intra-chunk HBM intermediates ($dA_{qk}, dA_{kk}$, and intermediate write-flow tensors---$402\,\text{MB}$ workspace eliminated and $-1{,}784\,\text{MB}$ DRAM saved at $1\times 32\text{K}$), while opt-in \texttt{save\_wy=True} skips \texttt{recompute\_w\_u} ($-235.4\,\mu\text{s}$).

\paragraph{Dual-Warpgroup TMEM drain, 152-byte SMEM packing, \& inline PTX \texttt{BF16x2} (\Cref{fig:sm100_resources}).}
Launching $256$ threads ($8$ warps) at $2$\,CTAs/SM achieves \textbf{100\% TMEM} ($256\text{ cols}\times 2 = 512/512$), \textbf{100\% Register File} ($128\text{ regs}\times 256\text{t}\times 2 = 65{,}536/65{,}536$), and \textbf{99.9\% SMEM} ($14\times 8\,\text{KiB}$ \texttt{Swizzle(3,4,3)} tiles in \texttt{sAll} $+ 872\,\text{B}$ scratch $+ 1{,}024\,\text{B}$ driver $= 116{,}584\,\text{B} \le 116{,}736\,\text{B}$, just $152\,\text{B}$ under the $114.0\,\text{KiB}$ 2-CTA/SM cliff). The $112\,\text{KiB}$ \texttt{sAll} pool aliases tiles across backward stages---reusing \texttt{T4/T5} for FP32 $dG$, \texttt{T9/T10} for FP32 $g$, and \texttt{T11} for $2\,\text{KiB}$ warp-sum scratch disjoint from next-chunk \texttt{cp.async}. Splitting \texttt{WG0} (Warps~0--3, TMEM cols $0\dots 31$) and \texttt{WG1} (Warps~4--7, cols $32\dots 63$) via Blackwell's hardware \texttt{tcgen05.ld} (\texttt{warp\_id \% 4}) datapath doubles warp occupancy to $16$\,warps/SM, eliminates duplicated half-tile loops ($\approx 40\%$ smaller SASS $\to$ L0 I-cache fit), avoids L2-norm SMEM reloads, and halves 128-bit \texttt{cp.async} and reverse-cumsum loops. Vector epilogues emit inline PTX packed \texttt{BF16x2} arithmetic (\texttt{mul.rn.bf16x2}, \texttt{SHF+LOP3}, \texttt{cvt.rn.bf16x2.f32}) and hardware \texttt{STSM} for on-chip $dA_{qk}/dA_{kk}$ tiles using 32-bit SMEM offsets to save pointer registers.

\paragraph{SMEM-pipe relief via direct-TMEM Stage-4 fusion.}
Once intermediate HBM tensors were eliminated, NCU \texttt{SpeedOfLight} proved \texttt{bwd\_post\_state\_mega} was neither DRAM-bound ($46\%$) nor compute-bound ($45\%$), but \textbf{SMEM-pipe-bound at $70.0\%$ L1/TEX utilization} due to inter-pipe \texttt{LSU}/\texttt{UTCMMA}/\texttt{LDGSTS} crossbar arbitration---even at $0$ bank conflicts. Four targeted architectural refinements relieved this crossbar bottleneck while respecting the strict $128$-register occupancy cliff (and handling unaligned dense/varlen tails via a 2-pass masked tail mode):
\begin{enumerate}
  \item \textbf{Idle TMEM-quarter redirection:} Redirecting Stage-4.4 $dK/dB$ accumulation into the idle fourth TMEM quarter (Buffer~3, cols $192$--$255$) eliminates SMEM accumulator reuse, removes a CTA sync, and fuses $dQ$ and $dK/dB$ into one direct-TMEM epilogue.
  \item \textbf{Register-packed Stage-4 operands \& MMA/LDTM overlap:} Packing scaled key/decay operands in registers with \texttt{rcp\_approx} while overlapping TMEM drains behind concurrent \texttt{tcgen05} MMAs eliminates $3.28\text{M}$ SMEM load wavefronts.
  \item \textbf{Single peer-warpgroup reduction load:} Merging Stage-4 cross-warpgroup dot-product reductions into a single peer-warpgroup 64-bit shared load halves \texttt{LDS.64} traffic and frees $2$ peak registers.
  \item \textbf{Transposed decay prefetch, barrier elision \& decoupled Stage-2B MMA:} Flipping row indexing on the second decay pass, hoisting \texttt{sDotWG}/\texttt{sAux} into Stage-3 MMA~1, and replacing the warp-0-only \texttt{i\_k==0} sync with \texttt{sync\_warp()} eliminate two CTA \texttt{BAR.SYNC}s, while issuing Stage-2B \texttt{tCtDA} MMA onto idle pipeline \texttt{p1} overlaps ahead of \texttt{f2} drain and Stage-1 TMEM commit coalescing removes an extra wait.
\end{enumerate}
Collectively, these four mechanisms remove \textbf{13.4M+ SMEM wavefronts}, lower L1/TEX utilization from \textbf{70.0\% $\to$ 63.9\%}, and bring \texttt{bwd\_post\_state\_mega} to \textbf{801.2\,$\mu$s} on $D=128$ ($128$ regs, $0$ spills; $746.8\,\mu\text{s}$ with BF16 $g$) and \textbf{369.3\,$\mu$s} on $D=64$ ($125$ regs, $0$ spills).

\paragraph{Zero-spill SMEM layout \& host-dispatch elimination.}
Three lower-level invariants guarantee $0$ spills and minimal launch overhead across all shapes: (i) calling \texttt{tmem.relinquish\_alloc\_permit()} immediately after \texttt{tmem.wait\_for\_alloc()} eliminates inter-CTA SM serialization ($648 \to 396\,\mu\text{s}$); (ii) splitting $M=128$ MMAs into two $M=64$ MMAs pairs \texttt{Ld16x256bOp} with \texttt{StMatrix8x8x16bOp} ($-17.4\,\text{KiB}$ SMEM, $1.05\text{M} \to 0$ \texttt{ShEx}), while splitting $[64,64]$ FP32 tiles into a \textbf{$[64, 2, 36]$ dual-half padded layout} (stride $72$, $+4$-float mid-pad):
\begin{equation}
  \mathrm{col}_{\text{f32}} = 8\,(t \bmod 8) + 4\,\lfloor \mathrm{grp}_8 / 4 \rfloor,
  \label{eq:smem_layout}
\end{equation}
with BF16 staging and 32-byte alignment hints eliminates $3.72\text{M}$ register spills and 8-way bank conflicts down to \textbf{0 spills / 0 \texttt{ShEx} / 0 \texttt{L2Ex}}; and (iii) pre-allocated \texttt{ctypes} dispatch buffers ($63.9 \to 4.57\,\mu\text{s}$) plus slab-packed workspaces cut short-sequence ($1\times 2\text{K}$) and $\text{TP}=8$ ($D=64$) latency by \textbf{1.84--2.06$\times$}.

\subsection{Three-Regime Midpoint-Anchored Fast-Decay Dispatch}
Factoring $e^{\Gamma_i - \Gamma_j} = e^{\Gamma_i} \cdot e^{-\Gamma_j}$ inside a $64\times 64$ BF16 GEMM overflows FP32 ($e^{88.7}$) whenever cumulative chunk decay exceeds $88$. Anchoring log-decays at the chunk midpoint $g_{\text{mid}} = \frac{1}{2}(\Gamma_0 + \Gamma_{63})$:
\begin{equation}
  e^{\Gamma_i - \Gamma_j} = e^{\Gamma_i - g_{\text{mid}}} \cdot e^{g_{\text{mid}} - \Gamma_j}
  \label{eq:midpoint}
\end{equation}
halves the maximum exponent magnitude. In base-2 units, keeping both the chunk span $(\Gamma_{0,d}-\Gamma_{63,d})/\ln 2$ and midpoint magnitude $-(\Gamma_{0,d}+\Gamma_{63,d})/\ln 2$ within $\mathrm{span}_{\lim} = 216$ bits (half-span $\le 108 < 127$ for BF16/FP32's 8-bit exponent; $\mathrm{span}_{\lim} = 20$ bits for FP16's 5-bit exponent) guarantees zero overflow or normal-range underflow. Because public GDN-2 checkpoints exhibit unbounded decays down to $g = -72.2$ (\Cref{sec:exp_stability}) and KDA uses $g = -5.0$, Flash-GDN2 dispatches automatically per chunk across three regimes (timings in \Cref{app:decay_modes}):
\begin{itemize}
  \item \textbf{Tier~1 ($64\times 64$ \texttt{tcgen05}, $g_t \ge -2.30$ in BF16):} Runs whenever $\max_d\max(\Gamma_0-\Gamma_{63}, -(\Gamma_0+\Gamma_{63}))/\ln 2 \le 216$ ($65|g_{\min}|/\ln 2 \le 216 \iff g_t \ge -2.30$; under FP16 I/O, $g_t \ge -0.21$). When fused decay is enabled with \texttt{lower\_bound} $\ge -2.30$, Flash-GDN2 enables compile-time \texttt{SAFE\_GATE=True}, stripping all runtime span checks and fallback branches for peak $64\times 64$ \texttt{tcgen05} throughput.
  \item \textbf{Tier~2 ($4\times 16$ sub-block \texttt{tcgen05}, $-9.98 \le g_t < -2.30$ in BF16):} Triggered per chunk when the 64-token span exceeds $216$ bits, tiling the chunk into $16$-token sub-blocks with zero extra SMEM. Off-diagonal block pairs use non-positive boundary anchors ($\Gamma_i - a_r \le 0, a_r - \Gamma_j \le 0$), making them unconditionally overflow-free for all $g \le 0$ and skipping blocks whose inter-block drop is $<-30$; diagonal $16\times 16$ blocks use local 16-token midpoints, extending Tensor Core safety $4.3\times$ to $|g_t| \le 9.98$ (covering KDA $g = -5.0$).
  \item \textbf{Inline SIMT fallback ($g_t < -9.98$, or single-token $|g_t| > 120$ bits):} Diagonal $16\times 16$ sub-blocks whose 16-token span still exceeds $216$ bits---as well as any chunk whose CTA-wide maximum single-step drop exceeds $120$ bits (tracked with zero extra SMEM by reusing dead \texttt{sEgnmid} scratch to prevent $\exp_2(-g_t)$ overflow inside low-span chunks)---route to an inline overflow-free SIMT loop ($0$ NaNs/Infs down to unbounded $g_t = -72.2$).
\end{itemize}

\subsection{Pre-Barrier Decode, Tree Speculative Verification \& FP8 State Pool}
For $T=1$ autoregressive decode with K-last $[B, H_V, V, K]$ FP32 states, the pure-SIMT kernel (\texttt{cute\_decode}, \Cref{alg:decode}; zero \texttt{tcgen05}/TMEM, portable across SM100/SM103/SM90) maps one warp per $K=128$ state row using native 256-bit \texttt{LDG.E.256}/\texttt{STG.E.256} and a compact 6-row XOR-swizzled \texttt{cp.async.cg.128} ring ($50.75\,\text{KiB}$ SMEM, lifting occupancy to $4$\,CTAs/SM at $63$ regs and $0$ spills). While Warps~$1$--$7$ (plus Warp~$0$'s hoisted initial prefetch) stream initial state rows into SMEM and cache $w\odot v$ in a $512\,\text{B}$ SMEM buffer (eliminating $1.05\text{M}$ redundant global loads, paired with a $256\,\text{B}$ coalesced output flush eliminating $524\text{K}$ scalar 16-bit stores), Warp~$0$ runs L2-norm, gate activation, and \texttt{kkt\_frob} purely in registers before \texttt{\_\_syncthreads()}. Inside \texttt{kkt\_frob}, reusing $\mathrm{dec} = e^g$ via branchless \texttt{rcp\_approx($\mathrm{dec}^2$)-1} for $-2g \ge 0.05$ (and a 4th-order Horner polynomial for $-2g < 0.05$) adds \textbf{zero extra SFU \texttt{exp2} instructions}, hiding guard latency behind the HBM state prefetch (no measurable overhead across $20$ trials; \Cref{sec:exp_b200}) and sustaining \textbf{6{,}484\,GB/s} ($81.1\%$ of B200's $8.0$\,TB/s peak / $97.0\%$ of the FP32 STREAM-copy reference, $157.8\,\mu$s NCU).

\begin{algorithm}[t]
\caption{Zero-Overhead Pre-Barrier Warp-0 Decode (\texttt{cute\_decode}, $K=128$, K-Last FP32 State)}
\label{alg:decode}
\begin{algorithmic}[1]
\Require Step $(q, k, v, g, b, w)$, paged state $S[\text{idx}] \in \mathbb{R}^{V \times K}$ ($T \in [1, 16]$ draft tokens), $\text{num\_accepted} \in [1, T]$.
\If{$\text{warp\_id} == 0$} \Comment{overlaps completely with HBM state prefetch}
  \State Warp-register L2-norm $(q, k)$ + fused gate $g$ + $\mathrm{dec} = e^g$
  \State Run \Cref{alg:kkt_frob} (\texttt{kkt\_frob}) via SFU-free \texttt{rcp\_approx($\mathrm{dec}^2$)-1} $\to$ SMEM
\Else
  \State Issue \texttt{cp.async.cg.128} prefetches for initial $S[v_0:v_1, :]$ into XOR-swizzled SMEM + cache $w\odot v$ ($512\,\text{B}$)
\EndIf
\State \texttt{\_\_syncthreads()} \Comment{guard latency fully hidden behind HBM prefetch}
\For{each assigned row $v$ of $S$ (2-stage row pipeline, 256-bit \texttt{LDG.E.256})}
  \For{$t = 0 \dots T-1$} \Comment{state $s \in \mathbb{R}^{128}$ stays register-resident across $T$}
    \State $s \gets s \odot \mathrm{dec}_t$;\; $\alpha \gets \text{warp\_sum}(s \odot (b_{\text{out},t} \odot k_t))$
    \State $s \gets s + k_t \cdot (\tilde{v}_{t,v} - \alpha)$;\; $o_{t,v} \gets \kappa \cdot \text{warp\_sum}(s \odot q_t)$
    \If{$t == \text{num\_accepted} - 1$} $s_{\text{acc}} \gets s$ \EndIf
  \EndFor
  \State Store $s_{\text{acc}}$ via \texttt{STG.E.256}; coalesce $o_{:,v}$ via $256\,\text{B}$ SMEM flush
\EndFor
\end{algorithmic}
\end{algorithm}

\paragraph{Light-First DFS tree verification, tiled-16 dense decode \& 256-bit CuTe~DSL FP8 state pool.}
Keeping the state row register-resident across $2 \le T \le 16$ handles linear speculative chains~\cite{leviathan2023speculative} without HBM state reloads; extending the same kernel with a register-resident \textbf{tiled-16 outer loop} (\texttt{TILED\_T=True}, $128$ regs on $D{=}128$ / $96$ regs on $D{=}64$, $0/0$ spills) replaces Triton across dense $17 \le T \le 512$ with a single HBM state read/write (\textbf{5.18--5.60$\times$} faster at $B{=}64, T{=}32/64, D{=}128$; \textbf{4.31--4.97$\times$} on $D{=}64$). For arbitrary EAGLE/Medusa draft trees~\cite{cai2024medusa,li2024eagle} (\texttt{parent\_indices}, \texttt{accepted\_leaf\_indices}), Flash-GDN2 avoids duplicate Phase-1 guard work and replaces BFS scratch with \textbf{Light-First (Heaviest-Last) DFS}: visiting lighter subtrees before releasing the parent slot for the heaviest child provably bounds live branch slots to $\lfloor\log_2(T+2)\rfloor - 1$ (proved by induction in \Cref{app:dfs_proof}: $1/2/3$ slots for $T \le 5/13/29$, cutting \texttt{sHTree} SMEM by \textbf{$-62.5\%$} at $T{=}16$ vs.\ pigeonhole $\lfloor(T{+}1)/2\rfloor = 8$, with a zero-overhead \texttt{is\_topo} fast-path and BFS fallback for non-topological trees). Paired with a \textbf{Reduce-Scatter warp reduction} across 4--8 grouped state rows ($\ge 16$-lane subwarps: $-57\%$ \texttt{SHFL}s, $-75\%$ \texttt{FADD}s and \texttt{sWV} \texttt{LDS} reads) and $4$-CTA/SM packing at $T\le 8$ ($50\,\text{KiB}$), tree verification drops to \textbf{77.8\,$\mu$s} ($T{=}8$, \textbf{1.37$\times$}) and \textbf{190.4\,$\mu$s} ($T{=}16$, \textbf{1.35$\times$}) at $B{=}64, D{=}128$ ($0/0$ spills). Finally, \texttt{GDN2StatePool} provides $O(1)$ GPU slot allocation, copy-on-write prefix caching~\cite{kwon2023pagedattention}, and \textbf{256-bit CuTe~DSL rowwise FP8~E4M3}~\cite{micikevicius2022fp8} compress/decompress kernels (\textbf{3.88$\times$} exact VRAM reduction: $512\,\text{B}\to 132\,\text{B}$/row with a 4-byte FP32 scale, $34/32$ regs, $0$ SMEM, $0$ spills, \texttt{int64} pointers; \texttt{tl.int64} Triton fallback on SM90) combining \texttt{LDG.E.256}/\texttt{STG.E.256} streaming cache hints, 2/4-row batched MLP, and hardware \texttt{cvt.rn.satfinite.e4m3x2.f32}---reaching \textbf{6{,}726\,GB/s} at $B{=}1024, D{=}128$ (faster than PyTorch \texttt{copy\_} at $6{,}240$\,GB/s) and \textbf{1.21--1.24$\times$} over Triton on small-batch and $D{=}32$ workloads.
\FloatBarrier

\section{Stability and Open-Weights LLM Validation}
\label{sec:exp_stability}

All live BF16 GPU evaluations in this section (\Cref{tab:bf16_certs}, the $64\text{K}$ trace, and the zero-retrain swaps in \Cref{tab:swap_1b3}) use the production guard configuration ($Q_0 > 1 \to \rho = 31/32$ with BF16 $Q_\tau$ snap, \Cref{alg:kkt_frob}), whereas the offline FP64 geometry audit in \Cref{tab:real_audit} evaluates exact projection onto the un-slacked boundary $Q = 1.0$ ($\epsilon = 0$, no BF16 snap): together they certify machine-precision BF16 spectral safety, reproduce the $64\text{K}$ non-normal overflow trace of KDA+~\cite{kdaplus2026}, audit the public Apache-2.0 \textbf{1.45B / 95.1B-token} pure-GDN-2 checkpoint~\cite{llmos2026gdn2}, and evaluate zero-retrain guard swaps across \textbf{four public corpora up to 128K context}. Dedicated space in \Cref{tab:real_audit}, \Cref{fig:scaling_stress}, and \Cref{sec:nemotron_placeholder} is reserved to be updated with \textbf{Nemotron GDN-2} checkpoint evaluation data. Because KDA+~\cite{kdaplus2026} already documented real-world training crashes ($3$ of $8$ pretraining runs and $4$ of $8$ post-training runs failed with NaN divergence), the core empirical question here is the \emph{expressivity and perplexity cost} of enforcing single-step non-expansiveness without altering GDN-2's architecture.

\subsection{BF16 Safety Certificates \& $T=64\text{K}$ Explosion Trace}
First, $102{,}400$ extreme synthetic BF16 rows ($d_k = 128$, random draws spanning log-uniform and bimodal decays down to $g = -100$, random unit keys, and uniform $b \in [0, 1]^{128}$) are evaluated via exact FP64 SVD of $M(b_{\text{out}}) = A(b_{\text{out}}) D$. As shown in \Cref{tab:bf16_certs}, raw GDN-2 violates $\|M\|_2 \le 1 + 10^{-5}$ on $84.43\%$ of rows (max $1.1244$), whereas \texttt{kkt\_frob} ($\epsilon = \frac{1}{32}$ plus the norm-space $Q_\tau$ snap) achieves \textbf{0.0000\% violations} (max SVD $1.0000009$, 100\% inside $[0, 1]^{128}$). Both Triton and CuTe \texttt{kkt\_frob} kernels also produce zero NaNs/Infs at a synthetic extreme-decay parity point $g = -63.61$ (max Triton--CuTe diff $= 0.000000$; distinct from the $1.45\text{B}$ checkpoint's observed minimum $g = -72.2$ below).

On the $T=64\text{K}$ aligned non-normal sequence (\Cref{fig:hero_geom}b, matching KDA+~\cite{kdaplus2026} Fig.~2b with 2-periodic worst-case slow-channel key alignment alongside fast-decay channels), \texttt{none} explodes to $4.81\times 10^{12}$ by $16\text{K}$ and overflows FP32 (\texttt{inf}) at token \textbf{49,783}. Every guard keeps the homogeneous state strictly bounded ($\le 1.0$), yet \texttt{kkt\_frob} preserves \textbf{99.3\%} of fast-channel erase contrast compared to only \textbf{7.8\%} for Su's perpendicular projection (\texttt{Su-Perp})~\cite{su2026ellipsoid} and \textbf{6.5\%} for \texttt{beta\_guard}.

\begin{table}[b]
  \centering
  \caption{\textbf{$102{,}400$-sample extreme synthetic BF16 spectral-norm certificates} ($d_k=128$, exact FP64 SVD over BF16-rounded $b_{\text{out}}$). For a matched-safety comparison, all guards project to target $\rho = 1 - \frac{1}{32}$ (whereas Su~\cite{su2026ellipsoid} projects to $Q=1$ without BF16 re-check), and \texttt{Su-Perp} is additionally equipped with Flash-GDN2's BF16 $Q_\tau$ snap (explaining why \texttt{Su-Perp} and \texttt{kkt\_frob} share max SVD $1.0000009$). Margin $\epsilon=\frac{1}{32}$ adds $+0.22\%$ median $\|\Delta M\|_2$ while cutting raw BF16 violations from $13.66\% \to 0.013\%$; the $Q_\tau$ snap eliminates the remainder to $0.0000\%$.}
  \label{tab:bf16_certs}
  \footnotesize
  \setlength{\tabcolsep}{4pt}
  \resizebox{\linewidth}{!}{%
  \begin{tabular}{lrrr}
    \toprule
    \tablehead{Guard Method} & \tablehead{Viol $>1{+}10^{-5}$} & \tablehead{Max SVD $\|M\|_2$} & \tablehead{In $[0,1]^{d_k}$} \\
    \midrule
    \texttt{none} (unconstrained) & $84.4268\%$ & $1.1243843$ & Yes \\
    \texttt{beta\_guard}~\cite{hatamizadeh2026gdn2,su2025gdn2} & $0.0000\%$ & $0.9999974$ & Yes \\
    \texttt{Su-Perp}~\cite{su2026ellipsoid} ($\rho{=}\frac{31}{32}$ + $Q_\tau$ snap) & $0.0000\%$ & $1.0000009$ & Yes \\
    \oursrow \best{\texttt{kkt\_frob}} & \best{0.0000\%} & $1.0000009$ & \best{Yes} \\
    \bottomrule
  \end{tabular}}
\end{table}

\subsection{Real-Activation Audit on Public Open-Weights GDN-2}
\begin{widetable}[t]
  \centering
  \caption{\textbf{Real-activation audit on the public $1.45\text{B}$ pure-GDN-2 language model} (FineWeb-Edu validation tokens; FP64 offline audit at exact target $Q=1.0$, $\epsilon=0$, no BF16 snap). Real GDN-2 heads span $4.20$ decades of within-head decay heterogeneity ($|g|$), placing $54.71\%$ of rows in the non-contractive region ($Q_0>1$) and causing \texttt{beta\_guard} to fire unnecessarily on $44.33\%$ of rows ($99.04\%$ total firing). All distortion medians ($\|\Delta M\|_2$), ratios, and contrast retentions for every guard (including \texttt{beta\_guard}) are evaluated strictly over the identical $54.71\%$ non-contractive row subset ($Q_0 > 1$). Because \texttt{kkt\_frob} minimizes $\|\Delta M\|_2$ within the fixed-$D$ ($b$-only) ellipsoid $\mathcal{E}_1$ by construction, its $1.00\times$ ratio serves as the fixed-$D$ optimality reference quantifying how far single-scalar line projections depart from the nearest-point optimum (note that decay-modifying \texttt{D-Clip} can achieve smaller single-step $\|\Delta M\|_2$ at the cost of truncating slow-channel memory horizons to $\approx 20$ tokens; \Cref{sec:stability}). Here \texttt{kkt\_frob} preserves $91.29\%$ of \emph{aggregate} $k^2$-weighted erase contrast~\eqref{eq:erase_contrast} ($81.35\%$ on top-50\% $|k_i|$ channels), dominated by medium/fast channels while slow channels ($|g|{<}0.01$) still contract toward $\mu$ (see synthetic band breakdown in \Cref{tab:app_band_contrast}). The bottom row is reserved to be updated with Nemotron GDN-2 checkpoint data.}
  \label{tab:real_audit}
  \footnotesize
  \setlength{\tabcolsep}{4.2pt}
  \resizebox{\linewidth}{!}{%
  \begin{tabular}{llrrrrrrr}
    \toprule
    \tablehead{Model (Audit Sample)} & \tablehead{Guard} & \tablehead{$Q_0{>}1$} & \tablehead{BG Unnec.} & \tablehead{$|g|$ Span (p50/p90)} & \tablehead{Med $\|\Delta M\|_2$} & \tablehead{Ratio (p50 / p90)} & \tablehead{$k^2$-Std} & \tablehead{Big-$k$ Std} \\
    \midrule
    \multirow{3}{*}{\makecell[l]{\textbf{1.45B} (\texttt{ckpt-95B}, $95.1\text{B}$ tok)\\$4\times 4\text{K}$ tok $\to$ 73{,}728 rows}}
      & \texttt{beta\_guard} & \multirow{3}{*}{54.71\%} & \multirow{3}{*}{\textbf{44.33\%}} & \multirow{3}{*}{\makecell[r]{4.20 / 5.94\\dec}} & 0.19070 & 3.57$\times$ / 16.87$\times$ & 3.34\% & 3.34\% \\
      & \texttt{Su-Perp}~\cite{su2026ellipsoid} & & & & 0.11399 & 2.06$\times$ / 3.94$\times$ & 38.79\% & 38.79\% \\
      & \cellcolor{brandlight}\best{\texttt{kkt\_frob}} & & & & \cellcolor{brandlight}\best{0.05085} & \cellcolor{brandlight}\best{1.00$\times$ / 1.00$\times$} & \cellcolor{brandlight}\best{91.29\%} & \cellcolor{brandlight}\best{81.35\%} \\
    \midrule
    \textbf{Nemotron GDN-2} & \multicolumn{8}{l}{\textit{Reserved --- to be updated with Nemotron GDN-2 checkpoint audit, decay-band contrast, and \texttt{kkt\_j} data.}} \\
    \bottomrule
  \end{tabular}}
\end{widetable}

\begin{widefigure}[t]
  \centering
  \includegraphics[width=\linewidth]{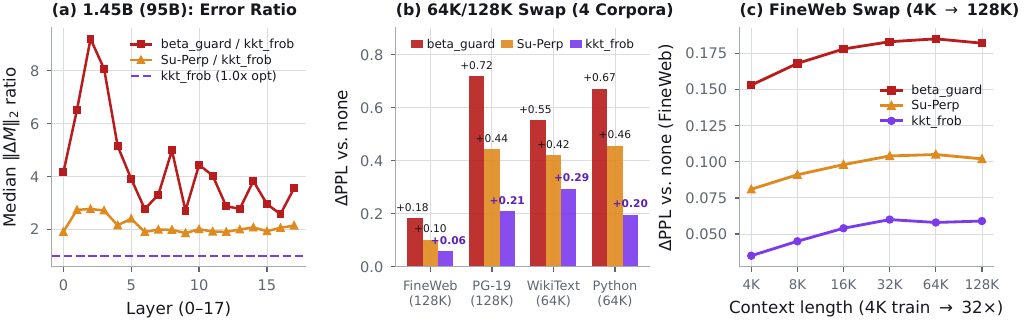}
  \caption{\textbf{Public 1.45B (95.1B-token) GDN-2 audit and multi-domain zero-retrain guard swap.} \textbf{(a)} Per-layer operator distortion ratio across all 18 layers (aggregate $3.57\times$ vs.\ \texttt{beta\_guard}, $2.06\times$ vs.\ \texttt{Su-Perp}~\cite{su2026ellipsoid}). \textbf{(b)} Zero-retrain $\Delta\text{PPL}$ across four public corpora (FineWeb-Edu and PG-19 at $128\text{K}$, WikiText-103 and Python code at $64\text{K}$; $262\text{K}$ tokens each): \texttt{kkt\_frob} cuts perplexity degradation by \textbf{1.88--3.44$\times$} vs.\ \texttt{beta\_guard} and \textbf{1.43--2.33$\times$} vs.\ \texttt{Su-Perp}. \textbf{(c)} FineWeb-Edu $\Delta\text{PPL}$ from $4\text{K}$ training context out to $128\text{K}$ ($32\times$ extrapolation).}
  \label{fig:open_1b3}
\end{widefigure}

To measure real-world operator distortion and erase selectivity without synthetic assumptions, live $(k_t, g_t, b_t)$ activations are extracted across all layers and heads on fresh FineWeb-Edu~\cite{penedo2024fineweb} validation tokens from the public Apache-2.0 checkpoint \textbf{\texttt{LLM-OS-Models/gdn2-1.3B-fineweb-edu-100b}}~\cite{llmos2026gdn2} (\texttt{checkpoint-95B}): $1.45\text{B}$ total ($1.30\text{B}$ non-emb), $18$ layers, $H=16$ heads, $D=128$ (verified directly from checkpoint tensor shapes \texttt{transformer.h.0.attn.A\_log} $= [16]$ and \texttt{o\_norm.weight} $= [128]$, despite an upstream card note listing $18$ heads), trained on \textbf{95.1B tokens} ($\text{step}=22{,}667 \times 4.19\text{M}$ tok/step, cosine schedule to $100\text{B}$, unbounded $g$ down to $-72.2$), audited on $4 \times 4{,}096 = 16{,}384$ validation tokens ($262{,}144$ rows/layer, uniformly subsampled to $4{,}096$ rows/layer $= 73{,}728$ rows).

\paragraph{Quantifying per-channel erase contrast.}
Because GDN-2's expressivity over scalar-$\beta$ delta rules arises from varying $b_i$ across channels within a head (whereas $b' \to c\mathbf{1}$ collapses to scalar erase), a row's \emph{$k^2$-weighted erase contrast} is defined as
\begin{equation}
  \sigma_{k^2}(b) \triangleq \sqrt{\sum_{i=1}^{d_k} k_i^2 \bigl(b_i - \bar{b}_{k^2}\bigr)^2}, \qquad \bar{b}_{k^2} = \sum_{i=1}^{d_k} k_i^2 b_i,
  \label{eq:erase_contrast}
\end{equation}
with \textbf{contrast retained} measured as $\operatorname{median}_{Q(b)>1}\!\bigl(\sigma_{k^2}(b')/\sigma_{k^2}(b)\bigr)\times 100\%$ over non-contractive rows ($100\%$ = full selectivity preserved; $0\%$ = scalar erase), alongside \textbf{Big-$k$ Std} (unweighted std retention on top-50\% $|k_i|$ channels). Because unweighted or $k^2$-weighted contrast could in principle be flattered by preserving fast-decay channels while collapsing slow channels toward $\mu$, \Cref{tab:app_band_contrast} (\Cref{app:scaling}) additionally evaluates \textbf{operator-weighted $e^{2g}k^2$ contrast}, \textbf{decay-band stratified contrast}, and \textbf{Su's $j$-space KKT ideal (\texttt{kkt\_j}, $r_i = \phi_i$)} across heterogeneous synthetic regimes (with real-model decay-band and \texttt{kkt\_j} numbers reserved for the upcoming Nemotron GDN-2 update).

\Cref{tab:real_audit} and \Cref{fig:open_1b3}a show:
\begin{itemize}
  \item The trained $1.45\text{B}$ GDN-2 model spontaneously develops \textbf{4.20 decades} of within-head decay heterogeneity ($5.94$ decades at p90), placing $54.71\%$ of rows in the non-contractive region $Q_0 > 1$.
  \item Because of this span, \texttt{beta\_guard} fires on $99.04\%$ of rows (\textbf{44.33\% unnecessary firing}), departing from the operator-space optimum by \textbf{3.57$\times$} median (\textbf{16.87$\times$} p90) and destroying $96.7\%$ of erase contrast~\eqref{eq:erase_contrast}. Note that because \texttt{kkt\_frob} minimizes $\|\Delta M\|_2$ by construction, its $1.00\times$ ratio is an optimality reference rather than an independent score.
  \item Even with the exact ellipsoid check, \texttt{Su-Perp}~\cite{su2026ellipsoid} incurs \textbf{2.06$\times$} median (\textbf{3.94$\times$} p90) excess fixed-$D$ distortion and loses $61.2\%$ of aggregate erase contrast, whereas \texttt{kkt\_frob} retains \textbf{91.29\%} of \emph{aggregate} $k^2$-weighted contrast (\textbf{81.35\%} on top-50\% $|k_i|$ channels). Note that this aggregate figure is dominated by medium and fast channels: under any fixed-$D$ guard, slow channels ($|g_i| < 0.01$) still contract strongly toward $\mu$ ($4.7\%$--$25.1\%$ slow-band retention in synthetic \Cref{tab:app_band_contrast}; real-checkpoint band stratification is reserved for the upcoming Nemotron GDN-2 audit).
  \item \textbf{Ablation vs.\ Su's $j$-space KKT ideal (\texttt{kkt\_j}, $r_i = \phi_i$):} Across $4{,}096$-row heterogeneous synthetic benchmarks (\Cref{tab:app_band_contrast}), solving Su's $j$-space nearest-point problem~\cite{su2026ellipsoid} ($\min \|l - j\|_2 = \|\Delta A\|_2$) with Flash-GDN2's secular-equation solver matches \texttt{kkt\_frob} ($r_i = \phi_i + 1$) to within $10^{-4}$ in \emph{both} $\|\Delta M\|_2$ and $\|\Delta A\|_2$ (median ratio $1.0000\times$), while both preserve $53$--$91\%$ $e^{2g}k^2$ contrast and beat \texttt{Su-Perp} across every decay band---confirming that the dominant gain comes from solving the nearest-point ellipsoid KKT problem in hardware rather than from the $+1$ fast-channel stiffness shift.
\end{itemize}

\subsection{Multi-Domain Zero-Retrain Guard Swap ($4\text{K} \to 128\text{K}$)}
\begin{widetable}[t]
  \centering
  \caption{\textbf{Multi-domain zero-retrain guard swap on public 1.45B (95.1B-token) GDN-2} ($4\text{K}$ training $\to 64\text{K}/128\text{K}$ inference; executed via Flash-GDN2's Blackwell CuTe~DSL kernel \texttt{flash\_chunk\_gdn2} in $4{,}096$-token streaming chunks using the TinyLlama $32\text{K}$-vocab BPE tokenizer; bold marks best among stability guards; matched $\rho=31/32$ with BF16 $Q_\tau$ snap on \texttt{Su-Perp} and \texttt{kkt\_frob}). Single-pass corpus PPLs use $262{,}144$ tokens per corpus ($2\times 128\text{K}$ FineWeb-Edu/PG-19, $4\times 64\text{K}$ WikiText-103/CodeParrot Python; $64\text{K}$ FineWeb-Edu uses $8\times 64\text{K} = 524{,}288$ tokens in \Cref{fig:open_1b3}c). Note that per-token $32\text{K}$-vocab WikiText-103 PPLs are not directly comparable to published word-level WikiText-103 numbers, and that unguarded \texttt{none} attains the lowest PPL on all four corpora (and does not diverge up to $128\text{K}$). Among stability guards, \texttt{kkt\_frob} cuts perplexity degradation by \textbf{1.88--3.44$\times$} vs.\ \texttt{beta\_guard} and \textbf{1.43--2.33$\times$} vs.\ \texttt{Su-Perp}~\cite{su2026ellipsoid}.}
  \label{tab:swap_1b3}
  \footnotesize
  \setlength{\tabcolsep}{5.0pt}
  \resizebox{\linewidth}{!}{%
  \begin{tabular}{lrrrrrr}
    \toprule
    \tablehead{Guard Swapped In} & \tablehead{FineWeb 128K} & \tablehead{PG-19 128K} & \tablehead{WikiText 64K} & \tablehead{Python 64K} & \tablehead{Max $\|S\|_F$ (FW)} & \tablehead{Swap Stress $\|S\|_F$} \\
    \midrule
    \texttt{none} (unguarded baseline) & 7.565 & 16.104 & 9.084 & 8.634 & 65.53 & 34.71 \\
    \texttt{beta\_guard}~\cite{hatamizadeh2026gdn2,su2025gdn2} & 7.747 \down{+0.182} & 16.822 \down{+0.718} & 9.636 \down{+0.552} & 9.305 \down{+0.671} & 65.46 & 62.83 \\
    \texttt{Su-Perp}~\cite{su2026ellipsoid} & 7.667 \down{+0.102} & 16.547 \down{+0.443} & 9.505 \down{+0.421} & 9.090 \down{+0.456} & 63.61 & 50.84 \\
    \oursrow \best{\texttt{kkt\_frob}} & \best{7.624} \up{+0.059} & \best{16.313} \up{+0.209} & \best{9.378} \up{+0.294} & \best{8.830} \up{+0.196} & \best{60.53} & \best{37.62} \\
    \bottomrule
  \end{tabular}}
\end{widetable}

\begin{widefigure}[t]
  \centering
  \includegraphics[width=\linewidth]{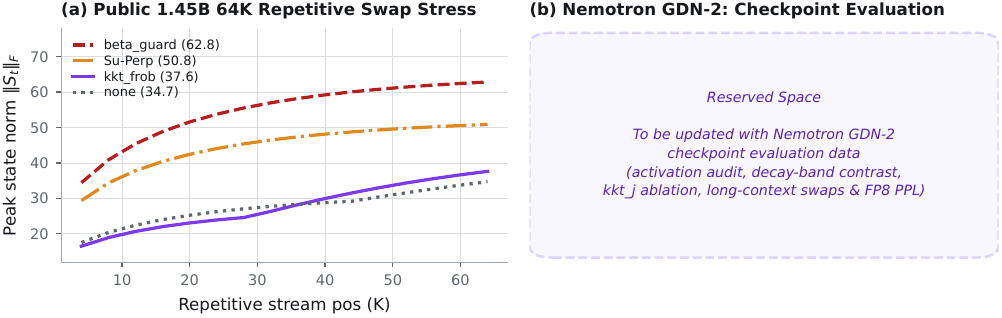}
  \caption{\textbf{Public 1.45B zero-retrain repetitive stress and reserved panel for Nemotron GDN-2 checkpoint evaluation.} \textbf{(a)} On the $64\text{K}$ repetitive 16-token motif streamed through the unguarded $1.45\text{B}$ checkpoint via zero-retrain swap, \texttt{beta\_guard} ($62.8$) and \texttt{Su-Perp} ($50.8$) accumulate $1.35$--$1.67\times$ larger state norms than \texttt{kkt\_frob} ($37.6$). \textbf{(b)} Reserved panel to be updated with Nemotron GDN-2 checkpoint evaluation data (decay-band contrast, \texttt{kkt\_j} ablation, long-context swaps, and FP8 state-pooling perplexity).}
  \label{fig:scaling_stress}
\end{widefigure}

To test how much perplexity a drop-in guard costs when inserted into an already-pretrained checkpoint without retraining, the public \textbf{1.45B / 95.1B-token} model (trained at $T=4\text{K}$) is evaluated via Flash-GDN2's Blackwell CuTe~DSL kernel (\texttt{flash\_chunk\_gdn2}, $4{,}096$-token streaming chunks, TinyLlama $32\text{K}$-vocab BPE tokenizer) up to \textbf{128K context ($32\times$ extrapolation)} across four public corpora---FineWeb-Edu~\cite{penedo2024fineweb} ($2\times 128\text{K} = 262{,}144$ tokens; $8\times 64\text{K} = 524{,}288$ tokens for the length sweep), PG-19 genuine single-book test documents~\cite{rae2020compressive} ($2\times 128\text{K} = 262{,}144$ tokens), WikiText-103~\cite{merity2017pointer} ($4\times 64\text{K} = 262{,}144$ tokens; per-token $32\text{K}$-vocab PPL, not comparable to word-level WikiText-103 scores), and CodeParrot Python source code ($4\times 64\text{K} = 262{,}144$ tokens)---plus a $64\text{K}$ repetitive-motif sequence. Because this checkpoint was trained unguarded and does not diverge out to $128\text{K}$, unguarded \texttt{none} attains the best perplexity on all four corpora and zero-retrain swaps inherently favor the minimal-perturbation guard; the benchmark specifically quantifies the \emph{retrofitting stability tax} $\Delta\text{PPL}$ when securing an existing unguarded checkpoint without retraining (single-pass corpus averages without paired bootstrap confidence intervals).

As reported in \Cref{tab:swap_1b3} and \Cref{fig:open_1b3}b--c:
\begin{itemize}
  \item \textbf{Consistent multi-domain zero-retrain PPL savings:} Relative to \texttt{beta\_guard}, \texttt{kkt\_frob} reduces zero-retrain $\Delta\text{PPL}$ by \textbf{3.08$\times$} on FineWeb-Edu $128\text{K}$, \textbf{3.44$\times$} on PG-19 $128\text{K}$, \textbf{1.88$\times$} on WikiText-103 $64\text{K}$, and \textbf{3.42$\times$} on Python code $64\text{K}$ (and by \textbf{1.43--2.33$\times$} vs.\ \texttt{Su-Perp}~\cite{su2026ellipsoid}), while holding the lowest peak state norm $\|S_t\|_F$ on every natural corpus. On a separate $24$-prompt/length Passkey NIAH check~\cite{mohtashami2023landmark} (omitted from \Cref{tab:swap_1b3} because this $4\text{K}$-pretrained base model yields $2.06$--$4.31$-nat NLLs even unguarded, indicating failed retrieval at all lengths), \texttt{kkt\_frob} likewise produces the smallest logit shift relative to \texttt{none} ($+0.058 / +0.078 / -0.001$ nats at $2\text{K}/8\text{K}/16\text{K}$ vs.\ $+0.176 / +0.183 / +0.099$ for \texttt{beta\_guard}).
  \item \textbf{Zero-retrain repetitive-stress state inflation (\Cref{fig:scaling_stress}a):} When streaming a $64\text{K}$ repetitive 16-token motif through the unguarded $1.45\text{B}$ checkpoint via zero-retrain swap (\texttt{none}: $34.7$), every guard raises state norm above unguarded \texttt{none}, with \texttt{beta\_guard} ($62.8$) and \texttt{Su-Perp} ($50.8$) accumulating $1.35$--$1.67\times$ larger state norms $\|S_t\|_F$ than \texttt{kkt\_frob} ($37.6$) because flattening fast-channel erase disrupts the pretrained erasure calibration. Note that this observation is a zero-retrain swap artifact on an unguarded checkpoint rather than a guard-trained model evaluation (and will also be evaluated on Nemotron GDN-2 checkpoints in \Cref{sec:nemotron_placeholder}).
\end{itemize}

\subsection{Nemotron GDN-2 Checkpoint Evaluation (Upcoming)}
\label{sec:nemotron_placeholder}
\begin{takeaway}[Reserved Space --- To Be Updated with Nemotron GDN-2 Data]
This subsection and the reserved panels of \Cref{fig:scaling_stress} and \Cref{tab:real_audit} are intentionally left open to be updated with \textbf{Nemotron GDN-2} checkpoint evaluation data in the next revision, covering:
\begin{itemize}
  \item Real-activation audit (non-contractive fraction $Q_0>1$, unnecessary \texttt{beta\_guard} firing, and $|g|$ decay span), operator-weighted ($e^{2g}k^2$) and decay-band stratified contrast, and \texttt{kkt\_j} vs.\ \texttt{kkt\_frob} ablation.
  \item Multi-domain zero-retrain long-context guard swaps ($64\text{K}$/$128\text{K}$ $\Delta\text{PPL}$ and peak state norms) and $64\text{K}$ repetitive-motif stress.
  \item End-to-end FP8 state-pooling perplexity evaluation on Nemotron GDN-2 checkpoints.
\end{itemize}
\end{takeaway}

\section{NVIDIA B200 Performance and Coverage Evaluation}
\label{sec:exp_b200}

\textbf{Flash-GDN2} is benchmarked on NVIDIA B200 GPUs (SM100, $148$ SMs, $178.3$\,GiB HBM3e at $8.0$\,TB/s theoretical peak / $6.69$\,TB/s FP32 STREAM-copy reference, $2{,}250$\,TFLOP/s BF16, PyTorch~2.15, CUDA~13.2) with BF16 I/O and FP32 recurrent state against \textbf{10+ baselines}: \textbf{NVIDIA cuDNN~9.26 FROST}~\cite{nvidia2026cudnnfrost} (\texttt{Gdn2FrostEngine}, \texttt{nvidia-cudnn-frontend}~1.34.0, SM100 CuTe~DSL), NVlabs official GDN-2~\cite{hatamizadeh2026gdn2}, FLA~\cite{yang2024fla} GDN-2 / GDN~\cite{yang2025gdn} / KDA~\cite{team2025kimi}, FlashKDA~\cite{moonshot2026flashkda}, FlashQLA~\cite{lin2026flashqla} (TileLang~\cite{wang2025tilelang} scalar-gate GDN), FlashAttention-4~\cite{zadouri2026flashattention4} (SM100), and CuDNN SDPA. All single-GPU latencies report warmed-up median wall-clock times via \texttt{triton.testing.do\_bench} (with L2 cache clearing between repetitions); per-kernel microarchitectural profiles use NVIDIA Nsight Compute (\texttt{ncu}, which serializes streams and flushes L2 per launch, making summed NCU durations slightly above concurrent \texttt{do\_bench} wall-clock); Tensor Parallelism and Context Parallelism timings in \Cref{tab:tp_fixed} are single-GPU per-rank measurements (head-sharded proxy for TP; single-GPU multi-rank CP simulator \texttt{flash\_chunk\_gdn2\_cp\_simulate} executing the exact CP kernels per rank, excluding inter-GPU NCCL latency), alongside the production \texttt{torch.distributed} \texttt{flash\_chunk\_gdn2\_cp} API. All Flash-GDN2 results include fused Q/K L2-norm and active \texttt{kkt\_frob} guard unless noted.

\subsection{Sequence-Length Scaling, VRAM, and Shapes}
\begin{widefigure}[t]
  \centering
  \includegraphics[width=\linewidth]{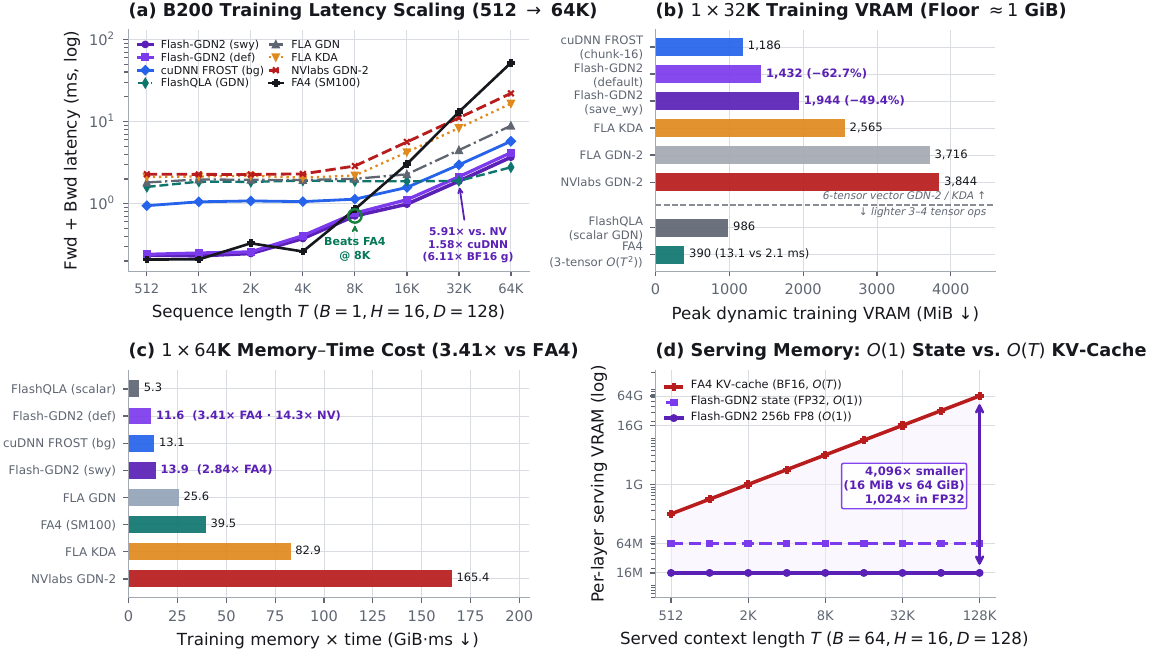}
  \caption{\textbf{NVIDIA B200 training scaling, memory footprint, memory--time cost, and serving state scaling ($H=16, D=128$, BF16 I/O).} \textbf{(a)} Forward+backward latency from $T=512$ to $64\text{K}$ (precision-matched FP32 $g$): Flash-GDN2 (\texttt{kkt\_frob}) delivers \textbf{5.22--5.28$\times$} default / \textbf{5.91--5.99$\times$} \texttt{save\_wy} speedup over NVlabs GDN-2 (up to \textbf{6.11$\times$} / \textbf{6.30$\times$} vs.\ FLA with native BF16 $g$), beats NVIDIA's Blackwell \textbf{cuDNN~9.26 FROST} (\texttt{beta\_guard}) by \textbf{1.53--1.60$\times$} across $8\text{K}$--$64\text{K}$, and pulls the linear-vs.-softmax crossover down from $32\text{K}$ to \textbf{$T=8\text{K}$}. \textbf{(b)} Peak dynamic training VRAM at $1\times 32\text{K}$: among full 6-tensor vector-gated operators, cuDNN FROST uses $1{,}186$\,MiB via chunk-16 checkpointing/recomputation, while Flash-GDN2 uses \textbf{1{,}432\,MiB} default (\textbf{$-62.7\%$} vs.\ NVlabs $3{,}844$\,MiB) and \textbf{1{,}944\,MiB} \texttt{save\_wy} (\textbf{$-49.4\%$}); FA4's $390$\,MiB reflects a 3-tensor ($q,k,v$) operator ($dq,dk,dv$ + LSE, trading $O(T^2)$ compute, $13.1$\,ms vs.\ $2.1$\,ms, for $O(T)$ training memory). \textbf{(c)} Joint training memory--time product ($\text{GiB}\cdot\text{ms}\downarrow$) at $1\times 64\text{K}$: Flash-GDN2 (\textbf{11.6\,$\text{GiB}\cdot\text{ms}$}) beats cuDNN FROST ($13.1$\,$\text{GiB}\cdot\text{ms}$), FA4 ($39.5$\,$\text{GiB}\cdot\text{ms}$, \textbf{3.41$\times$}), and NVlabs ($165.4$\,$\text{GiB}\cdot\text{ms}$, \textbf{14.3$\times$}) (lighter 4-tensor scalar-gate FlashQLA achieves $5.3$\,$\text{GiB}\cdot\text{ms}$). \textbf{(d)} Serving memory per layer ($B=64$): Flash-GDN2's constant $O(1)$ recurrent state (\textbf{64\,MiB} FP32 / \textbf{16\,MiB} 256-bit FP8) is \textbf{1{,}024$\times$--4{,}096$\times$ smaller} than FA4's linear $O(T)$ BF16 KV-cache ($64$\,GiB/layer at $T=128\text{K}$).}
  \label{fig:b200_scaling}
\end{widefigure}

\begin{widetable}[tb]
  \centering
  \caption{\textbf{End-to-end NVIDIA B200 forward (prefill) / forward+backward (training) latency (ms)} with BF16 I/O and FP32 state. NVlabs and FLA operate on FP32 $g$; all rows compare precision-matched FP32 $g$ except the shaded BF16-$g$ row at $1\times 32\text{K}$ (active \texttt{kkt\_frob} guard + fused Q/K L2-norm; \texttt{swy} = opt-in \texttt{save\_wy=True}). \textbf{cuDNN FROST}~\cite{nvidia2026cudnnfrost} runs NVIDIA's Blackwell SM100 CuTe~DSL \texttt{Gdn2FrostEngine} (\texttt{cuDNN}~9.26 / frontend~1.34.0) with matched fused Q/K L2-norm and \texttt{beta\_guard=True} (unguarded \texttt{beta\_guard=False} timings are also discussed in text). FlashQLA~\cite{lin2026flashqla} implements simpler scalar-gate GDN without vector decay or stability guard (evaluated at $D=128$, the head dimension supported by the tested TileLang build).}
  \label{tab:b200_main}
  \footnotesize
  \setlength{\tabcolsep}{2.6pt}
  \resizebox{\linewidth}{!}{%
  \begin{tabular}{lrrrrrrrrrr}
    \toprule
    \tablehead{Workload (B$\times$T, H, D)} & \tablehead{Flash-GDN2} & \tablehead{F+B (swy)} & \tablehead{cuDNN FROST} & \tablehead{NVlabs} & \tablehead{FLA GDN-2} & \tablehead{FLA KDA} & \tablehead{FLA GDN} & \tablehead{FlashQLA} & \tablehead{FA4} & \tablehead{vs.\ NV / cuDNN} \\
    \midrule
    $4\times 4\text{K},\, H{=}16,\, D{=}128$ & \best{0.281 / 1.006} & \best{0.882} & 0.289 / 1.549 & 0.985 / 4.354 & 1.29 / 4.503 & 0.80 / 2.950 & 0.55 / 1.961 & --- & 0.24 / 0.935 & \best{4.94$\times$ / 1.76$\times$} \\
    $2\times 8\text{K},\, H{=}32,\, D{=}128$ & \best{0.528 / 1.958} & \best{1.715} & 0.562 / 2.979 & 1.865 / 8.547 & 1.73 / 8.065 & 1.52 / 5.751 & 0.83 / 2.704 & 0.39 / 2.365 & 0.88 / 3.551 & \best{4.98$\times$ / 1.74$\times$} \\
    $1\times 32\text{K},\, H{=}16,\, D{=}128$ (FP32 $g$) & \best{0.617 / 2.126} & \best{1.877} & 0.656 / 2.968 & 2.642 / 11.091 & 3.33 / 11.425 & 2.33 / 8.341 & 1.19 / 4.480 & 0.34 / 1.891 & 3.36 / 13.081 & \best{5.91$\times$ / 1.58$\times$} \\
    \oursrow $1\times 32\text{K},\, H{=}16,\, D{=}128$ (BF16 $g$) & \best{0.566 / 2.063} & \best{1.814} & 0.644 / 3.006 & 2.642 / 11.091 & 3.33 / 11.425 & 2.33 / 8.341 & 1.19 / 4.480 & 0.34 / 1.891 & 3.36 / 13.081 & \best{6.11$\times$ / 1.66$\times$} \\
    $1\times 64\text{K},\, H{=}16,\, D{=}128$ & \best{1.163 / 4.168} & \best{3.674} & 1.243 / 5.751 & 5.224 / 22.025 & 6.60 / 22.708 & 4.59 / 16.544 & 2.35 / 8.885 & 0.63 / 2.770 & 13.65 / 51.867 & \best{5.99$\times$ / 1.57$\times$} \\
    $1\times 128\text{K},\, H{=}16,\, D{=}128$ & \best{2.307 / 8.511} & \best{7.518} & 2.417 / 11.304 & 10.36 / 43.869 & 13.09 / 45.230 & 9.11 / 32.965 & 4.65 / 17.66 & 1.16 / 5.427 & 54.21 / 202.45 & \best{5.84$\times$ / 1.50$\times$} \\
    Varlen $32\text{K}$ unalign (8 seq) & \best{0.697 / 2.272} & \best{2.030} & 0.619 / 3.570 & 2.137 / 8.718 & 1.87 / 8.394 & 1.65 / 6.288 & 0.89 / 3.004 & 0.49 / 1.881 & 0.65 / 2.780 & \best{4.29$\times$ / 1.76$\times$} \\
    Varlen $32\text{K}$ skewed ($D{=}128$) & \best{0.807 / 2.403} & \best{2.165} & 1.151 / 5.342 & 2.341 / 9.398 & 2.05 / 9.039 & 1.86 / 6.999 & 1.09 / 3.876 & 0.39 / 1.946 & 1.39 / 5.951 & \best{4.34$\times$ / 2.47$\times$} \\
    GVA $1\times 32\text{K},\, H{=}8,\, H_V{=}16$ & \best{0.601} / 3.378 & 3.148 & 0.655 / \best{3.031} & --- & --- & --- & 1.54 / 6.031 & 0.34 / 1.939 & 3.29 / 12.76 & \best{4.05$\times$ FA4} / 0.96$\times$ \\
    $1\times 32\text{K},\, H{=}16,\, D{=}64$ & \best{0.335 / 1.059} & \best{0.930} & 0.403 / 2.031 & 1.281 / 5.308 & 1.20 / 5.028 & 1.08 / 3.938 & 0.77 / 2.602 & --- & 2.57 / 8.374 & \best{5.71$\times$ / 2.18$\times$} \\
    $1\times 64\text{K},\, H{=}16,\, D{=}64$ & \best{0.634 / 2.037} & \best{1.790} & 0.765 / 3.951 & 2.506 / 10.518 & 2.35 / 9.962 & 2.10 / 7.785 & 1.51 / 5.147 & --- & 10.32 / 33.84 & \best{5.87$\times$ / 2.21$\times$} \\
    \bottomrule
  \end{tabular}}
\end{widetable}

\Cref{fig:b200_scaling}, \Cref{fig:b200_throughput_grid}, and \Cref{tab:b200_main} compare forward (prefill), backward, forward+backward (training), and dynamic workspace VRAM across $T \in [512, 131{,}072]$, $D \in \{64, 128\}$, GVA ($H=8, H_V=16$), and packed varlen workloads against \textbf{NVIDIA cuDNN~9.26 FROST} (\texttt{Gdn2FrostEngine}), NVlabs GDN-2, FLA (GDN, KDA, GDN-2), FlashQLA (GDN), FlashKDA (KDA), and FA4:
\begin{itemize}
  \item \textbf{Head-to-head vs.\ NVIDIA cuDNN~9.26 FROST (\texttt{Gdn2FrostEngine}, SM100 CuTe~DSL):} After verifying exact BF16 numerical parity on forward and all six gradients ($o = 0.0064$, $dq/dk/dv/dg/db/dw = 0.0059$--$0.0083$ at $2\times 512$), Flash-GDN2 (\texttt{kkt\_frob}) outperforms NVIDIA's official Blackwell CuTe~DSL cuDNN FROST engine (\texttt{beta\_guard=True}) across every dense and varlen training workload in \Cref{tab:b200_main}: \textbf{1.50--1.76$\times$} faster in $D=128$ training (\texttt{save\_wy}; \textbf{1.33--1.54$\times$} default, and \textbf{1.66$\times$} on BF16 $g$ at $1\times 32\text{K}$), \textbf{2.18--2.21$\times$} faster on $D=64$, and \textbf{1.76--2.47$\times$} faster on packed varlen $32\text{K}$---while also leading guarded prefill by \textbf{1.03--1.42$\times$} on every shape except unaligned varlen ($0.697$ vs.\ $0.619$\,ms). CUDA Graph checks confirm pure-GPU speedups without host-launch artifacts ($1\times 32\text{K}$ Graph F+B: Flash-GDN2 $2.113 / 1.882$\,ms vs.\ cuDNN $2.968$\,ms guarded / $2.499$\,ms unguarded). Remarkably, guarded Flash-GDN2 (\Cref{tab:b200_main}) even beats \emph{unguarded} cuDNN FROST (\texttt{beta\_guard=False}) in training across every dense $D=128$, $D=64$, and varlen row by \textbf{1.10--1.82$\times$} in default mode (\textbf{1.25--2.02$\times$} \texttt{save\_wy}): $1\times 128\text{K}$ ($8.511 / 7.518$ vs.\ $9.369$\,ms, $1.10\times / 1.25\times$), $1\times 32\text{K}$ ($2.126 / 1.877$ vs.\ $2.479$\,ms, $1.17\times / 1.32\times$), $1\times 32\text{K}\,D{=}64$ ($1.059 / 0.930$ vs.\ $1.596$\,ms, $1.51\times / 1.72\times$), and skewed varlen ($2.403 / 2.165$ vs.\ $4.376$\,ms, $1.82\times / 2.02\times$). A major factor is guard design: cuDNN FROST implements only NVlabs's scalar-$g_{\max}$ \texttt{beta\_guard} and recomputes it during backward, adding \textbf{+19.7\%} F+B overhead ($2.479 \to 2.968$\,ms at $1\times 32\text{K}$), whereas Flash-GDN2 executes the strictly tighter nearest-point \texttt{kkt\_frob} guard in warp registers for $+2.5\%$ F+B with zero backward recomputation. Conversely, cuDNN FROST leads on peak dynamic training VRAM via chunk-16 checkpointing/recomputation ($1{,}186$ vs.\ $1{,}432$\,MiB default at $1\times 32\text{K}\,D{=}128$; $330$ vs.\ $653$\,MiB at $D{=}64$), slightly faster \emph{unguarded} forward ($0.519$ vs.\ $0.551$\,ms unguarded Flash-GDN2 at $1\times 32\text{K}$), native chunk-16 forward speed on uniform KDA $g \sim U[-5, 0]$ ($0.657$ vs.\ $1.009$\,ms, though Flash-GDN2 still leads total F+B $2.544$ vs.\ $2.965$\,ms and wins \textbf{6.25$\times$} on unbounded $-5\,\mathrm{softplus}$ decays dipping below $-10$: $2.668$ vs.\ $16.603$\,ms), and GVA $H{=}8, H_V{=}16$ backward ($3.031$ vs.\ $3.148$\,ms guarded \texttt{swy}; $2.531$\,ms unguarded cuDNN).
  \item \textbf{Precision-matched FP32-$g$ speedups vs.\ NVlabs / FLA ($2.90$--$4.49\times$ prefill, $3.84$--$5.99\times$ training across Table~\ref{tab:b200_main}; $4.28$--$4.49\times$ / $5.22$--$5.99\times$ at $B{=}1, 32\text{K}$--$64\text{K}$) \& BF16-$g$ gains:} Across all shapes in \Cref{tab:b200_main} with precision-matched FP32 $g$, Flash-GDN2 runs $2.90$--$4.49\times$ faster in prefill and $3.84$--$5.28\times$ default ($4.29$--$5.99\times$ \texttt{save\_wy}) faster in training than NVlabs GDN-2. At $1\times 32\text{K}$ ($H=16, D=128$) with matched FP32 $g$, Flash-GDN2 runs prefill in \textbf{0.617\,ms} (\textbf{4.28$\times$} vs.\ NVlabs $2.642$\,ms, \textbf{5.40$\times$} vs.\ FLA GDN-2 $3.328$\,ms) and training in \textbf{2.126\,ms} default (\textbf{5.22$\times$} NVlabs / \textbf{5.38$\times$} FLA, \textbf{$-62.7\%$} VRAM) or \textbf{1.877\,ms} \texttt{save\_wy=True} (\textbf{5.91$\times$} NVlabs / \textbf{6.09$\times$} FLA, \textbf{$-49.4\%$} VRAM). Switching $g$ to Flash-GDN2's native BF16 storage (compared against NVlabs/FLA's FP32 $g$) trims $1\times 32\text{K}$ further to \textbf{0.566\,ms} prefill (\textbf{4.67$\times$} NVlabs / \textbf{5.88$\times$} FLA) and \textbf{2.063\,ms} default (\textbf{5.38$\times$}, \textbf{$-62.5\%$} VRAM) / \textbf{1.814\,ms} \texttt{save\_wy} (\textbf{18.1\,M\,tok/s}, \textbf{6.11$\times$} NVlabs / \textbf{6.30$\times$} FLA, \textbf{$-49.3\%$} VRAM). At $1\times 64\text{K}$ (FP32 $g$), training reaches \textbf{4.168 / 3.674\,ms} (\textbf{4.49$\times$} Fwd, \textbf{5.28$\times$ / 5.99$\times$} F+B vs.\ NVlabs, \textbf{6.18$\times$} vs.\ FLA GDN-2); at $1\times 128\text{K}$, training completes in \textbf{8.511 / 7.518\,ms} (\textbf{4.49$\times$} Fwd, \textbf{5.15$\times$ / 5.84$\times$} F+B vs.\ NVlabs, \textbf{6.02$\times$} vs.\ FLA). Crucially, whereas FA4 outpaces NVlabs and FLA GDN-2 through $16\text{K}$ and breaks even only near $32\text{K}$, Flash-GDN2 \textbf{beats FA4 already at $T=8\text{K}$} ($1\times 8\text{K}$: $0.765 / 0.708$\,ms vs.\ $0.852$\,ms; $2\times 8\text{K}, H{=}32$: $1.715$\,ms vs.\ $3.551$\,ms) and even at $4\times 4\text{K}$ ($0.882$\,ms \texttt{swy} vs.\ $0.935$\,ms), pulling the practical linear-vs.-softmax crossover down by $4\times$ while keeping $1\times 2\text{K}$ at $0.258 / 0.247$\,ms eager ($0.227 / 0.207$\,ms CUDA Graph).
  \item \textbf{Memory-vs.-speed modes (\textbf{$-62.7\%$} to \textbf{$-67.2\%$} default VRAM; \textbf{$-49.4\%$} \texttt{save\_wy}), memory--time cost, and $O(1)$ serving state:} Deleting intra-chunk HBM intermediates cuts peak dynamic training VRAM at $1\times 32\text{K}$ from $3{,}844\,\text{MiB}$ (NVlabs) to \textbf{1{,}432\,MiB} in default mode ($D=128$, \textbf{$-62.7\%$}) and from $1{,}988 \to \mathbf{653\,\text{MiB}}$ ($D=64$, \textbf{$-67.2\%$}); opt-in \texttt{save\_wy=True} caches $(W, U)$ to skip backward recomputation, using \textbf{1{,}944\,MiB} ($D=128$, \textbf{$-49.4\%$} vs.\ NVlabs). Because a 6-tensor GDN-2 layer with FP32 $g$ has a $1{,}024$\,MiB floor for $o$ and its six gradients alone (versus 3-tensor FA4's $390$\,MiB for $dq, dk, dv$ and LSE, which pays $O(T^2)$ compute to avoid chunk states), Flash-GDN2's $1{,}432$\,MiB lies near the structural lower bound for chunk-64 vector-gated recurrence (cuDNN FROST trims this to $1{,}186$\,MiB via chunk-16 recomputation at the cost of $1.40$--$1.58\times$ slower training); evaluated by joint memory--time product at $1\times 64\text{K}$ (\Cref{fig:b200_scaling}c), Flash-GDN2 (\textbf{11.6\,$\text{GiB}\cdot\text{ms}$}) outperforms cuDNN FROST ($13.1$\,$\text{GiB}\cdot\text{ms}$), FA4 ($39.5$\,$\text{GiB}\cdot\text{ms}$, \textbf{3.41$\times$}), and NVlabs ($165.4$\,$\text{GiB}\cdot\text{ms}$, \textbf{14.3$\times$}) (while lighter 4-tensor scalar-gate FlashQLA achieves $5.3$\,$\text{GiB}\cdot\text{ms}$, $2.2\times$ lower than Flash-GDN2). In serving (\Cref{fig:b200_scaling}d), Flash-GDN2's constant $O(1)$ recurrent state ($64$\,MiB FP32 / $16$\,MiB FP8 per layer at $B=64$) shrinks memory by \textbf{1{,}024$\times$--4{,}096$\times$} relative to FA4's $64$\,GiB/layer KV-cache at $T=128\text{K}$.
  \item \textbf{Varlen, GVA, $D=64$, \& specialized Blackwell baselines:} On unaligned and skewed $32\text{K}$ varlen, GPU-only LPT scheduling + native \texttt{tcgen05} partial-tail kernels deliver \textbf{2.90--3.07$\times$ Fwd / 3.84--3.91$\times$ def / 4.29--4.34$\times$ \texttt{swy}} over NVlabs (and \textbf{1.76--2.47$\times$} over cuDNN FROST). On GVA ($H=8, H_V=16$, unsupported by NVlabs/FLA GDN-2), Flash-GDN2 runs $1\times 32\text{K}$ in \textbf{0.601 / 3.378\,ms} default (\textbf{3.148\,ms} \texttt{swy}, \textbf{4.05$\times$} faster than FA4, leading cuDNN FROST on forward $0.601$ vs.\ $0.655$\,ms while cuDNN FROST edges out backward at $3.031$\,ms). Across $D=64$, training hits \textbf{0.491\,ms} \texttt{swy} on $4\times 4\text{K}$ ($2.24\times$ vs.\ cuDNN FROST $1.099$\,ms) and \textbf{5.71--5.87$\times$} \texttt{swy} over NVlabs (\textbf{2.18--2.21$\times$} over cuDNN FROST) on $1\times 32\text{K}/64\text{K}$ (\textbf{103.7 / 56.8\,M\,tok/s} Fwd/Bwd at $64\text{K}$). Against specialized Blackwell kernels (\Cref{fig:b200_throughput_grid}, \Cref{tab:b200_main}), Flash-GDN2 outperforms FlashKDA on forward across all shapes ($4.47\times$ at $32\text{K}$). Compared to scalar-gate FlashQLA (run with its default auto-tuned split-sequence settings at $D=128$, the head dimension supported by the tested TileLang build; implementing simpler rank-1 scalar-decay GDN without vector decay $g\in\mathbb{R}^D$, decoupled erase/write, or stability projection, whose internal split-sequence heuristics also give sub-linear $1.46\times$ scaling from $32\text{K}\to 64\text{K}$), FlashQLA's lighter scalar-gate forward is \textbf{1.35--2.07$\times$ faster} (about $1.80$--$1.97\times$ at $32\text{K}$--$128\text{K}$), and FlashQLA is also \textbf{1.33--1.39$\times$ faster in total F+B} at $1\times 64\text{K}$/$128\text{K}$ ($2.770 / 5.427$\,ms vs.\ $3.674 / 7.518$\,ms \texttt{swy}) and \textbf{1.62$\times$ faster on GVA} $1\times 32\text{K}$ ($1.939$ vs.\ $3.148$\,ms). Nevertheless, vector-gated Flash-GDN2 (\texttt{save\_wy}) still \textbf{beats scalar-gate FlashQLA on backward} across $1\times 8\text{K}$ ($3.17\times$), $1\times 32\text{K}$ ($1.22\times$), batched pretraining ($2\times 8\text{K}$: $1.67\times$; $4\times 4\text{K}, H{=}32$: $2.01\times$), and packed varlen ($1.07$--$1.16\times$), while matching or beating it on total F+B at $2\times 8\text{K}$ ($1.715$ vs.\ $2.365$\,ms) and $1\times 32\text{K}$ ($1.877$ vs.\ $1.891$\,ms).
\end{itemize}

\begin{widefigure}[t]
  \centering
  \includegraphics[width=\linewidth]{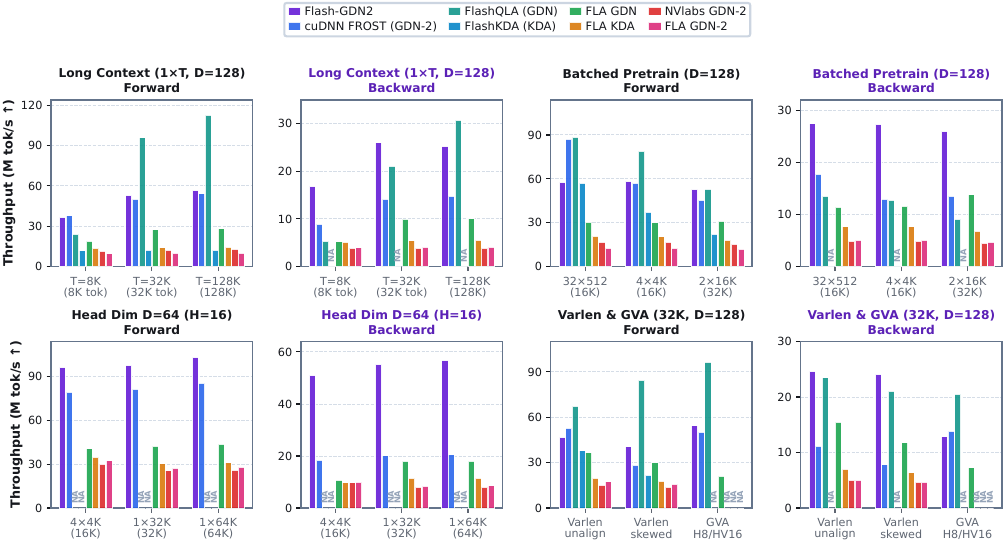}
  \caption{\textbf{Forward and backward throughput (M\,tok/s $\uparrow$) across 8 linear-attention engines on NVIDIA B200 ($H_V=16$, BF16 I/O).} Flash-GDN2 (FP32 $g$, active \texttt{kkt\_frob} guard + fused Q/K L2-norm; \texttt{save\_wy=True} on backward) is compared against Blackwell \textbf{NVIDIA cuDNN~9.26 FROST}~\cite{nvidia2026cudnnfrost} (\texttt{Gdn2FrostEngine}, \texttt{beta\_guard=True}), \textbf{FlashQLA}~\cite{lin2026flashqla} (TileLang scalar-gate rank-1 GDN, tested build at $D{=}128$), \textbf{FlashKDA}~\cite{moonshot2026flashkda} (CUTLASS KDA, forward only), Triton \textbf{FLA}~\cite{yang2024fla} (GDN, KDA, GDN-2), and official \textbf{NVlabs GDN-2}~\cite{hatamizadeh2026gdn2}; \texttt{NA} marks unsupported passes or shapes. Flash-GDN2 leads NVIDIA cuDNN FROST on backward across 11/12 workloads (up to \textbf{2.2$\times$} on $D=64$ and \textbf{2.5$\times$} on skewed varlen), leads every Triton GDN/KDA/GDN-2 engine by \textbf{2.0--6.1$\times$}, outperforms scalar-gate FlashQLA on backward for batched pretraining ($2\times 8\text{K}, 4\times 4\text{K}$), $1\times 8\text{K}$, $1\times 32\text{K}$, and packed varlen (while FlashQLA leads on scalar-gate forward, $64\text{K}/128\text{K}$ single-sequence backward, and GVA), and sustains \textbf{103.7 / 56.8\,M\,tok/s} on $D=64$.}
  \label{fig:b200_throughput_grid}
\end{widefigure}

\subsection{Fixed Token Budgets, Tensor Parallelism \& Context Parallelism}
\begin{table}[t]
  \centering
  \caption{\textbf{Fixed-token invariance ($16\text{K}/32\text{K}$ tok), single-GPU Tensor-Parallel head-sharding proxy ($\text{TP}=1\dots 8$), and single-GPU per-rank Context-Parallel simulator ($\text{CP}=2,4,8$)} on NVIDIA B200 ($D=128$, F+B ms). TP efficiencies report \texttt{Def} / \texttt{Swy}: $\text{TP}=2,4$ compare eager vs.\ eager $\text{TP}=1$ ($4.162 / 3.753$\,ms), while $\text{TP}=8$ Graph compares matched Graph vs.\ Graph $\text{TP}=1$ ($4.170 / 3.709$\,ms $\to 79.2\% / 77.9\%$; vs.\ $53\%$ eager $\text{TP}=8$). CP timings report simulated per-rank compute via \texttt{flash\_chunk\_gdn2\_cp\_simulate} (excluding NCCL; live multi-GPU $8\times$B200 NCCL validation is planned alongside Nemotron GDN-2 in the next revision).}
  \label{tab:tp_fixed}
  \scriptsize
  \setlength{\tabcolsep}{2.4pt}
  \resizebox{\linewidth}{!}{%
  \begin{tabular}{@{}lrrrrr@{}}
    \toprule
    \tablehead{Config / Sharding} & \tablehead{Default} & \tablehead{Swy} & \tablehead{NVlabs} & \tablehead{FA4} & \tablehead{Eff.\ / Ratio} \\
    \midrule
    \multicolumn{6}{@{}l}{\textit{Fixed Token Budgets ($H{=}16$)}} \\
    $32\times 512$ ($16\text{K}$ tok) & 1.011 & \best{0.887} & 4.335 & 0.323 & 4.89$\times$ NV \\
    $4\times 4\text{K}$ ($16\text{K}$ tok) & 1.006 & \best{0.882} & 4.354 & 0.935 & 4.94$\times$ NV \\
    $1\times 16\text{K}$ ($16\text{K}$ tok) & 1.112 & \best{0.986} & 5.636 & 3.040 & 5.72$\times$ NV \\
    $8\times 4\text{K}$ ($32\text{K}$ tok) & 1.969 & \best{1.707} & 8.518 & 1.861 & 4.99$\times$ NV \\
    $1\times 32\text{K}$ ($32\text{K}$ tok) & 2.126 & \best{1.877} & 11.091 & 13.081 & 5.91$\times$ NV \\
    \midrule
    \multicolumn{6}{@{}l}{\textit{Single-GPU TP Head-Sharding Proxy ($H{=}32,\, 1\times 32\text{K}$)}} \\
    \texttt{TP=1} ($H_{\text{loc}}{=}32$, eager/Graph) & 4.162 / 4.170 & 3.753 / 3.709 & --- & --- & 100.0\% \\
    \texttt{TP=2} ($H_{\text{loc}}{=}16$) & 2.131 & 1.901 & --- & --- & 97.7 / \best{98.7\%} \\
    \texttt{TP=4} ($H_{\text{loc}}{=}8$) & 1.129 & 1.015 & --- & --- & 92.2 / \best{92.5\%} \\
    \texttt{TP=8} ($H_{\text{loc}}{=}4$, Graph) & 0.658 & 0.595 & --- & --- & 79.2 / \best{77.9\%} \\
    \midrule
    \multicolumn{6}{@{}l}{\textit{Per-Rank CP Simulator ($H{=}16,\, 1\times 128\text{K}$, excl.\ NCCL)}} \\
    \texttt{CP=1} ($128\text{K}$/rank) & 8.382 & --- & --- & --- & 1.00$\times$ \\
    \texttt{CP=2} ($1$\,MB/rank, no $M_r$) & 4.231 & --- & --- & --- & \best{1.98$\times$} \\
    \texttt{CP=4} ($1.5$\,MB/rank, $+M_r$) & 3.228 & --- & --- & --- & \best{2.60$\times$} \\
    \texttt{CP=8} ($2$\,MB/rank, $+M_r$) & 1.705 & --- & --- & --- & \best{4.92$\times$} \\
    \bottomrule
  \end{tabular}}
\end{table}

Real LLM training combines constant-token pretraining mixes ($B \times T$), head-sharded tensor parallelism ($\text{TP} \in \{1, 2, 4, 8\}$), and multi-GPU Context Parallelism ($\text{CP} \in \{2, 4, 8\}$). \Cref{tab:tp_fixed} shows:
\begin{itemize}
  \item \textbf{Near-flat latency across fixed token budgets:} At a fixed $16{,}384$-token budget ($H=16, D=128$), Flash-GDN2 varies by only $10\%$ from $32\times 512$ ($1.011$ / $0.887$\,ms \texttt{swy}) to $1\times 16\text{K}$ ($1.112$ / $0.986$\,ms \texttt{swy}), while FA4 slows by $9.4\times$ ($0.323 \to 3.040$\,ms). At $32{,}768$ tokens, Flash-GDN2 stays within $1.969 \to 2.126$\,ms ($8\%$ variance) from $8\times 4\text{K}$ to $1\times 32\text{K}$.
  \item \textbf{Single-GPU $\text{TP}=1\dots 8$ head-sharding proxy:} Measuring smaller per-rank head counts on one B200 ($H_{\text{full}}=32 \to H_{\text{loc}} \in \{32, 16, 8, 4\}$ at $1\times 32\text{K}, D=128$, excluding cross-GPU all-reduce), per-rank scaling efficiency reaches \textbf{97.7 / 98.7\%} ($\text{TP}=2$, \texttt{Def}/\texttt{Swy}) and \textbf{92.2 / 92.5\%} ($\text{TP}=4$) in eager mode, and \textbf{79.2 / 77.9\%} at $\text{TP}=8$ ($0.658 / 0.595$\,ms under CUDA Graph replay vs.\ matched Graph $\text{TP}=1$ $4.170 / 3.709$\,ms, eliminating the host-launch floor that caps eager $\text{TP}=8$ near $53\%$). On $H_{\text{full}}=16$ ($\text{TP}=8, H_{\text{loc}}=2$), 2-level tree \texttt{seq\_combine} + CUDA Graphs reach \textbf{0.137\,ms} Fwd and \textbf{0.381 / 0.348\,ms} F+B (\textbf{5.4--5.6$\times$} per-rank scaling), while $D=64$ $\text{TP}=8$ reaches $0.305$\,ms.
  \item \textbf{Simulated per-rank Context Parallelism ($1$--$2$\,MB/rank constant comm) \& $\text{CP}=2$ vs.\ $\text{CP}\ge 4$ step-change:} On $T=128\text{K}$ ($H=16, D=128$), single-GPU per-rank compute timing via \texttt{flash\_chunk\_gdn2\_cp\_simulate} (executing the exact CP kernels per rank, excluding inter-GPU NCCL collectives; live multi-GPU validation on a real $8\times$B200 setup will be added alongside the Nemotron GDN-2 evaluation in the next revision) scales from $8.382$\,ms ($\text{CP}=1$) to \textbf{4.231\,ms} ($\text{CP}=2$, \textbf{1.98$\times$}, $99\%$ eff.), \textbf{3.228\,ms} ($\text{CP}=4$, \textbf{2.60$\times$}, $65\%$ eff.), and \textbf{1.705\,ms} ($\text{CP}=8$, \textbf{4.92$\times$}, $61.5\%$ eff.). The scaling cliff between $\text{CP}=2$ ($99\%$) and $\text{CP}\ge 4$ ($61.5$--$65\%$) is architectural: at $\text{CP}=2$, there are no interior ranks (only Rank~$0$ and Rank~$1$), so Rank~$0$ runs a single standard forward pass and exports only its final state $S_0$ ($1$\,MB/rank) with zero $d_k\times d_k$ transition-matrix $M_r$ computation; for $\text{CP}\ge 4$, interior ranks $1 \dots P{-}2$ must additionally compute forward affine transition summaries $(M_r, S_r)$ and reverse adjoint summaries ($2$\,MB/rank packed) before running the second local pass once incoming states arrive (where the single-launch affine summary takes $76.2 / 50.7\,\mu$s on $D=128$ and $48.2 / 41.6\,\mu$s on $D=64$ at $\text{CP}=4/8$).
\end{itemize}

\subsection{Streaming Decode ($T=1$), Tree Speculative Verification \& FP8 State Pool}
\begin{widefigure}[t]
  \centering
  \includegraphics[width=\linewidth]{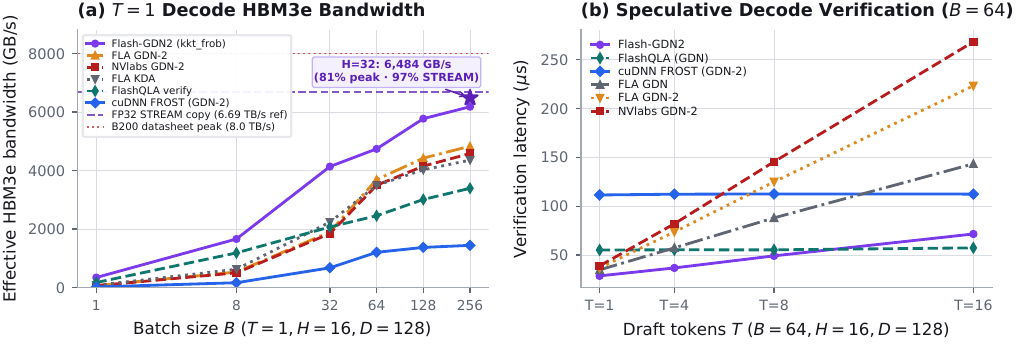}
  \caption{\textbf{Streaming decode ($T=1$) and speculative verification ($T=1\dots 16$) on NVIDIA B200.} \textbf{(a)} $T=1$ effective HBM3e bandwidth scales to $6{,}180$\,GB/s ($H=16$) and \textbf{6{,}484\,GB/s} ($H=32$: \textbf{81.1\%} of B200's $8.0$\,TB/s peak / \textbf{97.0\%} of its $6.69$\,TB/s FP32 STREAM-copy reference; \textbf{4.19$\times$} faster than cuDNN~9.26 FROST's $699.1\,\mu$s) with no statistically measurable \texttt{kkt\_frob} guard cost ($167.04 \pm 0.09\,\mu\text{s}$ vs.\ $167.24 \pm 0.09\,\mu\text{s}$ across $20$ trials on standard decode inputs). \textbf{(b)} Multi-token speculative verification ($B=64, H=16, D=128$) achieves \textbf{3.75$\times$} speedup over NVlabs ($268.3\,\mu$s) and \textbf{1.57$\times$} over cuDNN FROST ($112.4\,\mu$s) at $T=16$ ($71.6\,\mu$s).}
  \label{fig:b200_decode}
\end{widefigure}

\Cref{fig:b200_decode} evaluates $T=1$ decode and $T \in \{2,4,8,16\}$ linear speculative verification with K-last FP32 states. At $B=256, H=32, D=128$, Flash-GDN2 completes $T=1$ decode in \textbf{167.9\,$\mu$s} (\textbf{6{,}484\,GB/s} \texttt{do\_bench}; $157.8\,\mu\text{s}$ NCU at $43.9\%$ occupancy with $49.1\%$ L2 hit on warm input vectors)---reaching \textbf{81.1\% of B200 datasheet HBM3e peak} (\textbf{97.0\%} of the $6.69$\,TB/s FP32 STREAM-copy reference) and outperforming NVIDIA cuDNN~9.26 FROST ($699.1\,\mu\text{s}$ guarded / $693.2\,\mu\text{s}$ unguarded with \texttt{overwrite\_initial\_state=True}, confirmed $700.8$ vs.\ $167.3\,\mu\text{s}$ under CUDA Graph---\textbf{4.19$\times$} faster; \textbf{4.24$\times$} at $H=16$: $87.7$ vs.\ $372.0\,\mu\text{s}$), NVlabs ($222.2\,\mu\text{s}$), FLA GDN-2 ($211.4\,\mu\text{s}$), and FlashQLA verify ($303.1\,\mu\text{s}$); on $D=64$ ($B=256, H=32$), decode reaches \textbf{49.2\,$\mu$s} (\textbf{5{,}607\,GB/s}, \textbf{6.11$\times$} faster than cuDNN FROST's $300.8\,\mu\text{s}$). Across $20$ independent \texttt{do\_bench} trials at $B=256, H=32, D=128$ on standard synthetic decode inputs ($b = \sigma(0.5\,\mathcal{N}(0,1)),\, g = -0.05\,\mathrm{softplus}(\mathcal{N}(0,1))$, where $\approx 0.1\%$ of rows exceed $Q_0>1$ so Warp~$0$ executes the full pre-barrier $Q_0$ check), \texttt{kkt\_frob} measures \textbf{167.04 $\pm$ 0.09\,$\mu$s} vs.\ \textbf{167.24 $\pm$ 0.09\,$\mu$s} for \texttt{guard=none} ($\Delta = -0.20\,\mu\text{s}$), confirming no measurable guard latency penalty on this decode regime via \Cref{alg:decode} (decode overhead under high active-Newton fractions remains to be measured separately).

On linear speculative verification, Flash-GDN2 reaches \textbf{45.1\,$\mu$s} ($2.82\,\mu\text{s}$/tok) at $B=32, T=16$ (\textbf{2.26$\times$} vs.\ cuDNN FROST $102.1\,\mu\text{s}$) and \textbf{71.6\,$\mu$s} ($4.47\,\mu\text{s}$/tok) at $B=64, T=16$---\textbf{1.57$\times$} faster than cuDNN FROST ($112.4\,\mu\text{s}$), \textbf{3.75$\times$} faster than NVlabs ($268.3\,\mu\text{s}$), and \textbf{3.12$\times$} faster than FLA GDN-2 ($223.3\,\mu\text{s}$); scalar-gate FlashQLA verify ($57.4\,\mu\text{s}$ at $B=64, T=16$) leads on $T=16$ linear chains by omitting vector decay and guard projection, whereas Flash-GDN2 leads FlashQLA by $1.81\times$ on $T=1$ decode and additionally supports $D=64$ and arbitrary draft trees. Low-batch $\text{TP}=8$ spec-decode ($B=16, H=2, T=16$) runs in \textbf{11.0\,$\mu$s} NCU. Extending the register-resident kernel with a \textbf{tiled-16 outer loop} (\texttt{TILED\_T=True}, $1\times$ HBM state R/W, $128/96$ regs, $0$ spills) replaces Triton across dense $17 \le T \le 512$, accelerating $B{=}64$ by \textbf{5.18--5.60$\times$} on $D{=}128$ ($T{=}32$: $720.8 \to \mathbf{139.3\,\mu\text{s}}$; $T{=}64$: $1{,}432.1 \to \mathbf{255.9\,\mu\text{s}}$) and \textbf{4.31--4.97$\times$} on $D{=}64$ ($229.4 \to \mathbf{53.3\,\mu\text{s}}$; $458.7 \to \mathbf{92.3\,\mu\text{s}}$).

\paragraph{Light-First DFS tree verification \& 256-bit CuTe~DSL FP8 state pool.}
For arbitrary EAGLE/Medusa draft trees ($2 \le T \le 16$), Flash-GDN2's Light-First DFS + Reduce-Scatter SMEM state-tree kernel finishes in \textbf{10.3 / 14.4 / 24.5\,$\mu$s} at $B=1, T=4/8/16, D=128$ ($22.5\,\mu\text{s}$ on $D=64$), scaling to \textbf{55.4\,$\mu$s} ($B=16, T=16$, \textbf{1.40$\times$} vs.\ pigeonhole BFS), \textbf{77.8\,$\mu$s} ($B=64, T=8$, \textbf{1.37$\times$}), and \textbf{190.4\,$\mu$s} ($B=64, T=16$, \textbf{1.35$\times$} vs.\ $256.1\,\mu\text{s}$ pigeonhole BFS) at $\le 100$ regs with $0$ spills; on $D=64$, it reaches \textbf{32.8\,$\mu$s} ($B=16, T=16$) and \textbf{38.8 / 67.7\,$\mu$s} ($B=64, T=8/16$). In serving, \texttt{GDN2StatePool}'s 256-bit CuTe~DSL rowwise FP8~E4M3 kernels compress $B=256, H=16, D=128$ FP32 states from $268.4 \to \mathbf{69.2\,\text{MB}}$ (\textbf{3.88$\times$} exact VRAM reduction) in \textbf{55.4\,$\mu$s} (\textbf{6{,}099\,GB/s}, \textbf{9.6$\times$} faster than multi-kernel PyTorch) and decompress in \textbf{57.3\,$\mu$s} (\textbf{5{,}895\,GB/s}); at $B=1024$ ($1{,}073.7 \to 276.8\,\text{MB}$), compress/decompress hit \textbf{200.8 / 204.8\,$\mu$s} (\textbf{6{,}726 / 6{,}594\,GB/s}, $84.1\%$ of B200's $8.0$\,TB/s datasheet peak), outpacing PyTorch \texttt{copy\_} ($6{,}240$\,GB/s) while beating Triton by $1.21$--$1.24\times$ on small-batch and $D=32$ ($20.5 / 18.4\,\mu\text{s}$ at $B=1024, D=32$); end-to-end LM perplexity evaluation of FP8 state pooling will be added with the Nemotron GDN-2 data (\Cref{sec:exp_stability}).

\subsection{Per-Kernel NCU Runtime Breakdown \& B200 Roofline}
\begin{widefigure}[t]
  \centering
  \includegraphics[width=\linewidth]{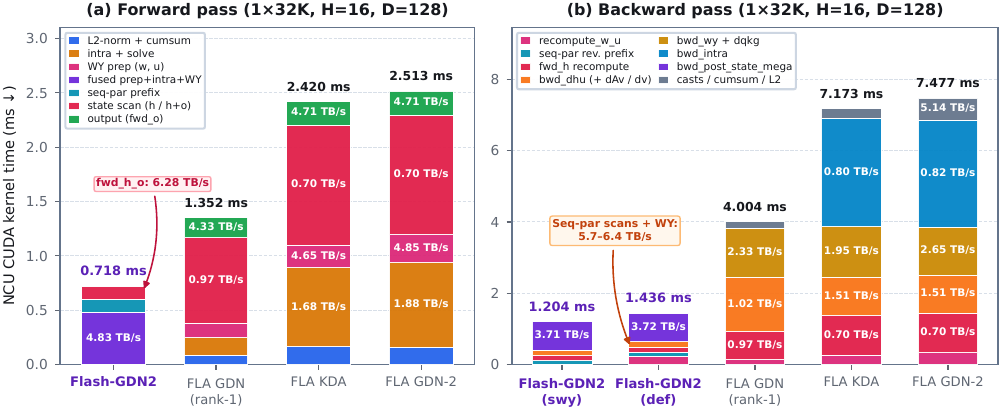}
  \caption{\textbf{Per-kernel NCU runtime and achieved HBM3e bandwidth breakdown on NVIDIA B200 at $(B, T, H, D) = (1, 32{,}768, 16, 128)$ (BF16 I/O, FP32 $g$, identical $-\mathrm{softplus}$ decays).} Total NCU kernel time is printed above each bar; achieved DRAM throughput (\texttt{dram\_\_bytes.sum / gpu\_\_time\_duration.sum}) is annotated per stage. \textbf{(a)} Forward: Flash-GDN2 (\textbf{0.718\,ms}, active \texttt{kkt\_frob}) beats rank-1 FLA GDN ($1.352\,\text{ms}$), FLA KDA ($2.420\,\text{ms}$), and FLA GDN-2 ($2.513\,\text{ms}$) by eliminating $0.70$--$0.97\,\text{TB/s}$ serial scans and fusing prep/intra/WY. \textbf{(b)} Backward: Flash-GDN2 (\texttt{swy}: \textbf{1.204\,ms}, \texttt{def}: \textbf{1.436\,ms}) skips \texttt{recompute\_w\_u}, lifts state scans to $5.7$--$6.4\,\text{TB/s}$, and collapses FLA's $4.73$--$4.97\,\text{ms}$ post-state stack into one \textbf{0.801--0.803\,ms} \texttt{bwd\_post\_state\_mega} kernel.}
  \label{fig:runtime_breakdown}
\end{widefigure}

\begin{figure}[t]
  \centering
  \includegraphics[width=\linewidth]{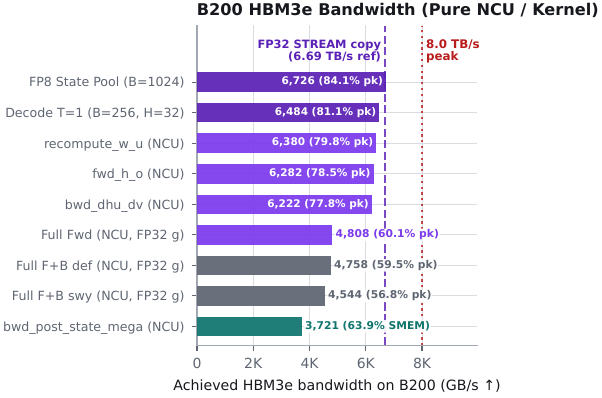}
  \caption{\textbf{B200 HBM3e bandwidth utilization on actual DRAM traffic (consistent per-kernel / pure-NCU measurements)} against B200's $8.0$\,TB/s datasheet peak (dashed line: $6.69$\,TB/s symmetric FP32 STREAM copy): 256-bit CuTe~DSL FP8 compression reaches \textbf{6{,}726\,GB/s} ($84.1\%$ peak; slightly above symmetric FP32 STREAM copy due to 4:1 read-heavy 256-bit traffic), $T=1$ decode hits \textbf{6{,}484\,GB/s} ($81.1\%$ peak), pure NCU streaming training stages reach \textbf{6{,}222--6{,}380\,GB/s} ($77.8$--$79.8\%$ peak), and pure NCU aggregate training pipelines reach \textbf{4{,}808\,GB/s} (Fwd, $3.45$\,GB / $0.718$\,ms), \textbf{4{,}758\,GB/s} (F+B default), and \textbf{4{,}544\,GB/s} (F+B \texttt{swy}, \texttt{bwd\_mega} at \textbf{63.9\%} SMEM/L1 SOL). Note that these bars measure \emph{actual} HBM traffic per kernel; for multi-stage training forward, $3.45$\,GB represents $3.21\times$ I/O amplification over the $1.07$\,GB minimum-I/O bound (see text).}
  \label{fig:b200_roofline}
\end{figure}

\paragraph{Where Triton FLA baselines spend $5.36$--$9.99\,\text{ms}$ vs.\ Flash-GDN2's $1.92$--$2.15\,\text{ms}$.}
\Cref{fig:runtime_breakdown} reports a live B200 Nsight Compute breakdown across \textbf{Flash-GDN2} (\texttt{save\_wy} and default, FP32 $g$, active \texttt{kkt\_frob}), \textbf{FLA GDN} (rank-1 scalar gate), \textbf{FLA KDA}, and \textbf{FLA GDN-2} on identical $(1, 32{,}768, 16, 128)$ BF16 inputs:
\begin{itemize}
  \item \textbf{Fragmented post-state backward ($49.7\%$ / $49.3\%$ of total F+B, $9 \to 1$ launch):} Nearly half of total NCU runtime in FLA GDN-2 ($4.97$ of $9.99\,\text{ms}$; $66.4\%$ of backward) and FLA KDA ($4.73$ of $9.59\,\text{ms}$; $66.0\%$ of backward) goes to $8$--$9$ separate post-state kernels---\texttt{bwd\_intra} ($3.00$--$3.05\,\text{ms}$ at \textbf{0.80--0.82\,TB/s}), \texttt{bwd\_wy\_dqkg\_fused} ($1.35$--$1.42\,\text{ms}$ at $1.95$--$2.65\,\text{TB/s}$), and $6$--$7$ cast/add/cumsum/L2 launches ($0.26$--$0.62\,\text{ms}$). Flash-GDN2 collapses all $9$ into one \texttt{bwd\_post\_state\_mega} launch (\textbf{0.801--0.803\,ms}, $3.72\,\text{TB/s}$, \textbf{63.9\%} L1/TEX SOL).
  \item \textbf{Serial state scans ($0.70$--$0.97\,\text{TB/s}$ vs.\ $5.7$--$6.3\,\text{TB/s}$):} All three FLA baselines run $512$-chunk sequential scans on $16$ head chains, idling $132/148$ SMs: forward \texttt{fwd\_h} stalls at \textbf{0.70\,TB/s} ($1.10\,\text{ms}$) in FLA GDN-2/KDA and \textbf{0.97\,TB/s} ($0.79\,\text{ms}$) in rank-1 FLA GDN, while backward scans take $2.17$--$2.32\,\text{ms}$. Flash-GDN2's associative TMA/cluster scans sustain \textbf{5.7--6.3\,TB/s}, cutting forward state+output to $0.24\,\text{ms}$ and backward state passes to $0.40\,\text{ms}$.
  \item \textbf{Pre-state fusion \& \texttt{save\_wy} ($6$--$7 \to 1$ launch, beating rank-1 GDN by $1.9$--$3.3\times$):} FLA GDN-2/KDA's $6$ forward prep/intra/WY kernels ($1.10$--$1.19\,\text{ms}$, unguarded; $7$ with a separate guard) fuse into one \texttt{fwd\_prep\_intra\_wy} launch ($0.481\,\text{ms}$ at $4.83\,\text{TB/s}$), while \texttt{save\_wy=True} deletes backward \texttt{recompute\_w\_u} ($0.235 \to 0.00\,\text{ms}$). Thus vector-gated Flash-GDN2 (\textbf{0.718\,ms} Fwd / \textbf{1.204\,ms} Bwd \texttt{swy}) runs \textbf{1.88$\times$ / 3.33$\times$ faster} than scalar-gated FLA GDN ($1.352 / 4.004\,\text{ms}$), \textbf{3.37$\times$ / 5.96$\times$ faster} than FLA KDA ($2.420 / 7.173\,\text{ms}$), and \textbf{3.50$\times$ / 6.21$\times$ faster} than FLA GDN-2 ($2.513 / 7.477\,\text{ms}$).
\end{itemize}

\paragraph{B200 Speed-of-Light (Roofline) analysis (\Cref{fig:b200_roofline}).}
Under the roofline model~\cite{williams2009roofline}, chunked GDN-2 executes $0.094$\,TFLOP (Fwd) and $0.326$\,TFLOP (F+B) at $1\times 32\text{K}$ ($27$--$37$\,FLOPs/byte: $27$ Fwd / $37$ F+B $\ll$ B200's $281$\,FLOPs/byte ridge point), so pure Tensor Core compute ($0.042 / 0.145$\,ms at $2{,}250$\,TFLOP/s) is never the bottleneck; speed is set by HBM3e bandwidth ($8.0$\,TB/s datasheet peak; $6.69$\,TB/s symmetric FP32 STREAM-copy reference) and on-chip SMEM-pipe throughput:
\begin{itemize}
  \item \textbf{Streaming Decode \& FP8 State Pool ($81.1$--$84.1\%$ HBM3e peak):} Moving the unavoidable $1.09$\,GB FP32 state R+W + vectors takes \textbf{167.9\,$\mu$s} (\textbf{6{,}484\,GB/s}, $81.1\%$ datasheet peak / $97.0\%$ of the symmetric FP32 STREAM-copy reference), while 256-bit CuTe~DSL FP8 compression reaches \textbf{6{,}726\,GB/s} ($84.1\%$ datasheet peak, slightly exceeding symmetric FP32 STREAM copy at $6{,}690$\,GB/s because asymmetric 4:1 read-heavy 256-bit streaming traffic avoids symmetric read/write turnaround) at $B=1024$.
  \item \textbf{Pure NCU Training Bandwidth ($77.8$--$79.8\%$ peak on streaming stages; $56.8$--$60.1\%$ aggregate):} Using consistent pure NCU hardware counters (\Cref{tab:ncu_detail}, cold-L2 DRAM bytes divided by NCU kernel duration without mixing warm \texttt{do\_bench} timings), streaming stages---\texttt{bwd\_dhu\_dv} ($6{,}222$\,GB/s), \texttt{fwd\_h\_o} ($6{,}282$\,GB/s), and \texttt{recompute\_w\_u} ($6{,}380$\,GB/s)---sustain \textbf{77.8--79.8\%} of B200's $8.0$\,TB/s peak (\textbf{93--95\%} of FP32 STREAM copy). Across the full multi-kernel pipelines under pure NCU, Flash-GDN2 sustains \textbf{4{,}808\,GB/s} for forward ($3.45$\,GB / $0.718$\,ms, $60.1\%$ peak), \textbf{4{,}758\,GB/s} for default F+B ($10.24$\,GB / $2.153$\,ms, $59.5\%$ peak), and \textbf{4{,}544\,GB/s} for \texttt{save\_wy} F+B ($8.75$\,GB / $1.925$\,ms, $56.8\%$ peak; compared to $1{,}856$\,GB/s for FLA GDN-2). The remaining per-kernel gap to streaming speed resides in \texttt{bwd\_post\_state\_mega} ($801.2\,\mu$s, lowered to \textbf{63.9\%} L1/TEX SMEM SOL at $0$ bank conflicts).
  \item \textbf{Per-kernel HBM utilization vs.\ algorithmic I/O amplification:} High raw GB/s on multi-stage chunked recurrences measures per-launch HBM saturation, \emph{not} proximity to a single-pass minimum-I/O lower bound. At $1\times 32\text{K}, H=16, D=128$ (FP32 $g$), reading $(q,k,v,w,b)$ and writing $o$ in BF16 ($6\times 134.2$\,MB) plus reading FP32 $g$ ($268.4$\,MB) sets a theoretical minimum forward I/O of \textbf{1.074\,GB} ($\approx 0.134$--$0.140$\,ms hardware lower bound at $7.7$--$8.0$\,TB/s). Flash-GDN2's 4-stage chunked WY forward instead transfers \textbf{3.451\,GB} under cold-L2 NCU (\Cref{tab:ncu_detail})---\textbf{3.21$\times$ I/O amplification} from materializing cross-stage chunk intermediates (\texttt{w\_wy}, \texttt{u\_wy}, \texttt{g\_cum}, normalized keys, guarded $b$, and segment summaries) and saving training activations for backward. Relative to the $1.074$\,GB minimum, Flash-GDN2's $0.617$\,ms warm forward ($0.718$\,ms cold-L2 NCU) achieves \textbf{1.74\,TB/s} effective minimum-I/O bandwidth ($\approx 4.4\times$ above the $0.140$\,ms no-intermediate lower bound; comparable to cuDNN~9.26 FROST's $0.519$--$0.600$\,ms), confirming substantial remaining headroom for future cross-stage fusion even while individual launches already saturate HBM3e.
\end{itemize}

\begin{widetable}[t]
  \centering
  \caption{\textbf{Launch-by-launch live B200 NCU microarchitecture breakdown ($1\times 32\text{K}, H=16, D=128$ F+B, FP32 $g$, matching \Cref{fig:runtime_breakdown}).} Forward transfers $3{,}451$\,MB across 4 stages vs.\ the $1{,}074$\,MB theoretical minimum forward I/O ($3.21\times$ I/O amplification; see \S\ref{sec:exp_b200} roofline analysis). In the dedicated \texttt{save\_wy} NCU run (skipping Bwd~5), total kernel time is $1{,}924.6\,\mu\text{s}$ ($8{,}746\,\text{MB}$ DRAM); BF16 $g$ reduces DRAM to $8{,}096\,\text{MB}$ ($746.8\,\mu\text{s}$ \texttt{bwd\_mega}). Every audited kernel across all production suites ($D{=}128/64$, fused gate, KDA, CP, decode, tree spec, FP8) registers $\le 164$ regs and \textbf{0 spills / 0 \texttt{ShEx} / 0 \texttt{L2Ex}}.}
  \label{tab:ncu_detail}
  \footnotesize
  \setlength{\tabcolsep}{4.0pt}
  \resizebox{\linewidth}{!}{%
  \begin{tabular}{llrrrrrrrr}
    \toprule
    \tablehead{Stage} & \tablehead{Kernel} & \tablehead{Time ($\mu$s)} & \tablehead{DRAM (MB)} & \tablehead{BW (GB/s)} & \tablehead{Regs} & \tablehead{SMEM (KiB)} & \tablehead{Grid / Blk} & \tablehead{Spills} & \tablehead{\texttt{ShEx}/\texttt{L2Ex}} \\
    \midrule
    Fwd 1 & \texttt{fwd\_prep\_intra\_wy} (3-phase + \texttt{kkt}) & 481.3 & 2,322.2 & 4,825 & 126 & 53.3 & 592 / 128 & 0 & 0 / 0 \\
    Fwd 2 & \texttt{fwd\_pass\_a} (Seq-par segment scan) & 107.0 & 379.8 & 3,551 & 131 & 113.3 & 240 / 192 & 0 & 0 / 0 \\
    Fwd 3 & \texttt{seq\_combine} (5-Warp TMA multicast) & 12.8 & 15.8 & 1,231 & 160 & 193.3 & 64 / 160 & 0 & 0 / 0 \\
    Fwd 4 & \texttt{fwd\_h\_o} (6-Warp TMA + 4-buf TMEM) & 116.7 & 733.1 & \best{6,282} & 120 & 225.3 & 144 / 192 & 0 & 0 / 0 \\
    \midrule
    Bwd 5 & \texttt{recompute\_w\_u} \gray{(skipped if \texttt{save\_wy})} & 235.4 & 1,501.9 & \best{6,380} & 68 & 25.8 & 8192 / 128 & 0 & 0 / 0 \\
    Bwd 6 & \texttt{bwd\_pass\_a} (Reverse segment scan) & 94.1 & 546.2 & 5,806 & 164 & 105.3 & 256 / 192 & 0 & 0 / 0 \\
    Bwd 7 & \texttt{fwd\_h} (2-stream state recompute) & 134.3 & 771.0 & 5,740 & 122 & 113.3 & 288 / 192 & 0 & 0 / 0 \\
    Bwd 8 & \texttt{bwd\_seq\_combine} (Reverse combine) & 13.4 & 15.8 & 1,172 & 62 & 193.3 & 64 / 160 & 0 & 0 / 0 \\
    Bwd 9 & \texttt{bwd\_dhu\_dv} (2-stream rev.\ scan) & 157.1 & 977.4 & \best{6,222} & 94 & 105.3 & 288 / 192 & 0 & 0 / 0 \\
    Bwd 10 & \texttt{bwd\_post\_state\_mega} (9$\to$1, 63.9\% SOL) & 801.2 & 2,981.2 & 3,721 & 128 & 113.9 & 296 / 256 & 0 & 0 / 0 \\
    \midrule
    \oursrow \multicolumn{2}{l}{\best{1$\times$32K F+B Total (10 kernels / 9 w/ \texttt{save\_wy})}} & \best{2,153.3 / 1,917.9} & \best{10,244 / 8,742} & \best{4,757} & --- & --- & --- & \best{0} & \best{0 / 0} \\
    \bottomrule
  \end{tabular}}
\end{widetable}

\subsection{Guard Overhead, Decay Ablations, Fidelity \& Full NCU Audit}
\begin{widefigure}[t]
  \centering
  \includegraphics[width=\linewidth]{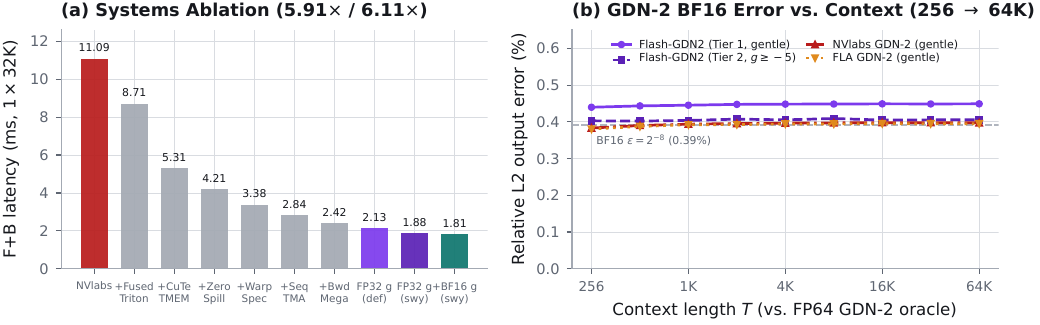}
  \caption{\textbf{Blackwell systems ablation and GDN-2 numerical accuracy across context length.} \textbf{(a)} Progressive kernel co-design from NVlabs Triton ($11.09$\,ms, FP32 $g$) to Flash-GDN2 ($2.13$\,ms default / $1.88$\,ms \texttt{save\_wy} matched FP32 $g$, \textbf{5.91$\times$}; $1.81$\,ms with BF16 $g$, \textbf{6.11$\times$}). \textbf{(b)} Relative L2 output error of GDN-2 implementations vs.\ an exact FP64 GDN-2 oracle from $T=256$ to $64\text{K}$: under stationary decay and FP32 state accumulation, all GDN-2 kernels remain drift-free near BF16 machine epsilon ($2^{-8}=0.391\%$ max single-rounding relative error), with Flash-GDN2 at $0.449\%$ (Tier~1 gentle; $0.450\%$ with BF16 $g$) and $0.405\%$ (Tier~2 fast decay).}
  \label{fig:traj_err}
\end{widefigure}

\paragraph{Round-collapsed guard overhead \& decay regimes.}
In a dedicated matched-input guard sweep on $1\times 32\text{K}$ ($H=16, D=128$, $<0.5\%$ run-to-run variance from \Cref{tab:b200_main}), round-collapsed \texttt{kkt\_frob} adds \textbf{+2.5\%} end-to-end F+B overhead over \texttt{guard=none} in FP32 $g$ ($2.115$ vs.\ $2.064$\,ms; forward-only \textbf{+10.9\%}, $0.611$ vs.\ $0.551$\,ms) and \textbf{+2.0\%} F+B overhead in matched BF16 $g$ ($2.049$ vs.\ $2.009$\,ms; forward-only $+6.4\%$, $0.564$ vs.\ $0.530$\,ms). Even when $50$--$100\%$ of rows actively trigger projection, \texttt{kkt\_frob} adds $+7.6$--$10.1\%$ over unguarded \texttt{none} ($2.064$\,ms) while remaining within $1.3$--$4.4\%$ of simpler guards in F+B: \textbf{2.220\,ms} on heterogeneous KDA-mix, \textbf{2.251\,ms} on GDN-2 init ($+2.8\%$ vs.\ \texttt{beta\_guard}), and \textbf{2.272\,ms} on 100\%-non-contractive uniform $g=-10^{-4}$ ($+1.3\%$ vs.\ \texttt{ellipsoid\_radial}). Full decay-regime and feature-mode timings appear in \Cref{app:decay_modes}, where Tier~2 ($g=-5.0$) runs at $1.007 / 2.792$\,ms ($1.64\times$ slower Fwd / $1.31\times$ slower F+B than Tier~1 $2.132$\,ms, still $3.97\times$ faster than NVlabs $11.091$\,ms).

\paragraph{Forward \& chunked-backward numerical fidelity ($T=256 \to 64\text{K}$) \& NCU audit.}
\Cref{fig:traj_err} plots both the progressive Blackwell systems ablation ($11.09 \to 2.13 / 1.88$\,ms FP32 $g$ [\textbf{5.22$\times$ / 5.91$\times$}] and $1.81$\,ms BF16 $g$ [\textbf{6.11$\times$}]) and GDN-2 output relative L2 error vs.\ an exact FP64 GDN-2 oracle across $T = 256 \dots 65{,}536$. Because per-step rounding errors decay exponentially over the recurrence's effective memory horizon while inter-chunk state composition stays FP32, every GDN-2 engine plateaus cleanly without drift across $1{,}024$ chunks: Flash-GDN2 holds at \textbf{0.449\%} in Tier~1 gentle decay (\textbf{0.450\%} BF16 $g$) and \textbf{0.405\%} in Tier~2 fast decay ($g \in [-5, 0]$)---$+0.053$ percentage points ($+13\%$ relative) above NVlabs/FLA GDN-2 ($0.395$--$0.398\%$, near BF16 machine epsilon $2^{-8}=0.391\%$ max single-rounding relative error). For the full chunked backward pass against an exact FP64 reference across all five decay regimes at $T=256$ (gentle, moderate, fast $g=-2.3$, KDA $g=-5.0$, extreme $g=-20$), Flash-GDN2's relative L2 gradient errors remain \textbf{0.37--0.45\%} for $(dq, dk, dv, dw)$, \textbf{0.51--0.64\%} for $db$, and \textbf{0.43--4.22\%} for $dg$ ($0.87\%$ gentle, $2.30\%$ moderate, $4.22\%$ worst-case uniform fast $g=-2.3$ where every token simultaneously sits near the $216$-bit Tier~1 span ceiling and amplifies BF16 exponential rounding, dropping back to $1.29\%$ in Tier~2 KDA $g=-5.0$ and $0.43\%$ in extreme SIMT; baseline NVlabs backward gradient errors and longer-context backward checks are left for future verification). Finally, \Cref{tab:ncu_detail} details all 10 launches of a full $1\times 32\text{K}$ step under \texttt{ncu --set full}, confirming \textbf{0 register spills, 0 shared-memory bank conflicts, and 0 L2 excessive sectors} across every production kernel.

\paragraph{Static SM100 PTX hazard linting (TensorLean taxonomy).}
Inspired by the Blackwell SM100 and Triton bug taxonomy of TensorLean~\cite{qiang2026tensorlean}, Flash-GDN2 includes a permanent CFG-aware static PTX hazard linter (a lightweight Python dataflow pass---not formal verification in an external theorem prover like Lean~4) that compiles all \textbf{31} primary SM100 CuTe~DSL kernels via \texttt{CUTE\_DSL\_KEEP=ptx}, splits basic blocks on labels and branch/exit instructions, and runs forward may-be-pending analysis across every reachable path for missing \texttt{tcgen05.wait::ld}/\texttt{wait::st} fences, nested \texttt{barrier.cluster.arrive}, missing \texttt{fence.proxy.async.shared::cta}, unguarded \texttt{mbarrier.init}, unmatched \texttt{tcgen05.alloc}/\texttt{dealloc}, and \texttt{.local} stack spills (alongside \texttt{int64} pointer audits for $>8\,\text{GB}$ state pools and full-chunk-only TMA stores on varlen tails). This linter uncovered and eliminated \textbf{787} \texttt{tcgen05.wait::ld} and \textbf{44} \texttt{tcgen05.wait::st} hazards across all 13 TMEM kernel files---placing \texttt{fence\_view\_async\_tmem\_load()} after register-consuming arithmetic for near-zero stall cost and reordering TMEM stage releases after \texttt{fence\_view\_async\_tmem\_store()}---leaving \textbf{31/31} compiled SM100 kernels clean with $0$ linted hazards and $0$ \texttt{.local} bytes.

\begin{takeaway}[Practical $-g$ Bound Guidance (Throughput vs.\ Precision)]
For peak Blackwell throughput in new GDN-2 pretraining, \textbf{BF16 I/O with fused gate \texttt{lower\_bound = -2.0}} locks $100\%$ of chunks safely inside compile-time \textbf{Tier~1} (\textbf{1.64--1.79$\times$} faster prefill / \textbf{1.31$\times$} faster training than Tier~2) while keeping a comfortable headroom below Tier~1's $216$-bit span edge (whereas pushing all tokens uniformly to the exact edge \texttt{lower\_bound = -2.3} raises worst-case $T=256$ $dg$ error to $4.22\%$): $e^{-2.0}\approx 0.135$ already erases $86.5\%$ of state in one token ($98.2\%$ in two, $99.8\%$ in three), while short-range local mixing is handled by the block's short convolution (and interleaved softmax layers in hybrids~\cite{ren2025samba,team2025kimi}). Note that this bound is motivated by hardware dispatch efficiency and has not yet been ablated for pretraining quality against unbounded $g$; reserve \texttt{lower\_bound = -5.0} (Tier~2, $1.29\%$ $dg$ error) for KDA-style single-token hard resets ($e^{-5}=0.0067$), use \texttt{lower\_bound = None} for legacy unbounded checkpoints, and avoid FP16 I/O under fast decay (Tier~1 caps at $g_t \ge -0.21$).
\end{takeaway}

\section{Related Work}
\label{sec:related}

\paragraph{Linear attention, state-space models, and GDN-2 stability.}
Subquadratic sequence models replace quadratic softmax attention~\cite{vaswani2017attention} with fixed-size recurrent memories~\cite{katharopoulos2020transformers}, spanning fixed exponential retention (RetNet~\cite{sun2023retnet}), input-selective state spaces (Mamba and Mamba-2~\cite{gu2023mamba,dao2024mamba2}), and data-dependent gated linear attention (GLA~\cite{yang2024gla}), often interleaved with attention in hybrid models~\cite{ren2025samba,team2025kimi}. Fast-weight delta rules~\cite{schlag2021linear} were parallelized across chunks via the compact WY representation~\cite{bischof1987wy} in DeltaNet~\cite{yang2024parallelizing} and combined with scalar or diagonal decay in Gated DeltaNet~\cite{yang2025gdn}, RWKV-7~\cite{peng2025rwkv7}, and Kimi Delta Attention (KDA)~\cite{team2025kimi}. FG$^2$-GDN~\cite{fg2gdn2026} replaced scalar $\beta_t$ with per-coordinate vector learning rates and introduced FG$^2$-GDN$^+$, decoupling key and value scaling a month prior to GDN-2~\cite{hatamizadeh2026gdn2}. GDN-2~\cite{hatamizadeh2026gdn2} popularized decoupled channel-wise erase $b_t$ and write $w_t$ gates at scale, unlocking strong long-context modeling while introducing non-normal transitions whose transient amplification~\cite{trefethen2005spectra} caused real pretraining failures ($3/8$ runs) and FP32 overflow~\cite{kdaplus2026}. KDA+~\cite{kdaplus2026} stabilized the recurrence via symmetric erasure plus a decay-gated residual with an $O(\sqrt{T})$ state-growth bound, at the cost of re-coupling writes to erase and decay. In parallel, Su~\cite{su2025gdn2,su2026ellipsoid} analyzed decay clipping (\texttt{D-Clip}, which leaves $b_t$ untouched at the cost of truncating slow-channel memory horizons to $\approx 20$ tokens) and derived the $D\to e^{g_{\max}} I$ fixed-$D$ guard that coincides algebraically with NVlabs \texttt{beta\_guard}~\cite{hatamizadeh2026gdn2}, then derived the exact diagonal-$D$ ellipsoid $Q(b)\le 1$ and posed nearest-point $j$-space ellipsoid projection---setting it aside as impractical due to the quartic equation in favor of a closed-form 1-scalar \emph{perpendicular projection} (\texttt{Su-Perp}). Flash-GDN2 makes fixed-$D$ nearest-point ellipsoid projection practical directly in warp registers via Mor{\'e}--Sorensen secular root finding~\cite{more1983trustregion} (supporting both operator-space \texttt{kkt\_frob} and Su's $j$-space ideal \texttt{kkt\_j}), paired with norm-space BF16 $Q_\tau$ certification and both detached STE~\cite{bengio2013ste} and exact $O(d_k)$ implicit differentiation~\cite{amos2017optnet,blondel2022implicit}.

\paragraph{GPU kernel co-design for attention, MoE, and linear recurrences.}
FlashAttention-1/2/3/4~\cite{dao2022flashattention,dao2024flashattention2,shah2024flashattention3,zadouri2026flashattention4} pioneered IO-aware tiling, Hopper warp specialization, and Blackwell~\cite{nvidia2024blackwell} \texttt{tcgen05}/TMEM scheduling for softmax attention, while SonicMoE~\cite{guo2025sonicmoe} demonstrated TMA--MMA--epilogue overlap and fine-grained TMEM stage handoffs on Blackwell. For linear attention, FLA~\cite{yang2024fla} provides widely used Triton~\cite{tillet2019triton} kernels; recent specialized Blackwell engines include TileLang-based~\cite{wang2025tilelang} FlashQLA~\cite{lin2026flashqla} (scalar-gate GDN with dual context parallelism), CUTLASS-based FlashKDA~\cite{moonshot2026flashkda} (KDA forward), and NVIDIA's concurrent CuTe~DSL \textbf{cuDNN~9.26 FROST}~\cite{nvidia2026cudnnfrost} (\texttt{Gdn2FrostEngine}, chunk-16 GDN-2 with scalar \texttt{beta\_guard}). Flash-GDN2 is a pure Python-JIT CuTe~DSL~\cite{nvidia2025cutlass} engine co-designed for chunk-64 GDN-2's decoupled erase--write WY recurrence and warp-register \texttt{kkt\_frob} stability projection on Blackwell, outperforming cuDNN~9.26 FROST by $1.50$--$2.47\times$ across guarded dense/varlen training and $4.2$--$6.1\times$ in $T{=}1$ decode, while incorporating a CFG-aware static PTX hazard linter inspired by TensorLean's SM100 bug taxonomy~\cite{qiang2026tensorlean} to check zero async-TMEM ordering hazards across all 31 compiled Blackwell kernels.

\paragraph{Long-context parallelism and inference serving.}
For multi-GPU training, Tensor Parallelism~\cite{shoeybi2019megatron} shards heads across ranks, while softmax Context Parallelism via Ring Attention~\cite{liu2024ringattention} exchanges $O(T)$ KV shards; Flash-GDN2 uses associative parallel prefix scans~\cite{blelloch1990prefix,smith2023s5} over chunk affine summaries for $O(1)$-in-$T$ Context Parallelism ($1$--$2$\,MB/rank). For serving, Flash-GDN2 combines paged state management and copy-on-write prefix caching inspired by PagedAttention~\cite{kwon2023pagedattention} with rowwise FP8~\cite{micikevicius2022fp8} checkpointing and single-launch SMEM verification for linear~\cite{leviathan2023speculative} and tree-structured EAGLE/Medusa~\cite{cai2024medusa,li2024eagle} speculative decoding.

\section{Limitations and Conclusion}
\label{sec:conclusion}

\begin{warningbox}[Limitations and Scope]
\begin{itemize}
  \item \textbf{Real-checkpoint necessity, guarded pretraining \& implicit-VJP validation:} On the audited $4\text{K}$-pretrained $1.45\text{B}$ checkpoint, unguarded \texttt{none} achieves the lowest perplexity on all four corpora and does not diverge out to $128\text{K}$ (and all guards raise repetitive-stress state norm above unguarded $34.7$); thus the case for spectral bounding currently rests on KDA+'s documented training crashes ($3/8$ pretraining and $4/8$ post-training runs)~\cite{kdaplus2026} and the $64\text{K}$ non-normal stress trace. Broader checkpoint evaluation (decay-band contrast, \texttt{kkt\_j} ablation, multi-domain swaps, and FP8 state-pooling perplexity) is reserved in \Cref{sec:exp_stability} for upcoming Nemotron GDN-2 checkpoints. End-to-end guarded pretraining studies---including firing rates under guarded training, guard-trained repetitive stress, direct KDA+ ($O(\sqrt{T})$ architectural bound) pretraining comparisons, STE vs.\ \texttt{guard\_backward="implicit"} ablations (plus implicit-VJP latency/VRAM benchmarks and training $|\bar{g}_i|$ histograms), and quality ablations for \texttt{lower\_bound = -2.3}---remain future work.
  \item \textbf{Operator-level focus, I/O amplification, single-GPU TP/CP proxies \& extreme-decay SIMT:} Section~\ref{sec:exp_b200} isolates the GDN-2 operator (end-to-end multi-layer Transformer wall-clock speedups depend on MLP/projection share). While individual launches saturate HBM3e ($4.8$--$6.4$\,TB/s), the 4-stage chunked WY forward moves $3.45$\,GB vs.\ the $1.07$\,GB theoretical minimum I/O ($3.21\times$ I/O amplification, $\approx 4.4\times$ above the no-intermediate lower bound), leaving cross-stage fusion headroom. Table~\ref{tab:tp_fixed}'s TP and CP scaling timings are single-GPU per-rank measurements/simulators excluding cross-GPU NCCL collectives (live multi-GPU validation on a real $8\times$B200 setup is planned alongside the upcoming Nemotron GDN-2 checkpoint evaluation in the next revision). Likewise, while $g \ge -9.98$ runs on \texttt{tcgen05} (Tier~1/2), synthetic inputs where $100\%$ of chunks sit at $g=-20$ fall back to inline SIMT ($5.180 / 8.253$\,ms; \Cref{app:decay_modes}).
  \item \textbf{Hardware \& Part~2 (Hopper):} Part~1 targets Blackwell (SM100/SM103; measured on B200). On Hopper (H100/H200, SM90), SIMT decode/tree kernels run natively while chunked recurrences use the zero-spill Triton fallback; native Hopper (\texttt{wgmma}/TMA) co-design and H100/H200 benchmarks are the focus of \textbf{Part~2}.
\end{itemize}
\end{warningbox}

\paragraph{Conclusion.}
This paper introduced \textbf{Flash-GDN2}, showing that Gated DeltaNet-2 need neither re-couple erase and write gates (as in KDA+) nor flatten per-channel erase selectivity (as in \texttt{beta\_guard} and Su's perpendicular projection) to enforce single-step spectral non-expansiveness. Algorithmically, \texttt{kkt\_frob} makes nearest-point ellipsoid projection practical in warp registers---paired with norm-space BF16 $Q_\tau$ certification and $O(d_k)$ implicit differentiation with leading-order $1/g^2$ cancellation---eliminating all violations across $102{,}400$ extreme synthetic BF16 rows while cutting zero-retrain $64\text{K}$/$128\text{K}$ $\Delta$PPL $1.9$--$3.4\times$ and retaining $91.3\%$ aggregate erase contrast on the public $1.45\text{B}$ checkpoint (with dedicated space reserved for upcoming Nemotron GDN-2 checkpoint evaluation data). On NVIDIA B200, Flash-GDN2's pure Python-JIT engine delivers precision-matched FP32-$g$ speedups of \textbf{2.90--4.49$\times$} prefill and \textbf{3.84--5.99$\times$} training over NVlabs Triton (\textbf{4.28--4.49$\times$} prefill and \textbf{5.22--5.28$\times$ / 5.91--5.99$\times$} training at $B{=}1, 32\text{K}$--$64\text{K}$, beating FA4 from $8\text{K}$) at \textbf{$-62.7\%$ to $-67.2\%$ default VRAM} (\textbf{$-49.4\%$} \texttt{save\_wy}), outperforms NVIDIA's Blackwell \textbf{cuDNN~9.26 FROST} (\texttt{beta\_guard}) by \textbf{1.50--2.47$\times$} across dense/varlen training (\textbf{1.25--2.02$\times$} \texttt{save\_wy} / \textbf{1.10--1.82$\times$} default vs.\ unguarded cuDNN) and \textbf{4.19--6.11$\times$} in $T{=}1$ decode (\textbf{6{,}484\,GB/s}), alongside \textbf{190\,$\mu$s} Light-First DFS tree verification, \textbf{6{,}726\,GB/s} 256-bit CuTe~DSL FP8 state pooling, \textbf{31/31} static PTX hazard linter checks clean, and \textbf{0} spills.

\clearpage
\begingroup
\renewcommand\bibfont{\footnotesize}
\setlength{\bibsep}{1.0pt plus 0.2pt}
\bibliography{references}
\endgroup

\clearpage
\appendix
\section{Complete Proofs of Theorems~\ref{thm:rank1}, \ref{thm:kkt}, \ref{thm:implicit_vjp}, Proposition~\ref{prop:bf16}, and the Tree Slot Bound}
\label{app:proofs}
\begingroup
\setlength{\abovedisplayskip}{4pt plus 1pt minus 1pt}
\setlength{\belowdisplayskip}{4pt plus 1pt minus 1pt}
\setlength{\jot}{2pt}
\small

\begin{proof}[Proof of \Cref{thm:rank1}]
Let $\delta = b' - b \in \mathbb{R}^{d_k}$. Then
\[
  \Delta M = M(b') - M(b) = -k\bigl(\delta \odot k\bigr)^\top D = -k\,z^\top,
\]
where $z = D(\delta \odot k)$ has entries $z_i = e^{g_i} k_i (b'_i - b_i)$. Since $\Delta M = -k z^\top$ has rank at most $1$ and $\|k\|_2 = 1$, its sole nonzero singular value is $\|k\|_2 \|z\|_2 = \|z\|_2$, so $\|\Delta M\|_2 = \|\Delta M\|_F = \|z\|_2 = \sqrt{\sum_i e^{2g_i} k_i^2 (b'_i - b_i)^2}$. The identical equality holds for the left-decay transpose $D(A'-A)^\top = -z k^\top$.
\end{proof}

\begin{proof}[Proof of \Cref{thm:kkt}]
Define $\omega_i = e^{2g_i} k_i^2 \ge 0$, $p_i = k_i^2 / (e^{-2g_i}-1) = k_i^2 \phi_i$, and $S_p = \sum_i p_i$. Writing $y = b' - \mathbf{1}$, the ellipsoid~\eqref{eq:exact_ellipsoid} takes the quadratic form
\[
  Q(b') = \sum_{i=1}^{d_k} p_i y_i^2 - \frac{(\sum_i p_i y_i)^2}{1 + S_p}.
\]
Forming the Lagrangian $\mathcal{L}(b', \lambda) = \frac{1}{2}\sum_i \omega_i (b'_i - b_i)^2 + \frac{\lambda}{2}(Q(b') - \rho)$ with $\lambda > 0$: because the objective is strictly convex on $\mathbb{R}^{\mathrm{supp}(k)}$, $Q(b')$ is convex (as $(E + k k^\top)^{-1} \succ 0$), and $b' = \mathbf{1}$ satisfies Slater's condition ($Q(\mathbf{1}) = 0 < \rho$), KKT stationarity with $\lambda^* > 0$ and $Q(b') = \rho$ is necessary and sufficient for the unique global minimizer on $\mathrm{supp}(k)$. Using $\frac{1}{2}\partial Q/\partial b'_i = p_i(b'_i - 1) - p_i\frac{\sum_j p_j(b'_j - 1)}{1 + S_p} = p_i\bigl(b'_i - \mu(\lambda)\bigr)$ with $\mu(\lambda) \triangleq \frac{1 + \sum_j p_j b'_j}{1 + S_p}$, setting $\partial\mathcal{L}/\partial b'_i = 0$ gives
\[
  \omega_i(b'_i - b_i) + \lambda p_i \bigl(b'_i - \mu(\lambda)\bigr) = 0.
\]
On $\mathrm{supp}(k) = \{i : k_i \neq 0\}$, $\omega_i > 0$; dividing by $\omega_i$ introduces the $k$-independent stiffness $r_i = p_i / \omega_i = (e^{2g_i}(e^{-2g_i}-1))^{-1} = (1 - e^{2g_i})^{-1} = \phi_i + 1 > 1$, yielding
\[
  b'_i(\lambda) = \frac{b_i + \lambda r_i \mu(\lambda)}{1 + \lambda r_i} = d_i(\lambda) b_i + (1 - d_i(\lambda))\mu(\lambda),
\]
with $d_i(\lambda) = (1 + \lambda r_i)^{-1}$ (and extending smoothly to $k_i = 0$). Substituting $b'_i(\lambda)$ into $(1 + S_p)\mu = 1 + \sum_i p_i b'_i$ gives $(1 + \sum_i p_i d_i)\mu = 1 + \sum_i p_i d_i b_i$, establishing~\eqref{eq:kkt_primal}. Since $p_i d_i \ge 0$ and $b_i \in [0, 1]$, $\mu(\lambda)$ is a convex combination of $\{1, b_1, \dots, b_{d_k}\} \subset [0, 1]$, hence $\mu(\lambda) \in (0, 1]$ and $b'_i(\lambda) \in [0, 1]$ for all $\lambda \ge 0$.

From $A_1 \mu = 1 + \sum_i p_i d_i b_i$ and $b'_i - \mu = d_i(b_i - \mu)$, it follows that $\sum_i p_i(b'_i - \mu) = \sum_i p_i d_i(b_i - \mu) = -(1 - \mu)$ and $\sum_i p_i(b'_i - 1) = -(1 + S_p)(1 - \mu)$. Writing $b'_i - 1 = (b'_i - \mu) - (1 - \mu)$ gives $\sum_i p_i(b'_i - 1)^2 = \sum_i p_i(b'_i - \mu)^2 + (2 + S_p)(1 - \mu)^2$; subtracting $(\sum_i p_i(b'_i - 1))^2 / (1 + S_p) = (1 + S_p)(1 - \mu)^2$ cancels $(2 + S_p) - (1 + S_p) = 1$ and yields~\eqref{eq:Q_alg} (with $Q(0) = Q(b)$ at $\lambda = 0$):
\[
  Q(\lambda) = \sum_{i=1}^{d_k} p_i d_i^2 (b_i - \mu)^2 + (1 - \mu)^2.
\]
Differentiating $A_1 \mu = 1 + \sum_i p_i d_i b_i$ using $d'_i = -r_i d_i^2$ yields $A_1 \mu' - (\sum_i p_i r_i d_i^2)\mu = -\sum_i p_i r_i d_i^2 b_i$, proving~\eqref{eq:mu_prime}. Next, using $d_i^2 = d_i(1 - \lambda r_i d_i) = d_i - \lambda r_i d_i^2$ gives
\[
\begin{aligned}
  \sum_{i=1}^{d_k} p_i d_i^2 (b_i - \mu)
  &= -(1 - \mu) - \lambda \sum_{i=1}^{d_k} p_i r_i d_i^2 (b_i - \mu) \\
  &= -(1 - \mu) + \lambda A_1 \mu'.
\end{aligned}
\]
Differentiating~\eqref{eq:Q_alg} gives
\[
\begin{aligned}
  Q'(\lambda) &= -2\sum_{i=1}^{d_k} p_i r_i d_i^3 (b_i - \mu)^2 \\
              &\quad - 2\mu'\Bigl[\sum_{i=1}^{d_k} p_i d_i^2(b_i - \mu) + (1 - \mu)\Bigr],
\end{aligned}
\]
and substituting the bracketed sum $= \lambda A_1 \mu'$ yields~\eqref{eq:Q_prime}. Strict negativity $Q'(\lambda) < 0$ follows because $\sum_i p_i r_i d_i^3 (b_i - \mu)^2 = 0$ would force $b_i = \mu$ on $\mathrm{supp}(k)$, hence $A_1 \mu = 1 + \sum_i p_i d_i \mu \implies \mu = 1$, forcing $b_i = 1$ on $\mathrm{supp}(k)$ and contradicting $Q(b) > \rho$. Finally, as $\lambda \to \infty$, $d_i(\lambda) \to 0$, $A_1(\lambda) \to 1$, $\mu(\lambda) \to 1$, and $Q(\lambda) \to 0$, guaranteeing a unique root $\lambda^* > 0$ whenever $Q(0) > \rho$.
\end{proof}

\begin{proof}[Proof of \Cref{prop:bf16}]
$\|A(b_q) D\|_2 \le 1 + \tau \iff \|A(b_q)\tilde{D}\|_2 \le 1$, where $\tilde{D} = (1+\tau)^{-1} D = \mathrm{diag}(e^{g_i - \ln(1+\tau)})$. Because $\tilde{g}_i = g_i - \ln(1+\tau) \le -\ln(1+\tau) < 0$ is strictly negative even at boundary $g_i = 0$,~\eqref{eq:exact_ellipsoid} applies directly without clamping, replacing $\phi_i$ with $\phi_{\tau,i} = 1/\mathrm{expm1}(-2\tilde{g}_i) = 1/\mathrm{expm1}(-2g_i + 2\ln(1+\tau)) \le 1/\mathrm{expm1}(2\ln(1+\tau)) = (2\tau + \tau^2)^{-1} < (2\tau)^{-1}$.
\end{proof}

\begin{proof}[Proof of \Cref{thm:implicit_vjp}]
\label{app:implicit_vjp}
On active rows ($\lambda^* > 0$), the optimal state $z = (\mu^*, \lambda^*)$ satisfies the coupled $2\times 2$ KKT stationarity system $F(z; b, p, r) = 0$:
\begin{align*}
  F_1(\mu, \lambda) &\triangleq 1 - \mu + \sum_{i=1}^{d_k} p_i d_i (b_i - \mu) = 0,\\
  F_2(\mu, \lambda) &\triangleq \sum_{i=1}^{d_k} p_i d_i^2 (b_i - \mu)^2 + (1 - \mu)^2 - \rho = 0.
\end{align*}
Differentiating $F$ with respect to $z = (\mu, \lambda)$ using $e_i = b_i - \mu$ and $\partial d_i/\partial\lambda = -r_i d_i^2$ yields:
\begin{align*}
  \frac{\partial F_1}{\partial\mu} &= -A_1, \qquad
  \frac{\partial F_1}{\partial\lambda} = -\sum_i r_i p_i d_i^2 e_i = c_1,\\
  \frac{\partial F_2}{\partial\mu} &= -2\Bigl[(1-\mu) + \sum_i p_i d_i^2 e_i\Bigr] = -2\lambda^* c_1,\\
  \frac{\partial F_2}{\partial\lambda} &= -2\sum_i r_i p_i d_i^3 e_i^2 = -2 s_3,
\end{align*}
where $\partial F_2/\partial\mu = -2\lambda^* c_1$ follows from $F_1 = 0$ via $p_i d_i^2 = p_i d_i - \lambda^* r_i p_i d_i^2$, and $s_3 > 0$ holds by the exact same non-degeneracy argument as $Q'(\lambda) < 0$ above. Hence $J = \partial F/\partial z$ equals~\eqref{eq:implicit_J} with $\det(J) = 2A_1 s_3 + 2\lambda^* c_1^2 > 0$. By the implicit function theorem, the adjoint multipliers $\alpha = (\alpha_\mu, \alpha_\lambda)^\top$ satisfy $J^\top \alpha = -(g_\mu, g_\lambda)^\top$, where $g_\mu = \sum_i u_i (\partial b'_i / \partial\mu) = \sum_i u_i(1-d_i)$ and $g_\lambda = \sum_i u_i (\partial b'_i / \partial\lambda) = -\sum_i u_i r_i d_i^2 e_i$. Inverting $J^\top$ gives~\eqref{eq:implicit_alpha}. Differentiating $\mathcal{L}_{\text{aug}} = \langle u, b'\rangle + \alpha_\mu F_1 + \alpha_\lambda F_2$ w.r.t.\ $(b_i, p_i, r_i)$ yields~\eqref{eq:vjp_b}--\eqref{eq:vjp_kg}, and applying the chain rule via $\partial\phi_i/\partial g_i = 2\phi_i r_i$ gives $\bar{g}_i = 2\phi_i r_i(k_i^2\bar{p}_i + \bar{r}_i)$. Grouping terms in $k_i^2\bar{p}_i + \bar{r}_i$ gives
\[
\begin{aligned}
  k_i^2\bar{p}_i + \bar{r}_i = d_i e_i\Bigl[&-\lambda^* u_i d_i + \alpha_\mu k_i^2(1{-}\lambda^*\phi_i d_i) \\
  &+ \alpha_\lambda k_i^2 d_i e_i(1{-}2\lambda^*\phi_i d_i)\Bigr];
\end{aligned}
\]
substituting $\lambda^*\phi_i d_i = 1 - (1{+}\lambda^*)d_i$ (so $1{-}\lambda^*\phi_i d_i = (1{+}\lambda^*)d_i$ and $1{-}2\lambda^*\phi_i d_i = 2(1{+}\lambda^*)d_i - 1$) factors out $d_i^2$ identically to yield~\eqref{eq:vjp_g_factored}. Because $0 < d_i = (1+\lambda^* r_i)^{-1} \le \min(1, (\lambda^* r_i)^{-1})$ and $\phi_i < r_i$, the prefactor satisfies $2(\phi_i d_i)(r_i d_i) \le 2\min(\phi_i r_i, (\lambda^*)^{-2})$.
\end{proof}

\begin{proof}[Proof of Light-First DFS Slot Bound ($\lfloor \log_2(T+2)\rfloor - 1$)]
\label{app:dfs_proof}
Model a speculative draft tree over $T \ge 1$ draft tokens as a rooted tree of $N = T + 1$ nodes (virtual root $S_0$ plus $T$ draft tokens). Let $f(s)$ be the minimum number of total nodes $N$ required for Light-First (Heaviest-Last) DFS to hold $s$ parent states simultaneously in \texttt{sHTree}. Clearly $f(0) = 1$ (a single node or any chain). At any branching node $u$ with children $c_1, \dots, c_m$ ($m \ge 2$) ordered by ascending subtree size $|c_1| \le \dots \le |c_m|$, $u$'s state occupies one slot while visiting $c_1, \dots, c_{m-1}$ and is released immediately before entering the heaviest child $c_m$. Thus a minimal tree forcing $s \ge 1$ live slots must have some lighter child $c_j$ ($j < m$) requiring $s - 1$ slots ($|c_j| \ge f(s-1)$) and a heaviest child satisfying $|c_m| \ge |c_j| \ge f(s-1)$, giving $f(s) = 1 + 2 f(s-1) = 2^{s+1} - 1$. Hence $T = N - 1 \ge 2^{s+1} - 2 \iff s \le \lfloor \log_2(T + 2)\rfloor - 1$, yielding $1/2/3$ slots for $T \le 5/13/29$ ($3$ slots vs.\ pigeonhole BFS $\lfloor(T+1)/2\rfloor = 8$ at $T=16$, a $-62.5\%$ reduction).
\end{proof}
\endgroup

\clearpage
\onecolumn
\section{Decay Regimes, Feature Modes, and Decay-Band Contrast}
\label{app:decay_modes}
\label{app:scaling}

\Cref{tab:app_modes} reports Flash-GDN2's three-regime decay-dispatch latency and memory/feature modes on $1\times 32\text{K}, H=16, D=128$; \Cref{tab:app_synth} reports synthetic $d_k=128$ BF16 operator distortion across decay regimes; and \Cref{tab:app_band_contrast} reports the synthetic \texttt{kkt\_j} vs.\ \texttt{kkt\_frob} and decay-band contrast ablation (with a reserved slot for upcoming Nemotron GDN-2 real-checkpoint data).

\begin{center}
  \captionof{table}{\textbf{Three-regime decay dispatch and production feature/memory modes} on NVIDIA B200 ($1\times 32\text{K}, H=16, D=128$). Right-column default / \texttt{save\_wy} timings match \Cref{tab:b200_main}; left-column decay sweeps use a separate matched-input run ($<0.3\%$ variance). BF16-$g$ / fused-gate modes use $1{,}441$\,MiB vs.\ FP32-$g$ default $1{,}432$\,MiB ($+9$\,MiB from fused-gate / \texttt{g\_raw} autograd workspace). For synthetic Extreme ($g=-20.0$, 100\% SIMT fallback), training forward (\texttt{requires\_grad=True}) runs in $5.180$\,ms alongside $8.253$\,ms F+B ($18.898$\,ms on the inference \texttt{no\_grad} fallback path).}
  \label{tab:app_modes}
  \footnotesize
  \setlength{\tabcolsep}{4pt}
  \resizebox{\textwidth}{!}{%
  \begin{tabular}{@{}lrrr@{\hspace{1.4em}}lrrr@{}}
    \toprule
    \tablehead{Decay Regime (Tier)} & \tablehead{Fwd (ms)} & \tablehead{F+B (ms)} & \tablehead{NVlabs Fwd} & \tablehead{Production Mode ($1\times 32\text{K}$)} & \tablehead{Fwd (ms)} & \tablehead{F+B (ms)} & \tablehead{VRAM (MiB)} \\
    \midrule
    Gentle ($g=-0.05$, Tier 1) & 0.614 & 2.132 & 2.645 & Default (FP32 $g$, \texttt{kkt\_frob}) & 0.617 & 2.126 & \best{1,432} \\
    Moderate ($g=-1.0$, Tier 1) & 0.620 & 2.139 & --- & \texttt{save\_wy=True} (FP32 $g$) & 0.617 & 1.877 & 1,944 \\
    Fast ($g=-2.3$, Tier 1) & 0.628 & 2.190 & --- & Default (BF16 $g$) & \best{0.566} & 2.063 & 1,441 \\
    KDA ($g=-5.0$, Tier 2 $4\times 16$) & 1.007 & 2.792 & 2.645 & \texttt{save\_wy=True} (BF16 $g$) & 0.568 & \best{1.814} & 1,949 \\
    Mixed ($-0.02$ / $-5.0$, Tier 2) & 1.004 & 2.900 & --- & Fused BF16 Gate (\texttt{lb=-2.3}) & \best{0.566} & 2.104 & 1,441 \\
    Extreme ($g=-20.0$, SIMT) & 5.180 & 8.253 & --- & Fused BF16 Gate + \texttt{save\_wy} & \best{0.566} & 1.862 & 1,949 \\
    \bottomrule
  \end{tabular}}
\end{center}

\vspace{12pt}

\begin{center}
  \captionof{table}{\textbf{Synthetic BF16 operator distortion and active big-$|k_i|$ contrast retention} ($d_k=128, N=1{,}024$). Parenthetical ratios compare \texttt{kkt\_frob} against NVlabs \texttt{beta\_guard} in each regime. Here $k^2$-Var Ret\% reports squared contrast retention $\sigma_{k^2}(b')^2/\sigma_{k^2}(b)^2$, and Big-$|k|$ Std reports raw unweighted std on top-50\% $|k_i|$ channels (unprojected $U[0,1]$ baseline $\approx 0.289$). Under uniform $g$, \texttt{beta\_guard} and \texttt{Su-Perp} coincide analytically (both shrinking radially toward $\bar{b}_{k^2}$), whereas \texttt{kkt\_frob} projects toward $\mu(\lambda)$ pulled toward $1$. Here both guards run with $\epsilon = 1/32$, but \texttt{beta\_guard} scales only the variance term ($r^2 \le (1-\epsilon)r_{\text{crit}}^2$, leaving $(1-a)^2/c^2$ unscaled so effective $Q(b') > 31/32$, max SVD $0.99977$), whereas \texttt{kkt\_frob} enforces the full ellipsoid $Q(b') \le 31/32$ (max SVD $0.99968$), accounting for the $+5\times 10^{-5}$ median $\|\Delta M\|_2$ difference on the uniform row.}
  \label{tab:app_synth}
  \footnotesize
  \setlength{\tabcolsep}{4pt}
  \resizebox{\textwidth}{!}{%
  \begin{tabular}{@{}llrrrrr@{}}
    \toprule
    \tablehead{Decay Regime} & \tablehead{Mode} & \tablehead{$\|\Delta M\|_2$ Med} & \tablehead{$\|\Delta M\|_2$ p90} & \tablehead{$k^2$-Var Ret\%} & \tablehead{Big-$|k|$ Std} & \tablehead{Viol $>1{+}10^{-5}$} \\
    \midrule
    Uniform ($-10^{-2}$) & \texttt{beta\_guard} / \texttt{kkt\_frob} & 0.16105 / 0.16110 & 0.18662 / 0.18661 & 18.13\% / \best{18.25\%} & 0.1227 / \best{0.1231} & \best{0.000\%} \\
    Mixed ($10\%\,{-}10^{-5} / 90\%\,{-}0.5$) & \texttt{beta\_guard} & 0.18199 & 0.20178 & 0.02\% & 0.0040 & 0.000\% \\
    \oursrow Mixed ($10\%\,{-}10^{-5} / 90\%\,{-}0.5$) & \best{\texttt{kkt\_frob}} & \best{0.06911 (2.63$\times$)} & \best{0.10304} & \best{92.36\%} & \best{0.2755} & \best{0.000\%} \\
    Log-uniform $[-20, -10^{-6}]$ & \texttt{beta\_guard} & 0.24277 & 0.27152 & 0.00\% & 0.0016 & 0.000\% \\
    \oursrow Log-uniform $[-20, -10^{-6}]$ & \best{\texttt{kkt\_frob}} & \best{0.18125 (1.34$\times$)} & \best{0.21544} & \best{45.91\%} & \best{0.1942 (121$\times$)} & \best{0.000\%} \\
    GDN-2 init ($A\in[1,16]$) & \texttt{beta\_guard} & 0.14853 & 0.21237 & 16.24\% & 0.1113 & 0.000\% \\
    \oursrow GDN-2 init ($A\in[1,16]$) & \best{\texttt{kkt\_frob}} & \best{0.02280 (6.51$\times$)} & \best{0.11155} & \best{81.64\%} & \best{0.2576} & \best{0.000\%} \\
    \bottomrule
  \end{tabular}}
\end{center}

\vspace{12pt}

\begin{center}
  \captionof{table}{\textbf{Synthetic \texttt{kkt\_j} vs.\ \texttt{kkt\_frob} ablation and decay-band stratified / $e^{2g}k^2$-weighted contrast retention} ($d_k=128, N=4{,}096$ active rows, FP64 at matched $\rho=31/32$). Operator-space \texttt{kkt\_frob} ($r_i=\phi_i+1$) and Su's $j$-space nearest-point ideal \texttt{kkt\_j} ($r_i=\phi_i$, minimizing $\|\Delta A\|_2 = \|l-j\|_2$) agree to within $10^{-4}$ in both $\|\Delta M\|_2$ and $\|\Delta A\|_2$ ($1.0000\times$ median ratio), while both preserve high $e^{2g}k^2$ and per-band contrast against \texttt{Su-Perp}. The bottom row is reserved to be updated with real Nemotron GDN-2 checkpoint data.}
  \label{tab:app_band_contrast}
  \footnotesize
  \setlength{\tabcolsep}{3.8pt}
  \resizebox{\textwidth}{!}{%
  \begin{tabular}{@{}llrrrrrrr@{}}
    \toprule
    \tablehead{Synthetic Regime ($N=4{,}096$)} & \tablehead{Evaluated Guard} & \tablehead{Med $\|\Delta M\|_2$ / $\|\Delta A\|_2$} & \tablehead{Ratio ($\Delta M$ / $\Delta A$)} & \tablehead{$k^2$-Std} & \tablehead{$e^{2g}k^2$-Std} & \tablehead{Slow ($|g|{<}0.01$)} & \tablehead{Med ($0.01$--$0.1$)} & \tablehead{Fast ($|g|{\ge}0.1$)} \\
    \midrule
    \multirow{3}{*}{\makecell[l]{Mixed slow/fast\\$10\%\,{-}10^{-5} / 90\%\,{-}0.5$}}
      & \texttt{Su-Perp}~\cite{su2026ellipsoid} & 0.17617 / 0.26911 & 2.43$\times$ / 3.73$\times$ & 5.01\% & 5.01\% & 5.01\% & --- & 5.01\% \\
      & \texttt{kkt\_j} ($j$-space ideal, $r_i{=}\phi_i$) & \best{0.07197} / \best{0.07197} & \best{1.00$\times$ / 1.00$\times$} & \best{96.32\%} & \best{91.12\%} & 4.72\% & --- & \best{99.98\%} \\
      & \cellcolor{brandlight}\best{\texttt{kkt\_frob}} ($r_i{=}\phi_i{+}1$) & \cellcolor{brandlight}\best{0.07197} / \best{0.07197} & \cellcolor{brandlight}\best{1.00$\times$ / 1.00$\times$} & \cellcolor{brandlight}96.28\% & \cellcolor{brandlight}91.08\% & \cellcolor{brandlight}4.72\% & \cellcolor{brandlight}--- & \cellcolor{brandlight}99.94\% \\
    \midrule
    \multirow{3}{*}{\makecell[l]{Log-uniform\\$g \in [-20, -10^{-6}]$}}
      & \texttt{Su-Perp}~\cite{su2026ellipsoid} & 0.24027 / 0.27909 & 1.31$\times$ / 1.52$\times$ & 2.00\% & 2.00\% & 2.00\% & 2.00\% & 2.00\% \\
      & \texttt{kkt\_j} ($j$-space ideal, $r_i{=}\phi_i$) & \best{0.18222} / \best{0.18228} & \best{1.00$\times$ / 1.00$\times$} & \best{68.18\%} & \best{53.04\%} & \best{25.11\%} & \best{89.96\%} & \best{99.63\%} \\
      & \cellcolor{brandlight}\best{\texttt{kkt\_frob}} ($r_i{=}\phi_i{+}1$) & \cellcolor{brandlight}\best{0.18222} / \best{0.18228} & \cellcolor{brandlight}\best{1.00$\times$ / 1.00$\times$} & \cellcolor{brandlight}67.76\% & \cellcolor{brandlight}52.78\% & \cellcolor{brandlight}\best{25.11\%} & \cellcolor{brandlight}89.49\% & \cellcolor{brandlight}98.98\% \\
    \midrule
    \textbf{Nemotron GDN-2} & \multicolumn{8}{l}{\textit{Reserved --- to be updated with real Nemotron GDN-2 checkpoint decay-band contrast and \texttt{kkt\_j} ablation data.}} \\
    \bottomrule
  \end{tabular}}
\end{center}

\end{document}